\documentclass{article}
    \usepackage{iclr2027_conference,times}
\usepackage[T1]{fontenc}
\usepackage[utf8]{inputenc}
\usepackage{amsmath,amssymb,mathtools}
\usepackage{bm}
\usepackage{xcolor}
\usepackage{mdframed}
\usepackage{xargs}
\usepackage{upgreek}
\usepackage{wrapfig}
\usepackage{colortbl}
\usepackage{amsthm}
\usepackage{bbm}
\usepackage{algorithm}
\usepackage{algorithmic}
\usepackage{graphicx}
\usepackage{subcaption}
\usepackage{aliascnt}
\usepackage{booktabs}
\usepackage{multirow}
\usepackage{hyperref}
\hypersetup{
    colorlinks=true,linkcolor=blue,citecolor=blue,urlcolor=blue,
    pdftitle={Iterative Value-Guided Tilting for Fine-Tuning Discrete Diffusion Models},
    pdfauthor={Jawad Chemaou, Le-Tuyet-Nhi Pham, Giovanni Conforti, Eric Moulines, Yazid Janati, Alain Durmus}
}

\usepackage{cleveref}

\usepackage{enumitem}

\theoremstyle{plain}
\newtheorem{theorem}{Theorem}[section]
\newaliascnt{proposition}{theorem}
\newtheorem{proposition}[proposition]{Proposition}
\aliascntresetthe{proposition}
\newaliascnt{lemma}{theorem}
\newtheorem{lemma}[lemma]{Lemma}
\aliascntresetthe{lemma}
\newaliascnt{corollary}{theorem}

\aliascntresetthe{corollary}
\theoremstyle{definition}
\newaliascnt{definition}{theorem}

\aliascntresetthe{definition}

\theoremstyle{remark}
\newaliascnt{remark}{theorem}
\newtheorem{remark}[remark]{Remark}
\aliascntresetthe{remark}

\crefname{proposition}{proposition}{propositions}
\Crefname{proposition}{Proposition}{Propositions}
\crefname{lemma}{lemma}{lemmas}
\Crefname{lemma}{Lemma}{Lemmas}
\crefname{corollary}{corollary}{corollaries}
\Crefname{corollary}{Corollary}{Corollaries}
\crefname{definition}{definition}{definitions}
\Crefname{definition}{Definition}{Definitions}
\crefname{remark}{remark}{remarks}
\Crefname{remark}{Remark}{Remarks}

\usepackage{xcolor}

\def\eqsp{\,}
\def\eqdef{:=}
\def\tbar{\vert}
\def\l{\left}
\def\r{\right}

\def\pdataD{p^{\mathrm{data}}}
\def\pbaseD{p^{\mathrm{base}}}

\def\msx{\mathsf{X}}
\def\msv{\mathsf{V}}
\def\vocab{K}
\def\len{L}
\def\mask{\mathsf{m}}

\def\R{\mathbb{R}}
\def\E{\mathbb{E}}

\def\rmd{\mathrm{d}}
\def\rme{\mathrm{e}}
\newcommand{\angstrom}{\mathring{\mathrm{A}}}
\newcommand{\labelmarker}{\textcolor{black!60}{$\mathsf{L}$}}
\newcommand{\gradientmarker}{\textcolor{black!60}{$\nabla$}}
\newcommand{\blackboxmarker}{\textcolor{black!60}{$\blacksquare$}}

\def\KL{\mathrm{KL}}

\def\Unif{\mathrm{Unif}}
\def\N{\mathbb{N}}

\definecolor{criticstepbg}{HTML}{FFF0D8}
\definecolor{modelstepbg}{HTML}{E6F0FF}

\newsavebox{\trainingobjectivebox}

\theoremstyle{definition} 
\newtheorem{assumption}{\textbf{H}\hspace{-3pt}}
\Crefname{assumption}{\textbf{H}\hspace{-3pt}}{\textbf{H}\hspace{-3pt}}
\crefname{assumption}{\textbf{H}}{\textbf{H}}

\theoremstyle{definition} 

\Crefname{assumptionLOO}{\textbf{LOO}\hspace{-3pt}}{\textbf{LOO}\hspace{-3pt}}
\crefname{assumptionLOO}{\textbf{LOO}}{\textbf{LOO}}

\newcommand{\1}{\mathbbm{1}}

\def\tv{\mathrm{TV}}

\def\l{\left}
\def\r{\right}
\def\bap{\bar p}
\def\P{\mathbb{P}}

\def\vocab{K}
\def\loo{\mathrm{loo}}

\def\len{L}

\def\msv{\mathsf{V}}

\def\msx{\mathsf{X}}

\def\rset{\mathbb{R}}

\def\bfe{\mathbf{e}}

\def\rmd{\mathrm{d}}
\def\rme{\mathrm{e}}

\def\eqsp{\,}

\def\PE{\mathbb{E}}

\def\eqdef{\vcentcolon=}

\newcommand{\onehot}[1]{\bfe^{#1}}

\def\mask{\mathsf{m}}

\def\ie{\textit{i.e.}}

 \def\rset{{\mathbb{R}}}

 \def\rmd{\mathrm{d}}
 \def\eqsp{\;}
 \def\eqdef{\coloneqq}

\newcommandx{\Vnorm}[2][1=V]{\| #2 \|_{#1}}
\newcommandx{\VnormEq}[2][1=V]{\left\| #2 \right\|_{#1}}
\newcommandx{\norm}[2][1=]{\ifthenelse{\equal{#1}{}}{\left\Vert #2 \right\Vert}{\left\Vert #2 \right\Vert^{#1}}}
\newcommandx{\normLigne}[2][1=]{\ifthenelse{\equal{#1}{}}{\Vert #2 \Vert}{\Vert #2\Vert^{#1}}}

\newcommand{\ps}[2]{\left\langle#1,#2 \right\rangle}

\renewcommand{\tbar}{\mathrel{\raisebox{0.15ex}{$\scriptscriptstyle\mid$}}}

\newcommandx\vartarg[4][4=]{
    \ifthenelse{\equal{#2}{}}{
        \ifthenelse{\equal{#3}{}}{
            \varpi^{#4} _{\!#1}
        }{
            \varpi^{#4} _{\!#1}(#3)
            }
    }{
        \ifthenelse{\equal{#3}{}}{
            \varpi^{#4} _{\!#1}(\cdot|#2)
        }{
            \varpi^{#4} _{\!#1}(#3|#2)
        }
    }}

\newcommandx\targ[4][4=]{
    \ifthenelse{\equal{#2}{}}{
        \ifthenelse{\equal{#3}{}}{
            \pi^{#4} _{\!#1}
        }{
            \pi^{#4} _{\!#1}(#3)
            }
    }{
        \ifthenelse{\equal{#3}{}}{
            \pi^{#4} _{\!#1}(\cdot|#2)
        }{
            \pi^{#4} _{\!#1}(#3|#2)
        }
    }}

\newcommandx\interp[4][4=\interpscale]{
    \ifthenelse{\equal{#2}{}}{
        \ifthenelse{\equal{#3}{}}{
            \pi^{#4} _{#1}
        }{
            \pi^{#4} _{#1}(#3)
            }
    }{
        \ifthenelse{\equal{#3}{}}{
            \pi^{#4} _{#1}(\cdot|#2)
        }{
            \pi^{#4} _{#1}(#3|#2)
        }
    }}

\newcommandx\dpdata[4][4=]{
\ifthenelse{\equal{#2}{}}{
    \ifthenelse{\equal{#3}{}}{
        p^{d, #4} _{#1}
    }{
        p^{d, #4} _{#1}(#3)
    }
}{
    \ifthenelse{\equal{#3}{}}{
        p^{d, #4} _{#1}(\cdot|#2)
    }{
        p^{d, #4} _{#1}(#3|#2)
    }
}}

\newcommandx\hpdata[4][4=]{
\ifthenelse{\equal{#2}{}}{
    \ifthenelse{\equal{#3}{}}{
        \hat{p}^{#4} _{#1}
    }{
        \hat{p}^{#4} _{#1}(#3)
    }
}{
    \ifthenelse{\equal{#3}{}}{
        \hat{p}^{#4} _{#1}(\cdot|#2)
    }{
        \hat{p}^{#4} _{#1}(#3|#2)
    }
}}
\newcommandx\pdata[4][4=]{
    \ifthenelse{\equal{#2}{}}{
        \ifthenelse{\equal{#3}{}}{
            p^{#4} _{#1}
        }{
            p^{#4} _{#1}(#3)
        }
    }{
        \ifthenelse{\equal{#3}{}}{
            p^{#4} _{#1}(\cdot|#2 )
        }{
            p^{#4} _{#1}(#3|#2)
        }
    }}

\newcommandx\barpdata[4][4=]{
    \ifthenelse{\equal{#2}{}}{
        \ifthenelse{\equal{#3}{}}{
            \bar{p}^{#4} _{#1}
        }{
            \bar{p}^{#4} _{#1}(#3)
        }
    }{
        \ifthenelse{\equal{#3}{}}{
            \bar{p}^{#4} _{#1}(\cdot|#2 )
        }{
            \bar{p}^{#4} _{#1}(#3|#2)
        }
    }}

\newcommandx\pnoise[4][4=]{
\ifthenelse{\equal{#2}{}}{
    \ifthenelse{\equal{#3}{}}{
        \upsilon^{#4} _{#1}
    }{
        \upsilon^{#4} _{#1}(#3)
    }
}{
    \ifthenelse{\equal{#3}{}}{
        \upsilon^{#4} _{#1}(\cdot|#2 )
    }{
        \upsilon^{#4} _{#1}(#3|#2)
    }
}}

\newcommandx\ipdata[4][4=]{
\ifthenelse{\equal{#2}{}}{
    \ifthenelse{\equal{#3}{}}{
        \bar{p}^{#4} _{#1}
    }{
        \bar{p}^{#4} _{#1}(#3)
    }
}{
    \ifthenelse{\equal{#3}{}}{
        \bar{p}^{#4} _{#1}(\cdot|#2 )
    }{
        \bar{p}^{#4} _{#1}(#3|#2)
    }
}}

\newcommandx\ratemat[4][4=]{
\ifthenelse{\equal{#2}{}}{
    \ifthenelse{\equal{#3}{}}{
        Q^{#4} _{#1}
    }{
        \lambda^{#4} _{#1}(#3)
    }
}{
    \ifthenelse{\equal{#3}{}}{
        Q^{#4} _{#1}(\cdot | #2)
    }{
        Q^{#4} _{#1}(#3 | #2)
    }
}}

\newcommandx\rratemat[4][4=]{
\ifthenelse{\equal{#2}{}}{
    \ifthenelse{\equal{#3}{}}{
        \bar Q^{#4} _{#1}
    }{
        \bar\lambda^{#4} _{#1}(#3)
    }
}{
    \ifthenelse{\equal{#3}{}}{
        \bar Q^{#4} _{#1}(\cdot | #2)
    }{
        \bar Q^{#4} _{#1}(#3 | #2)
    }
}}

\newcommandx\mdm[4][4=]{
\ifthenelse{\equal{#2}{}}{
    \ifthenelse{\equal{#3}{}}{
        p^{\mathsf{d}, #4} _{#1}
    }{
        p^{\mathsf{d}, #4} _{#1}(#3)
    }
}{
    \ifthenelse{\equal{#3}{}}{
        p^{\mathsf{d}, #4} _{#1}(\cdot|#2)
    }{
        p^{\mathsf{d}, #4} _{#1}(#3|#2)
    }
}}

\newcommandx\jpdata[4][4=]{
\ifthenelse{\equal{#2}{}}{
    \ifthenelse{\equal{#3}{}}{
        \tilde{p}^{#4} _{#1}
    }{
        \tilde{p}^{#4} _{#1}(#3)
    }
}{
    \ifthenelse{\equal{#3}{}}{
        \tilde{p}^{#4} _{#1}(\cdot|#2)
    }{
        \tilde{p}^{#4} _{#1}(#3|#2)
    }
}}

\newcommandx\cpdata[4][4=]{
    \ifthenelse{\equal{#2}{}}{
        \ifthenelse{\equal{#3}{}}{
            \pi^{#4} _{#1}
        }{
            \pi^{#4} _{#1}(#3)
        }
    }{
        \ifthenelse{\equal{#3}{}}{
            \pi^{#4} _{#1}(\cdot|#2)
        }{
            \pi^{#4} _{#1}(#3|#2)
        }
    }}

  \newcommandx\potg[4][4=]{
    \ifthenelse{\equal{#2}{}}{
        \ifthenelse{\equal{#3}{}}{
            g^{#4} _{#1}
        }{
            g^{#4} _{#1}(#3)
        }
    }{
        \ifthenelse{\equal{#3}{}}{
            g^{#4} _{#1}(\cdot|#2)
        }{
            g^{#4} _{#1}(#3|#2)
        }
    }}

\newcommandx\jcpdata[4][4=]{
    \ifthenelse{\equal{#2}{}}{
        \ifthenelse{\equal{#3}{}}{
            \bar\pi^{#4} _{#1}
        }{
            \bar\pi^{#4} _{#1}(#3)
        }
    }{
        \ifthenelse{\equal{#3}{}}{
            \bar\pi^{#4} _{#1}(\cdot|#2)
        }{
            \bar\pi^{#4} _{#1}(#3|#2)
        }
    }}

\newcommandx\dtilt[4][4=]{
    \ifthenelse{\equal{#2}{}}{
        \ifthenelse{\equal{#3}{}}{
            \pi^{d, #4} _{#1}
        }{
            \pi^{d, #4} _{#1}(#3)
        }
    }{
        \ifthenelse{\equal{#3}{}}{
            \pi^{d, #4} _{#1}(\cdot|#2)
        }{
            \pi^{d, #4} _{#1}(#3|#2)
        }
    }}

\newcommandx\tilt[4][4=]{
    \ifthenelse{\equal{#2}{}}{
        \ifthenelse{\equal{#3}{}}{
            \pi^{#4} _{#1}
        }{
            \pi^{#4} _{#1}(#3)
        }
    }{
        \ifthenelse{\equal{#3}{}}{
            \pi^{#4} _{#1}(\cdot|#2)
        }{
            \pi^{#4} _{#1}(#3|#2)
        }
    }}

\newcommand\updata[3]{
    \ifthenelse{\equal{#2}{}}{
        \ifthenelse{\equal{#3}{}}{
            \bar{p}_{#1}
        }{
            \bar{p}_{#1}(#3)
        }
    }{
        \ifthenelse{\equal{#3}{}}{
            \bar{p}_{#1}(\cdot|#2)
        }{
            \bar{p}_{#1}(#3|#2)
        }
    }}

\newcommand\phat[3]{
    \ifthenelse{\equal{#2}{}}{
        \ifthenelse{\equal{#3}{}}{
            \hat{p}_{#1}
        }{
            \hat{p}_{#1}(#3)
        }
    }{
        \ifthenelse{\equal{#3}{}}{
            \hat{p}_{#1}(\cdot|#2)
        }{
            \hat{p}_{#1}(#3|#2)
        }
    }}

\newcommandx\dfw[4][4=]{
        \ifthenelse{\equal{#3}{}}{
            q^{d, #4} _{\smash{#1}}(\cdot|#2)
        }{
            q^{d, #4} _{\smash{#1}}(#3|#2)
        }
    }

\newcommandx\fw[4][4=]{
    \ifthenelse{\equal{#2}{}}{
        \ifthenelse{\equal{#3}{}}{
            q^{#4} _{#1}
        }{
            q^{#4} _{#1}(#3)
        }
        }{
        \ifthenelse{\equal{#3}{}}{
            q^{#4} _{\smash{#1}}(\cdot | #2 )
        }{
            q^{#4} _{\smash{#1}}(#3 | #2 )
        }
        }
    }

\newcommandx\barfw[4][4=]{
    \ifthenelse{\equal{#2}{}}{
        \ifthenelse{\equal{#3}{}}{
            \bar{q}^{#4} _{#1}
        }{
            \bar{q}^{#4} _{#1}(#3)
        }
        }{
        \ifthenelse{\equal{#3}{}}{
            \bar{q}^{#4} _{\smash{#1}}(\cdot | #2 )
        }{
            \bar{q}^{#4} _{\smash{#1}}(#3 | #2 )
        }
        }
    }
\newcommandx\fwp[3][3=]{
        \ifthenelse{\equal{#3}{}}{
            \bq_{\smash{#1}}(#2)
        }{
            \bq^{#3}_{\smash{#1}}(#2)
        }
    }

\newcommandx\sfwp[3][3=]{
    \ifthenelse{\equal{#3}{}}{
        \tilde\bq_{\smash{#1}}(#2)
    }{
        \tilde\bq^{#3}_{\smash{#1}}(#2)
    }
}

\newcommandx\denoiser[5][4=, 5=0]{
    \ifthenelse{\equal{#2}{}}{
        \ifthenelse{\equal{#3}{}}{
            \ifthenelse{\equal{#1}{}}{
                \hat{\bx}^{#4}_{#5}
            }{
                \hat\bx^{#4}_{#5}(\cdot, #1)
            }
        }{
            \hat\bx^{#4} _{#5}(#3, #1)
        }
    }{
        \ifthenelse{\equal{#3}{}}{
            \hat\bx^{#4} _{#5}(\cdot, #1|#2)
        }{
            \hat\bx^{#4} _{#5}(#3, #1|#2)
        }
    }
}

\newcommandx\matrixdenoiser[5][4=, 5=0]{
    \ifthenelse{\equal{#2}{}}{
        \ifthenelse{\equal{#3}{}}{
            \hat\bx_{0\tbar #1}(\cdot)
        }{
            \hat\bx_{0\tbar #1}(#3)
        }
    }{
        \ifthenelse{\equal{#3}{}}{
            \hat\bx_{0\tbar #1}(\cdot|#2)
        }{
            \hat\bx_{0\tbar #1}(#3|#2)
        }
    }
}

\newcommandx\loodenoiser[5][4=, 5=0]{
    \ifthenelse{\equal{#2}{}}{
        \ifthenelse{\equal{#3}{}}{
            \hat\bx^{\loo}_{0\tbar #1}(\cdot)
        }{
            \hat\bx^{\loo}_{0\tbar #1}(#3)
        }
    }{
        \ifthenelse{\equal{#3}{}}{
            \hat\bx^{\loo}_{0\tbar #1}(\cdot|#2)
        }{
            \hat\bx^{\loo}_{0\tbar #1}(#3|#2)
        }
    }
}

    \newcommandx\hdenoiser[4][4=]{
    \ifthenelse{\equal{#2}{}}{
        \ifthenelse{\equal{#3}{}}{
            \hat{D}^{#4}_{#1}
        }{
            \hat{D}^{#4} _{#1}(#3)
        }
    }{
        \ifthenelse{\equal{#3}{}}{
            \hat{D}^{#4} _{#1}(\cdot|#2)
        }{
            \hat{D}^{#4} _{#1}(#3|#2)
        }
    }}

\newcommandx\epspred[4][4=]{
    \ifthenelse{\equal{#2}{}}{
        \ifthenelse{\equal{#3}{}}{
            \varepsilon^{#4}_{#1}
        }{
            \varepsilon^{#4} _{#1}(#3)
        }
    }{
        \ifthenelse{\equal{#3}{}}{
            \varepsilon^{#4} _{#1}(\cdot|#2)
        }{
            \varepsilon^{#4} _{#1}(#3|#2)
        }
    }}

\newcommand\clf[3]{
    \ifthenelse{\equal{#2}{}}{
        g_{#1}(#3|\cdot)
    }{
        g _{#1}(#3|#2)
    }
}

\newcommand\cfgdist[3]{
    \ifthenelse{\equal{#2}{}}{
        p^w _{#1}(#3|\cdot)
    }{
        p^w _{#1}(#3|#2)
    }
}

\newcommand\cscore[3]{
    \ifthenelse{\equal{#2}{}}{
        \ifthenelse{\equal{#3}{}}{
            s _{#1}
        }{
            s _{#1}(#3)
        }
    }{
        \ifthenelse{\equal{#3}{}}{
            s _{#1}(\cdot|#2)
        }{
            s _{#1}(#3|#2)
        }
    }}

\def\interpscale{\eta}

\def\bx{x}

\def\bq{\mathbf{q}}

\def\param{\theta}

\newcommandx{\hpredx}[3][2=0,3=\param]{\smash{m^{#3} _{#2|#1}}}
\newcommandx{\predx}[2][2=0]{\smash{m _{#2|#1}}}
\newcommandx{\prednoise}[2][2=\param]{\smash{\epsilon^{#2} _{#1}}}

\newcommandx\score[4][4=]{
\ifthenelse{\equal{#2}{}}{
    \ifthenelse{\equal{#3}{}}{
        s^{#4} _{#1}
    }{
        s^{#4} _{#1}(#3)
    }
}{
    \ifthenelse{\equal{#3}{}}{
        s^{#4} _{#1}(\cdot|#2)
    }{
        s^{#4} _{#1}(#3|#2)
    }
}}

\newcommand{\ccint}[1]{\left[#1\right]}

\def\bfpi{\boldsymbol{\pi}}
\def\denoiserD{\mathbf{d}}
\newcommand{\denoiserDD}[1]{\denoiserD^{#1}}
\def\looo{\mathrm{loo}}
\def\looD{\denoiserD^{\looo}}
\newcommand{\looDD}[1]
{\denoiserD^{\looo,#1}}
\newcommand{\wlooDD}[1]
{\widetilde\denoiserD^{\looo,#1}}
\newcommand{\simplex}{\boldsymbol{\Delta}}

\def\baP{\bar{\mathbb{P}}}
\def\baX{\bar{X}}
\def\bap{\bar{p}}

\newmdenv[
    backgroundcolor=gray!5,
    linecolor=gray!35,
    linewidth=0.6pt,
    roundcorner=2pt,
    innerleftmargin=8pt,
    innerrightmargin=8pt,
    innertopmargin=6pt,
    innerbottommargin=6pt,
    skipabove=6pt,
    skipbelow=8pt
]{proofstatement}

\newcommand{\backtostatement}[1]{%
    \par\noindent\hyperref[#1]{\textit{Back to \Cref*{#1}.}}%
    \par\smallskip
}

\newcommand{\restatedstatement}[1]{%
    \noindent\textbf{\Cref*{#1}.}\par\smallskip
}

\definecolor{targetframe}{RGB}{35,82,124}
\definecolor{targetbg}{RGB}{245,248,252}
\definecolor{jointshade}{RGB}{72,78,158}
\definecolor{lossframe}{RGB}{142,82,36}
\definecolor{lossbg}{RGB}{255,249,239}

\title{Iterative Value-Guided Tilting for Fine-Tuning Discrete Diffusion Models}
                \iclrfinalcopy

\author{%
\textbf{Jawad Chemaou\textsuperscript{*,1}, Le-Tuyet-Nhi Pham\textsuperscript{*,1}, Giovanni Conforti\textsuperscript{2}}\\
    \textbf{Eric Moulines\textsuperscript{4,5}, Yazid Janati\textsuperscript{3}, Alain Durmus\textsuperscript{1}}\\[0.5ex]
    {\normalfont\textsuperscript{1}CMAP, \'Ecole polytechnique\qquad
    \textsuperscript{2}Universit\`a degli Studi di Padova}\\
    {\normalfont\textsuperscript{3}Institute of Foundation Models\qquad
    \textsuperscript{4}MBZUAI\qquad\textsuperscript{5}EPITA}\\
    {\normalfont\textsuperscript{*}Equal contribution}
}
\date{}

\begin{document}
\raggedbottom
\maketitle
\begingroup
\renewcommand{\thefootnote}{}
\footnotetext{\textbf{Code:}
\href{https://github.com/jawad-chemaou/ivt}
{\nolinkurl{github.com/jawad-chemaou/ivt}}}
\endgroup
\lhead{}

\begin{abstract}
Discrete diffusion models have demonstrated considerable success across generative tasks ranging from natural language to biological sequences.
However, fine-tuning these models on fine-grained black-box rewards, such as binding affinity or molecular property scores, remains challenging.
We propose a novel algorithm for discrete diffusion models that requires only black-box reward evaluations and iteratively alternates between learning a soft-value function from samples of the current model and updating the generative model using the resulting value estimates.
This iterative procedure progressively steers the model toward higher-reward distributions without requiring reward gradients or a pre-collected reward-labeled dataset.
We validate our method on DNA sequence design, protein inverse folding, and sentiment-controlled text generation, where it achieves competitive results using only black-box reward evaluations. Using a simple two-dimensional example, we further illustrate the benefit of successive rounds of value estimation and model optimization over a single optimization round.
\end{abstract}

    \addtocontents{toc}{\protect\setcounter{tocdepth}{-1}}
\section{Introduction}

Discrete diffusion models have emerged as powerful generative models for a wide range of discrete data, including natural language and biological sequences
\citep{austin2021structured,campbell2022continuous,lou2024discrete,sahoo2024simple,shi2024simplified}.
In this work, we consider the problem of adapting such models to a specific downstream objective.
More precisely, starting from a pretrained base model with associated data distribution $p_0^{\mathrm{base}}$, our goal is to generate samples attaining high values of a black-box reward function $r$, having only access to evaluations of $r$.

A standard formalization of this problem is KL-regularized reward maximization. For $A>0$, its solution is
\begin{equation}
    p_0^A
    =
    \operatorname*{arg\,max}_{p}
    \left\{
        \E_{X_0\sim p}[r(X_0)]
        -\frac{1}{A}\KL\!\left(p\,\|\,p_0^{\mathrm{base}}\right)
    \right\}
    \propto
    p_0^{\mathrm{base}}\rme^{A r}\eqsp,
    \label{eq:reward_tilted_distribution}
\end{equation}
where $A$ controls the strength of the reward tilt, with $A=0$ corresponding to the base distribution.
Most existing approaches seek to adapt the pretrained model so as to approximately sample from $p_0^A$, relying, for instance, on inference-time reward guidance \citep{li2024derivativefree,wan2026dgm}, differentiable reward optimization, or policy-gradient methods
\citep{wang2024drakes,su2025vidd,han2025sdpo}.

A fundamental difficulty arises when high-reward configurations have very small probability under the pretrained model.
In this regime, the tilted target $p_0^A$ may be substantially different from $p_0^{\mathrm{base}}$, so that samples from the base model provide little information about the regions on which the target distribution concentrates.
Directly adapting the model to $p_0^A$ can therefore become statistically and computationally challenging.
This phenomenon is closely related to rare-event simulation, where one similarly seeks to characterize or sample from regions that have very small probability under a reference distribution
\citep{bucklew2004introduction,rubino2009rare,cerou2007adaptive}.
In the simplest rare-event setting, the reference distribution plays the role of $p_0^{\mathrm{base}}$, while the exponential weight $\rme^{Ar}$ is replaced by an indicator of a rare event.

To mitigate this distributional mismatch, we propose an annealing strategy.
Building on recent work on iterative reward tilting
\citep{potaptchik2025tilt,pachebat2025iterative,chen2026discrete},
we connect $p_0^{\mathrm{base}}$ to $p_0^A$ through a sequence of intermediate distributions with progressively increasing reward tilt.
Rather than attempting to reach the final target in a single adaptation step, the model is successively fine-tuned along this sequence, so that each update only needs to bridge a moderate distributional shift.

Our contributions are fourfold.
\begin{enumerate}[wide,label=$\bullet$,itemsep=1pt]

    \item
    We introduce Iterative Value-Guided Tilting (IVT), a reward-based fine-tuning framework for discrete diffusion models that requires only black-box reward evaluations and does not backpropagate through $r$. IVT connects the pretrained distribution $p_0^{\mathrm{base}}$ to the target $p_0^A$ through intermediate distributions with progressively increasing reward tilt. At each stage, samples from the current model are evaluated by the reward oracle and used to learn a soft-value function that specifies how the denoiser should change. The resulting denoiser serves as the target for updating the generative model.

    \item
    Building on the coordinate-wise characterization of the denoising posterior established in \citet{wan2026dgm}, we express each local reward tilt through a function whose output mirrors the structure of the denoiser’s output and specifies how it should change from one phase to the next. For a sequence of length $\len$ and vocabulary size $\vocab$, a single network predicts the $\len\times\vocab$ table of corrections in one forward pass, rather than through separate evaluations for each position and candidate token.
    \item
    For the exact-update version of IVT, we establish a convergence guarantee for masked discrete diffusion models, characterizing the propagation of initialization, critic and model-distillation errors across tilting steps. We establish a total variation bound in terms of the cumulative approximation errors along the tilt path, together with a complementary convergence guarantee in KL divergence.

    \item
    We evaluate IVT on DNA sequence design, protein inverse folding, and sentiment-controlled text generation, obtaining competitive results using only black-box reward evaluations for fine-tuning. In controlled two-dimensional experiments where high-reward regions are rarely sampled under the base distribution, we show that multiple successive tilt rounds yield a better approximation of the reward-tilted target than a single large tilt under matched compute budgets.

\end{enumerate}

\paragraph{Notation.}
We consider a discrete state space of the form $\msx=\msv^L$, where $\msv=\{\onehot{1},\ldots,\onehot{K}\}$, $\onehot{k}$ is the $k$-th standard basis vector of $\R^K$, and $L\geq1$. For text generation, $K$ corresponds to the vocabulary size and $L$ to the sequence length. For any positive integer $n$, we write $[n]=\{1,\ldots,n\}$ and denote by $\simplex_n$ the probability simplex in $\R^n$. Simplex over elements of $\msv$ is also denoted by $\simplex_{\msv}$. For masked diffusion, the mask token is defined once and for all as $\mask\eqdef\onehot{\vocab}$, and $\bar\msv\eqdef\msv\setminus\{\mask\}$ denotes the clean vocabulary. In that case, for $x\in\msx$, we write $\mathcal M(x)\eqdef\{\ell\in[L]:x^\ell=\mask\}$ for the set of its masked positions. We write $\ps{\cdot}{\cdot}$ for the Euclidean scalar product on $\R^K$ and $\updelta_x$ for the Dirac mass at $x$. Random sequences are denoted by upper-case letters and their realizations by lower-case letters. For $x\in\msx$, we denote by $x^\ell$ its $\ell$-th component and $x^{-\ell}$ the sequence obtained from $x$ by removing its $\ell$-th component. Finally, for $y\in\msv$, we write $x^{\ell\to y}$ for the sequence obtained from $x$ by replacing its $\ell$-th component $x^\ell$ with $y$.
\section{Preliminaries on discrete diffusion models}
Discrete diffusion models generate samples by reversing a Markov noising process that progressively transforms the data distribution into a simple reference distribution
\citep{austin2021structured,campbell2022continuous,sun2023scorebased,lou2024discrete}.
We consider a data distribution $\pdataD_0$ on $\msx$ and review how to construct a generative distribution $\pbaseD_0$ that approximates $\pdataD_0$ through a discrete diffusion model.

We normalize diffusion time to $[0,1]$ and consider a continuous-time Markov chain initialized at $X_0\sim\pdataD_0$, whose coordinates evolve independently conditional on the initial state.
For $0\leq s<t\leq1$, its transition probabilities are
\begin{equation}
    \textstyle
    \label{eq:forward_transition}
        q_{t\tbar s}(x_t\mid x_s)
        =\prod_{\ell=1}^L q_{t\tbar s}^{\ell}(x_t^{\ell}\mid x_s^{\ell}) \eqsp, \quad 
        q_{t\tbar s}^{\ell}(v\mid u)
        =\alpha_{t\tbar s}\,\updelta_u(v)
        +(1-\alpha_{t\tbar s})\,\bfpi(v) \eqsp,
        \qquad u,v\in\msv \eqsp,
\end{equation}
where $\bfpi\in\simplex_{\msv}$ is a reference distribution and $\alpha_{t\tbar s}=\alpha_t/\alpha_s$.
The noise schedule $\alpha$ is supposed to be non-increasing on $[0,1]$, and satisfies $\alpha_0=1$, $\alpha_1=0$.
Typical choices are $\alpha_t=1-t$ and either the uniform reference distribution or the absorbing-mask reference distribution $\bfpi=\updelta_{\mask}$.
In the latter case, data sequences take values in $\bar\msv^L$.
The time-$t$ marginal is $  \pdataD_t(x_t)
    =\sum_{x_0\in\msx}\pdataD_0(x_0)
      \prod_{\ell=1}^L q_{t\tbar0}^{\ell}(x_t^{\ell}\mid x_0^{\ell}),
    \qquad \pdataD_1=\bfpi^{\otimes L}$.
With this notation, it can be easily shown using Bayes' rule that the reversed process is also Markov, with transition probabilities $ p_{s\tbar t}^{\mathrm{data}}(x_s\mid x_t)
    =\pdataD_s(x_s)q_{t\tbar s}(x_t\mid x_s)/\pdataD_t(x_t)$.
Thus, exact reverse sampling transports $\bfpi^{\otimes L}$ back to $\pdataD_0$.
These transitions are generally intractable, motivating learned approximations.

To approximate the reverse dynamics, two important objects are the denoising posterior and the leave-one-out (LOO) posterior \citep{gourevitch2026uniform}, defined token-wise, for $t\in[0,1]$, $x_t\in\msx$, $y\in\msv$ and $\ell\in[L]$, respectively, by
\begin{equation}
        \ps{y}{\denoiserDD{\ell}_t(x_t)}
        \eqdef\P(X_0^{\ell}=y\mid X_t=x_t)\eqsp, \quad 
        \ps{y}{\looDD{\ell}_t(x_t^{-\ell})}
        \eqdef\P(X_0^{\ell}=y\mid X_t^{-\ell}=x_t^{-\ell})\eqsp,
\end{equation}
where all conditional distributions below are defined on conditioning events of positive probability.
Collecting these vectors over $\ell$ gives maps $\denoiserD_t,\looD_t:\msx\to\simplex_{\msv}^L$. We write the full LOO table as $\looD_t(x_t)\eqdef(\looDD{\ell}_t(x_t^{-\ell}))_{\ell=1}^L,$
so $\looD_t$ takes the full corrupted sequence $x_t$ as input, while its $\ell$th row depends only on $x_t^{-\ell}$. These are exact quantities determined by the data distribution and the forward process, rather than learned functions. Equivalently, they are conditional expectations of the one-hot encoding of each clean token. These functions are related by simple conversion formulae; see \Cref{app:relation_denoiser_loo}.

Given a learned approximation $\denoiserD_t^{\mathrm{base}}$ of the denoising posterior, the generative distribution is defined by reversing the forward process with transitions that average over the conditional bridges $q_{s\tbar0,t}(x_s\mid x_0,x_t)$, for $0\leq s<t\leq1$:
\begin{equation}
    \label{eq:reverse_transition}
    p_{s\tbar t}^{\mathrm{base}}(x_s\mid x_t)
    =\prod_{\ell=1}^L
        \sum_{y\in\msv}
        \ps{y}{\denoiserDD{\mathrm{base},\ell}_t(x_t)}
        q_{s\tbar0,t}^{\ell}(x_s^{\ell}\mid\updelta_y,x_t^{\ell}) \eqsp.
\end{equation}
Here for $\mu=(\mu^1,\ldots,\mu^L)\in\simplex_{\msv}^L$, $s,t\in[0,1]$ with $s<t$, $x_s,x_t\in\msx$, we define the extended bridge as
$q_{s\tbar0,t}(x_s\mid\mu,x_t)=\prod_{\ell=1}^L q_{s\tbar0,t}^{\ell}(x_s^{\ell}\mid\mu^{\ell},x_t^{\ell})$, with
\begin{equation}
    \label{eq:extended_bridge}
    q_{s\tbar0,t}^{\ell}(z\mid\mu^{\ell},v)
    =\frac{q_{t\tbar s}^{\ell}(v\mid z)
           [\alpha_s\mu^{\ell}(z)+(1-\alpha_s)\bfpi(z)]}
          {\alpha_t\mu^{\ell}(v)+(1-\alpha_t)\bfpi(v)} \eqsp, \quad z,v \in \msv \eqsp.
\end{equation}
Note that for $\mu^{\ell}=\updelta_y$, for $y\in\msv$, it is the conditional law of $X_s^{\ell}$ given $X_0^{\ell}=y$ and $X_t^{\ell}=v$.
In particular, using the exact posteriors yields the exact token-wise reverse marginals, although their product generally differs from the joint reverse transition $p_{s\mid t}$.

Given a time grid $0=t_0<t_1<\cdots<t_N=1$, generation starts from $\bfpi^{\otimes L}$ and applies \eqref{eq:reverse_transition} in decreasing time order.
Denoting by $x_n$ the state at grid time $t_n$, the resulting output distribution is
\(
    \label{eq:base_generative_distribution}
    \pbaseD_0(x_0)
    =\sum_{x_1,\ldots,x_N\in\msx}
      \bfpi^{\otimes L}(x_N)
      \prod_{n=0}^{N-1}
      p_{t_n\tbar t_{n+1}}^{\mathrm{base}}(x_n\mid x_{n+1}),
\)
We refer to the intermediate marginals of this generative chain as $\pbaseD_{t_n}$. Note, however, that the forward marginals $p_t^0$ need not coincide with the intermediate marginals $\pbaseD_t$ of the discretized generative chain.

In the next section, we consider a reward function $r:\msx\to\R$ and the corresponding reward-tilted distribution $p_0^A$ defined in \eqref{eq:reward_tilted_distribution}.
We present then our method to sample from this distribution by iteratively tilting the base generative model $\pbaseD_0$.

\section{Iterative Value-Guided Tilting (IVT)}

\paragraph{The reward-tilted path.}
Recall that our objective is to adapt the base distribution $p_0^{\mathrm{base}}$ toward the exponentially reward-tilted target
\(
p_0^A(x_0)
\propto
p_0^{\mathrm{base}}(x_0)\,
\rme^{A r(x_0)}.
\)
Rather than constructing a model targeting \(p_0^A\) in a single step, we consider the entire family of reward-tilted distributions
\begin{equation}
    \label{eq:tilted-path}
    p_0^a(x_0)
    \propto
    p_0^{\mathrm{base}}(x_0)\,
    \rme^{a r(x_0)},
    \quad
    a\in[0,A] \eqsp.
\end{equation}

The parameter $a$ continuously controls the strength of the reward tilt: $p_0^0=p_0^{\mathrm{base}}$, while $p_0^A$ is the desired final distribution. This type of progressive reward tilting has recently been considered for fine-tuning both continuous and discrete diffusion models 
\citep{potaptchik2025tilt,pachebat2025iterative,chen2026discrete}.

We discretize this path using a sequence of increasing tilt levels
\(
0=a_0<a_1<\cdots<a_J=A,
\)
and write
\(
\delta_j\coloneqq a_{j+1}-a_j
\)
for the tilt increment at stage \(j\). To describe a generic transition along this path, we write \(a\) for the current tilt level and \(\delta\) for the additional tilt. Consecutive distributions then satisfy
\(
    p_0^{a+\delta}(x_0)
    \propto
    p_0^a(x_0)\,
    \rme^{\delta r(x_0)}.
\)
Hence, rather than tackling the potentially difficult problem of moving directly from $p_0^{\mathrm{base}}$ to $p_0^A$, we decompose it into a sequence of smaller problems: at each step, given a diffusion model targeting $p_0^a$, we construct one targeting the slightly more tilted distribution $p_0^{a+\delta}$. We explain later why composing several such local updates is preferable to applying the full tilt \(A\) in a single step.

We first study this generic local transition \(a\to a+\delta\), independently of the choice of tilt schedule.
The associated transitions and marginals are denoted by $p_{s\tbar t}^a$ and $p_t^a$, respectively. More generally, we use a superscript $a$ to denote quantities associated with the current model.

\paragraph{A local reward-tilting step.}
Suppose that we have access to a discrete diffusion model targeting
$p_0^a$, with an associated forward process whose transitions are $(q_{t\tbar
s})_{s<t,\,s,t\in[0,1]}$, \ie, we have an approximation of the corresponding denoising posterior or LOO posterior. Our goal is to obtain the corresponding approximation for a model targeting $p_0^{a+\delta}$. The construction can be expressed in terms of either the denoising posterior or the LOO posterior. To simplify the presentation, we relate here the denoising posterior associated with $p_0^{a+\delta}$ to that associated with $p_0^a$. The corresponding construction for consecutive LOO posteriors is given in \Cref{app:loo-tilting}.

We begin by relating the reverse transitions of the model targeting $p_0^a$ to those of the model targeting $p_0^{a+\delta}$. By the definition of the forward marginals at time $t$, for any $x_t$ such that $p_t^a(x_t)>0$, we have
\begin{equation}
    \textstyle
    \label{eq:tilted-time-marginal}
    p_t^{a+\delta}(x_t)
\propto
\rme^{H_t^{a}(x_t)}\,
p_t^a(x_t) \eqsp, \text{ where } H_t^{a}(x_t)
=
\log \sum_{x_0 \in \msv^L} p_{0\tbar t}^{a}(x_0\mid x_t) \rme^{\delta r(x_0)}\eqsp. 
\end{equation}
A direct proof is given in \Cref{app:proof-tilted-time-marginal}.
We refer to $H_t^a$ as the \emph{soft-value function} at time $t$ and tilt $a$, and extend this definition by setting $H_0^a = \delta r$. Bayes' rule then gives
\begin{equation}
\label{eq:tilted-posterior}
p_{s\tbar t}^{a+\delta}(x_s\mid x_t)
=
\rme^{H_s^a(x_s) - H_t^{a}(x_t)}
p_{s\tbar t}^{a}(x_s\mid x_t)\eqsp.
\end{equation}

Thus, given a diffusion model targeting $p_0^a$ that approximates the reverse transitions $p_{s\tbar t}^{a}$, transforming it into one targeting the next tilted distribution $p_0^{a+\delta}$ amounts to estimating the corresponding soft-value function. In particular, since our current model approximates \(p_{0\tbar t}^{a}(x_0\mid x_t)\), knowledge of this soft-value function allows us to construct the corresponding target $p_{0\tbar t}^{a+\delta}(x_0\mid x_t)$ directly. However, estimating the soft-value function is challenging in high-dimensional spaces, as it requires averaging over all possible configurations of the clean sequence $x_0$. An alternative is to relate the denoiser associated with $p_0^a$ directly to the one associated with $p_0^{a+\delta}$. We establish this relationship by reformulating a result of \citet{wan2026dgm}.
Define the \emph{conditional soft value} at time $t$ and tilt $a$, denoted by $h_t^{a}$, for $\ell \in [L]$, $x_0^{\ell} \in\msv$, and $x_t \in\msx$, as
\begin{equation}
\label{eq:token-denoiser-update}
h_t^{a,\ell}(x_0^\ell;x_t)
\coloneqq
\log \frac{
\displaystyle \sum_{x_0^{-\ell} \in\msv^{L-1}}
\rme^{\delta r(x_0)}p_{0\tbar t}^{a}(x_0\mid x_t)
}{
\ps{x_0^{\ell}}{\denoiserD_t^{a,\ell}(x_t)}
} \eqsp,
\end{equation}
whenever $\ps{x_0^{\ell}}{\denoiserD_t^{a,\ell}(x_t)}>0$.
Indeed, if $(X_t^a)_{t\in\ccint{0,1}}$ is the forward process starting from $p_0^a$, then
\(
h_t^{a,\ell}(x_0^\ell;x_t)
=
\log \PE\ [
\rme^{\delta r(X_0^a)}
\mid X_t^a=x_t,\,X_0^{a,\ell}=x_0^{\ell}
].
\)
When \(\ps{x_0^\ell}{\denoiserD_t^{a,\ell}(x_t)}=0\), we assign \(h_t^{a,\ell}(x_0^\ell;x_t)\) any finite value, e.g. zero, since the corresponding term vanishes in all identities below. Equivalently, vocabulary sums may be restricted to the support of \(\denoiserD_t^{a,\ell}(x_t)\). For example, for masked diffusion, this occurs whenever \(x_t^\ell\) is unmasked and \(x_0^\ell\neq x_t^\ell\).
\begin{mdframed}[
    backgroundcolor=gray!5,
    linecolor=gray!45,
    linewidth=0.6pt,
    roundcorner=2pt,
    innerleftmargin=8pt,
    innerrightmargin=8pt,
    innertopmargin=6pt,
    innerbottommargin=6pt
]
Let $\ell\in[L]$. Then, for $x_t\in\msx$, the denoiser at tilt level $a+\delta$ satisfies the following identity.
\begin{equation}
\label{eq:token-tilt}
\denoiserD_t^{a+\delta,\ell}(x_t)
= \sum_{j \in [K]}
\frac{
\ps{\bfe^j}{\denoiserD_t^{a,\ell}( x_t)}\,
\exp(h_t^{a,\ell}(\bfe^j;x_t)) \ \bfe^j
}{
\displaystyle
\sum_{j'\in[K]}
\ps{\bfe^{j'}}{\denoiserD_t^{a,\ell}( x_t)}\,
\exp(h_t^{a,\ell}(\bfe^{j'};x_t))
}\eqsp.
\end{equation}

\end{mdframed}
The detailed derivation is given in \Cref{app:proofs}. 

\begin{wrapfigure}{r}{0.42\columnwidth}

\vspace{-0.\baselineskip}

\refstepcounter{algorithm}
\label{alg:meta}

\hrule
\vspace{3pt}
\noindent
\textbf{Algorithm \thealgorithm} Iterative value-guided tilting
\vspace{-1pt}
\hrule
\vspace{4pt}

\begin{algorithmic}[1]
\REQUIRE Tilt levels $0=a_0<a_1<\cdots<a_J=A$,
initial model $\theta_{a_0}$

\FOR{$j=0,\ldots,J-1$}
    \STATE Set $\delta_j=a_{j+1}-a_j$
    \STATE Sample a bank of rollouts $X_0^{(i)}\sim p_0^{\theta_{a_j}}$ and evaluate $r(X_0^{(i)})$
    \STATE Learn $h_t^{\varphi_{a_j},\ell}$ under the current model $\theta_{a_j}$
    \STATE Construct $\widetilde{\denoiserD}_t^{a_{j+1},\ell}(X_t)$ from corrupted versions $X_t$ of the rollout samples
    \STATE Distill $\widetilde{\denoiserD}_t^{a_{j+1},\ell}$ into $\theta_{a_{j+1}}$
\ENDFOR
\end{algorithmic}

\vspace{3pt}
\hrule
\vspace{-3\baselineskip}
\end{wrapfigure}

Given an approximate conditional soft value $h_t^{\varphi_a,\ell}$ and denoiser $\denoiserD_t^{\theta_a,\ell}$, we define $\widetilde{\denoiserD}_t^{a+\delta,\ell}$ by the plug-in version of \eqref{eq:token-tilt}, replacing $h_t^{a,\ell}$ and $\denoiserD_t^{a,\ell}$ with their approximations $h_t^{\varphi_a,\ell}$ and $\denoiserD_t^{\theta_a,\ell}$. This provides a teacher target that we distill into a new model $\denoiserD_t^{\theta_{a+\delta}}$. We next describe this distillation step and the overall iterative tilting procedure, before discussing how the conditional soft value is learned.

\paragraph{Completing an iterative tilting step: distilling the teacher into the student.}
Recall that we assume access to an approximate model $h^{\varphi_a}_t$ for the conditional soft value $h_t^{a}$ and an approximate denoiser $\denoiserD_t^{\theta_a}$ for $\denoiserD_t^{a}$, with respective parameters $\varphi_a,\theta_a$.
These approximations define the teacher target $\widetilde{\denoiserD}_t^{a+\delta}$ through the plug-in construction in \eqref{eq:token-tilt}. We distill this target into a new approximate denoiser $\denoiserD_t^{\theta_{a+\delta}}$ by minimizing the time-weighted loss
\(
\mathrm{L}_{\mathrm{model}}(\theta_{a+\delta})
=
\int_0^1 \eta_t\, \mathbb E
[
\KL(
\widetilde{\denoiserD}_t^{a+\delta}(X_t^{\theta_a})
\,||\,
\denoiserD_t^{\theta_{a+\delta}}(X_t^{\theta_a})
)
] \, \rmd t ,
\)
where $\eta:(0,1)\to(0,\infty)$ controls the relative contribution of different diffusion times. For masked diffusion, we use the standard weighting $\eta_t=-\dot{\alpha}_t/(1-\alpha_t)$ induced by the continuous-time diffusion objective. Here, $(X_t^{\theta_a})_{t\in\ccint{0,1}}$ is the forward process starting from $p_0^{\theta_a}$, and the expectation is taken over the randomness of this process. In practice, we approximate this objective by sampling a batch of rollouts from the current model $\theta_a$ and then sampling a time $t$ uniformly at random for each rollout, weighting each term by $\eta_t$. The KL divergence is computed token-wise and averaged across tokens.
Indeed, since both the model approximations of our denoisers are assumed to be parameterized in factorized form, the KL divergence decomposes across positions, giving
\begin{equation}
    \label{def:kl_model_loss}
\boxed{
\mathrm{L}_{\mathrm{model}}(\theta_{a+\delta})
=
\int_0^1 \eta_t\,
\mathbb E_{\substack{
X_0\sim p_0^{\theta_a},\\
X_t\sim q_{t\tbar 0}(\cdot\tbar X_0)
}}
\left[
\sum_{\ell=1}^L
\KL\!\left(
\widetilde{\denoiserD}_t^{a+\delta,\ell}(X_t)
\,\middle\|\,
\denoiserD_t^{\theta_{a+\delta},\ell}(X_t)
\right)
\right] \, \rmd t.
}
\end{equation}

Assuming that, at each stage $j$, an approximation $h_t^{\varphi_{a_j},\ell}$ of the conditional soft value is available, we can iterate this procedure to obtain a sequence of models $\denoiserD_t^{\theta_{a_j}}$ approximating the denoisers $\denoiserD_t^{a_j}$ at tilt levels $a_j$, for $j=0,\ldots,J$. We call this method Iterative Value-Guided Tilting (IVT) and summarize it in \Cref{alg:meta}, as well as give a practical and more detailed version of it in \Cref{alg:practical-ivt}. The next section describes how to learn the conditional soft value $h_t^{a,\ell}$ used to construct the distillation target.

\section{Learning the conditional soft value}
\label{sec:learning-soft-value}
We now describe how to learn the conditional soft value used in the plug-in version of \eqref{eq:token-tilt}. Throughout this section, we fix a tilt level $a\in[0,A)$ and an increment $\delta>0$ such that $a+\delta\leq A$, and use the factorized forward process in \eqref{eq:forward_transition}.

\paragraph{Exact regression for the exponentiated conditional soft value.}

By definition, the exponential of the conditional soft value is a conditional mean:
$
\rme^{h_t^{a,\ell}(y;x_t)}
=
\E\!\left[
\rme^{\delta r(X_0^a)}
\mid X_t^a=x_t,\,X_0^{a,\ell}=y
\right].
$
Thus, squared-error regression of $\rme^{h_t^{\varphi_a,\ell}}$ against
$\rme^{\delta r(X_0^a)}$ may be used to recover this conditional mean.
We use the vector parameterization
$
h_t^{\varphi_a}(x_0;x_t)
=
\bigl(h_t^{\varphi_a,1}(x_0^1;x_t),\ldots,
h_t^{\varphi_a,L}(x_0^L;x_t)\bigr).
$
This parameterization learns, similarly to a denoising posterior, a function
from $\msx$ to $\rset^{L\times K}$. Let
$(X_t^{\theta_a})_{t\in[0,1]}$ be the forward process starting from
$p_0^{\theta_a}$. Taking the expectation over the randomness of this process
gives the quadratic loss
\begin{equation}
\label{def:critic_quadratic_loss}
    \mathrm{L}_2(\varphi_a)
    \eqdef
    \int_0^1 \eta_t\,\E\!\left[
        \sum_{\ell=1}^L
        \left(
            \rme^{h_t^{\varphi_a,\ell}(X_0^{\theta_a,\ell};X_t^{\theta_a})}
            -\rme^{\delta r(X_0^{\theta_a})}
        \right)^2
    \right]\rmd t\eqsp.
\end{equation}
Following \citet{wan2026dgm}, this objective can also be achieved using the generalized KL
divergence, which has the same conditional-mean minimizer. For a positive target
$u$ and prediction $v$, we define $\Psi(u,v)=u\log(u/v)-u+v$ and obtain the objective
\(
\varphi_a \mapsto 
\int_0^1 \eta_t\,\mathbb E [\,
\sum_{\ell=1}^L
\Psi (
\rme^{\delta r(X_0^{\theta_a})},
\rme^{h_t^{\varphi_a,\ell}(X_0^{\theta_a,\ell};X_t^{\theta_a})}
)
] \rmd t.
\)
Omitting the terms independent of $\varphi_a$ gives the practical objective
\begin{equation}
\label{eq:gkl-regression-loss}
\mathrm{L}_{\mathrm{gKL}}(\varphi_a)
=
\int_0^1 \eta_t\,\mathbb E\!\left[
\sum_{\ell=1}^L
\left\{
\rme^{h_t^{\varphi_a,\ell}(X_0^{\theta_a,\ell};X_t^{\theta_a})}
-
\rme^{\delta r(X_0^{\theta_a})}
h_t^{\varphi_a,\ell}(X_0^{\theta_a,\ell};X_t^{\theta_a})
\right\}
\right]\rmd t.
\end{equation}

\paragraph{First-order regression.}
Recent work instead proposes learning the conditional expected reward
\(
\E[r(X_0^a)\mid X_t^a]
\)
as the first-order counterpart of the exponential soft value \citep{li2024derivativefree,dou2026gilc}. We also explore this approach: in our setting, the corresponding token-wise quantity is
\(
v_t^{a,\ell}(y;x_t)
=
\mathbb E\!\left[
r(X_0^a)
\mid X_t^a=x_t,\,
X_0^{a,\ell}=y
\right].
\)
where $(X_t^a)_{t\in[0,1]}$ is the forward process initialized from $p_0^a$. 
This quantity gives the first-order approximation of the conditional soft value.
\begin{mdframed}[
    backgroundcolor=gray!5,
    linecolor=gray!45,
    linewidth=0.6pt,
    roundcorner=2pt,
    innerleftmargin=8pt,
    innerrightmargin=8pt,
    innertopmargin=6pt,
    innerbottommargin=6pt
]
\begin{lemma}
\label{lem:conditional-soft-value-derivative}
Let $(X_t^a)_{t\in[0,1]}$ be the forward process initialized from $p_0^a$ in \eqref{eq:tilted-path}, with transitions independent of $a$. For $a\in(0,A)$, $t\in[0,1]$, $\ell\in[L]$, $x_t\in\msx$, and $y\in\msv$, whenever $\mathbb P(X_t^a=x_t,X_0^{a,\ell}=y)>0$, we have
\vspace{-0.3em}
\begin{equation}
\label{eq:update_densoising_derivative}
\partial_a\log\ps{y}{\denoiserD_t^{a,\ell}(x_t)}
=
v_t^{a,\ell}(y;x_t)
-
\mathbb E\!\left[r(X_0^a)\mid X_t^a=x_t\right] \eqsp.
\end{equation}
The identity also holds at $a=0$ and $a=A$ with one-sided derivatives. Moreover, for $a<A$, as $\delta\downarrow0$ with $a+\delta\leq A$,
\(
h_t^{a,\ell}(y;x_t)
=\delta\,v_t^{a,\ell}(y;x_t)+\mathcal O(\delta^2)\eqsp.
\)
\end{lemma}
\end{mdframed}
A proof is given in \Cref{app:proof-conditional-soft-value-derivative}.
The second term on the right-hand side of \eqref{eq:update_densoising_derivative} is independent of $y$ and cancels when the denoiser is normalized over the vocabulary. Thus, a first-order tilt step may use $\delta v_t^{a,\ell}$ in place of $h_t^{a,\ell}$. We learn this conditional reward using a regression loss:
\[
\mathrm{L}_{\mathrm{FO}}(\varphi_a)
=
\int_0^1 \eta_t\,\mathbb E\!\left[
\sum_{\ell=1}^L
\left(
v_t^{\varphi_a,\ell}(X_0^{\theta_a,\ell};X_t^{\theta_a})
-r(X_0^{\theta_a})
\right)^2
\right]\rmd t
\eqsp
\]
\vspace{-0.5em}
and then set $h_t^{\varphi_a,\ell}=\delta v_t^{\varphi_a,\ell}$.
\section{Related Work}
\label{sec:related-work}
IVT is closely related to Discrete Guidance Matching (DGM; \citealp{wan2026dgm}) and Discrete Tilt Matching (DTM; \citealp{chen2026discrete}). DGM learns a token-conditional soft-value correction from the pretrained model directly toward the final reward-tilted distribution and applies it during sampling. IVT decomposes the full tilt into successive local steps, learning a correction from samples of the current model at each phase and distilling the resulting denoising distribution into the generator. Single-phase IVT is therefore closely related to DGM, with an additional distillation step.

As for DTM, it progressively adapts the generator through intermediate reward tilts and denoiser distillation, as IVT does. The two methods construct their distillation targets differently. DTM directly constructs stochastic reward-dependent targets, while IVT first learns a conditional soft value and uses it to form a normalized categorical teacher. A detailed comparison is given in \Cref{app:related-work}.
\section{Convergence along the tilt path for masked diffusion}
\label{sec:convergence}

We provide an error-propagation guarantee across the $J$ phases of the IVT algorithm, specialized to the masked corruption process. We consider $\eta_t=(-\dot\alpha_t)/(1-\alpha_t)$.
 The analysis allows an arbitrary increasing tilt grid
\(
    0=a_0<a_1<\cdots<a_J=A,
    \qquad
    \delta_j\eqdef a_{j+1}-a_j \eqsp.
\)
For the sake of brevity, we write $\theta_{a_j} = \theta_j$ and $\varphi_{a_j} = \varphi_j$ throughout this section and the corresponding proof.
The LOO formulation is used in the convergence analysis for convenience.
The numerical discretization of the reverse-time sampler is a separate source of error and is not considered here.

\paragraph{Approximation assumptions}

\begin{assumption}[Bounded reward]
\label{ass:convergence-reward}
There exists $B_r<\infty$ such that $|r(x_0)|\leq B_r$ for every $x_0\in \bar \msv^L$.
\end{assumption}

\begin{assumption}[Pre-train accuracy]
\label{ass:convergence-initial_tv}
There exists $\varepsilon_0\geq 0$ such that
\begin{align*}
   \int_0^{1} (-\dot\alpha_t)
     \E \l[ \sum_{\ell=1}^L
        \sum_{y \in \bar\msv}
        \l|
        \ps{y}{\looDD{a_0,\ell}_t(X_t^{a_0, -\ell})}
        -
        \ps{y}{\looDD{\theta_0,\ell}_t(X_t^{a_0, -\ell})}
        \r|
    \r] \rmd t 
    \leq \varepsilon_0 \eqsp.
\end{align*}
\end{assumption}
\begin{assumption}[Per-phase critic fit]
\label{ass:convergence-critic_tv}
For every phase $j\in\{0,\ldots,J-1\}$, there exists  $\varepsilon_{C,j}\geq0$ such that
\begin{align}
   \int_0^1 (-\dot\alpha_t)
    \E 
    \l[ 
        \sum_{\ell=1}^L  \l( 
            \rme^{h^{\theta_j, \looo, \ell}_t (X_0^{\theta_j, \ell} ; X_t^{\theta_j, -\ell})}
            -
            \rme^{h^{\varphi_j, \looo, \ell}_t (X_0^{\theta_j, \ell} ; X_t^{\theta_j, -\ell}) }
        \r)^2 
    \r] \rmd t 
    &\leq \varepsilon^2_{C,j} \eqsp, \label{ass:critic_l2_loss_tv}
\end{align}
where \[h_t^{\theta_j, \looo, \ell}(x_0^\ell;x_t^{-\ell}) = \log \E \l[ \rme^{\delta_j r(X_0^{\theta_j})} \mid 
X_t^{\theta_j, -\ell} = x_t^{-\ell}, \, X_0^{\theta_j, \ell} = x_0^\ell \r] \eqsp.\]

\end{assumption}

\begin{assumption}[Per-phase model fit]
\label{ass:convergence-model_tv}
For every phase $j\in\{0,\ldots,J-1\}$, there exists $\varepsilon_{M,j}\geq0$ such that
\begin{align}
  &\int_0^1 (-\dot\alpha_t)
\mathbb E
\left[
\sum_{\ell=1}^L
\KL
\left(
{\wlooDD{a_{j+1},\ell}_t(X_t^{\theta_j, -\ell})}
\middle\|
{\looDD{\theta_{j+1},\ell}_t(X_t^{\theta_j, -\ell})}
\right)
\right] \, \rmd t  \leq \varepsilon^2_{M,j}\eqsp. \label{ass:model_l2_loss_tv}
\end{align}

\end{assumption}

\begin{remark}
    The critic approximation assumption \eqref{ass:critic_l2_loss_tv} corresponds to the excess quadratic regression risk, while the model approximation assumption \eqref{ass:model_l2_loss_tv} corresponds to the distillation loss, with the sums in \eqref{def:critic_quadratic_loss} and \eqref{def:kl_model_loss} restricted to masked positions. Their LOO formulations follow from the identity in \eqref{eq:identity}. The practical implementation additionally averages over the masked positions.
\end{remark}

\paragraph{Convergence results}

We establish the convergence of the IVT algorithm in the TV distance for the masked diffusion as follows.
\begin{mdframed}[
    backgroundcolor=gray!5,
    linecolor=gray!45,
    linewidth=0.6pt,
    roundcorner=2pt,
    innerleftmargin=8pt,
    innerrightmargin=8pt,
    innertopmargin=6pt,
    innerbottommargin=6pt
]
\begin{theorem}
\label{theo:tilt-path-convergence_tv}
Assume \Cref{ass:convergence-reward}, \Cref{ass:convergence-initial_tv,ass:convergence-critic_tv,ass:convergence-model_tv} and suppose there exist $C_1,C_2\in (0,\infty)$ such that 
\begin{align*}
    \sqrt{1+\chi^2(p_0^{a_j}\| p_0^{\theta_j})} \leq C_1 \eqsp, \qquad 
\rme^{-C_2\delta_j B_r} \leq {\rme^{h_t^{\varphi_j, \looo, \ell} (y;x_t^{-\ell})} }\leq \rme^{C_2\delta_j B_r} \eqsp.
\end{align*}
for every $j$, $t, x_t^{-\ell}, y, \ell$. Let $\delta_{\max}\eqdef\max_{0\leq j<J}\delta_j$. Then it holds that
\begin{align*}
    &\| p_0^{a_J} - p_0^{\theta_J} \|_{\tv} \\
    &\leq \rme^{AB_r(2+16L \rme^{|2-2C_2|\delta_{\max} B_r} + 4C_2 \rme^{2C_2 \delta_{\max} B_r})} \\ &\qquad {}\times \l[\varepsilon_0 + \sqrt{2L }C_1  \rme^{2\delta_{\max} B_r} \varepsilon_{M} + 2C_1 \sqrt{L} \rme^{3\delta_{\max} B_r} \varepsilon_{C} \r],
\end{align*}
where $\varepsilon_M=\sum_{j=0}^{J-1}\varepsilon_{M,j}$ and $\varepsilon_C=\sum_{j=0}^{J-1}\varepsilon_{C,j}$. In particular, $\|p_0^{a_J}- p_0^{\theta_J}\|_{\tv} \to 0$ as $\varepsilon_M, \varepsilon_C, \varepsilon_0 \to 0$.
\end{theorem}
\end{mdframed}
\vspace{-1em}
\begin{proof}
    The proof is postponed to \Cref{app:convergence_proofs_tv}
\end{proof}

\section{Experiments}
\label{sec:experiments}

We evaluate IVT on two synthetic problems with exact targets, two biological benchmarks following \citet{wang2024drakes}, and a large-vocabulary sentiment-control task.
\subsection{Two-dimensional synthetic experiments}
\label{sec:2d-experiments}

\begin{figure}[htbp]
\centering
\begin{minipage}[t]{0.25\linewidth}
\vspace{0pt}
\centering
\includegraphics[width=0.79\linewidth]{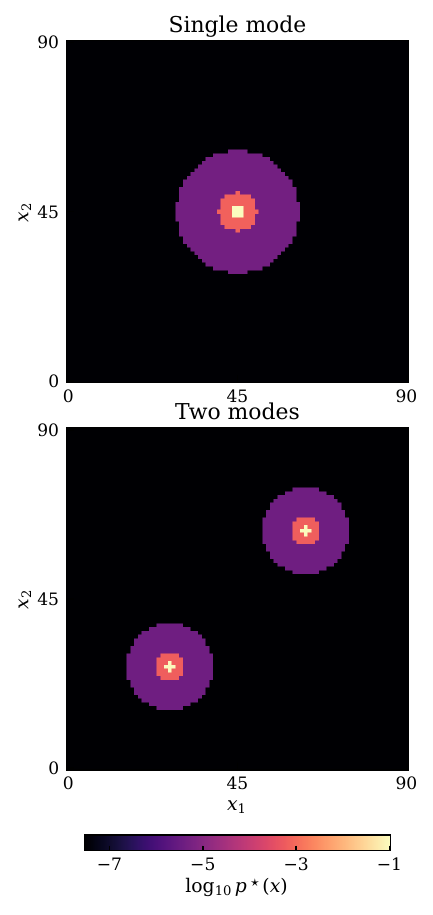}
\caption{Tilted targets.}
\label{fig:exact-tilted-targets}
\end{minipage}\hfill
\begin{minipage}[t]{0.71\linewidth}
\vspace{0pt}
\centering
\includegraphics[width=\linewidth]{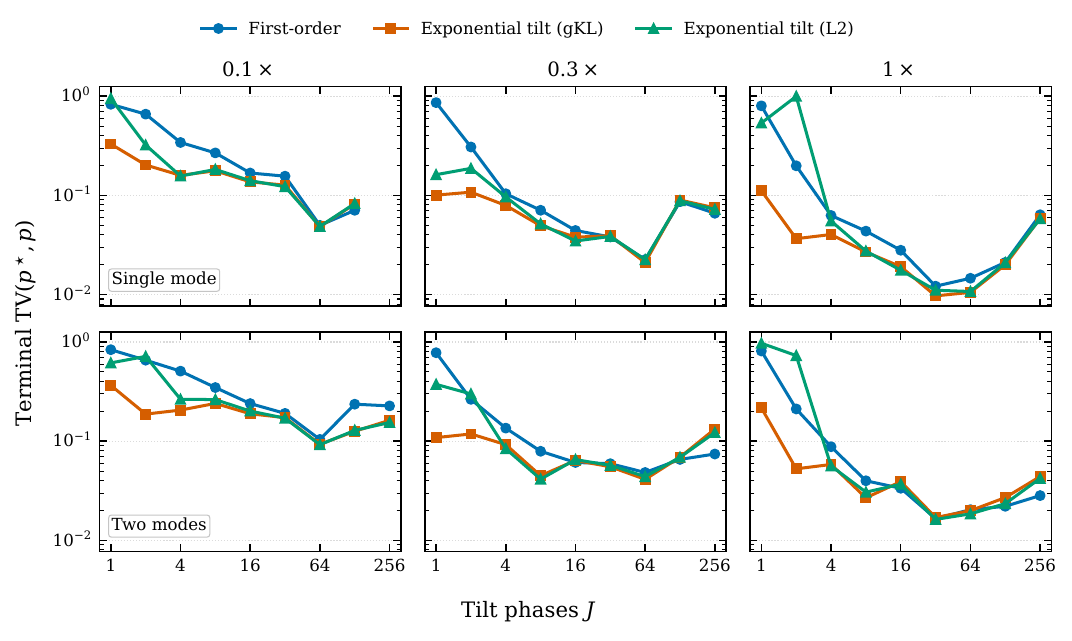}
\caption{Terminal total variation across tilt phases under fixed compute budgets.}
\label{fig:tv-by-phases}
\end{minipage}
\end{figure}

Following \citet{so2026discreteadjointmatching}, we use $\msx=\{\mask,1,\ldots,91\}^2$, with a uniform base distribution over the $91^2$ fully unmasked states. We consider rewards for which the high-reward region occupies only a small fraction of the state space, and is therefore rarely sampled under the base distribution, with either one or two separated modes; see \Cref{fig:exact-tilted-targets}. The finite state space allows exact normalization of the tilted target and exact computation of the terminal total variation distance.

We compare $J$ phases along the linear schedule $a_j=jA/J$, holding the numbers of rollouts and optimization updates fixed and distributing them across phases (see \Cref{app:2d-resource-accounting}). We test the first-order regression and both exponential tilt variants from \Cref{sec:learning-soft-value}. We compare one and several phases at fixed final tilt and compute, which isolates the effect of successive tilts and complements the direct comparison with DGM.

Across both targets, all three estimators, and several budgets, \Cref{fig:tv-by-phases} shows that several local tilts can improve on a single large update when high-reward states are rare under the base distribution. With too many phases, performance can deteriorate as fewer updates are available per phase. See \Cref{app:2d-additional} for details.

\subsection{Regulatory DNA sequence design}
\label{subsec:dna-experiments}

We next consider regulatory DNA sequence design, following the setup considered in DRAKES \citep{wang2024drakes}. Fine-tuning and evaluation use separate HepG2 activity predictors: one provides the reward optimized by IVT, while the other is held out and used to report \emph{Pred-Activity}. We use the exponential tilt variant of IVT with $J=80$ phases of size $h=0.25$, for a total tilt $A=20$.

We group baselines by the reward information they require: \emph{offline labels} use pre-collected reward labels or preferences, \emph{reward gradients} differentiate through the reward, and \emph{black-box reward} uses reward evaluations only. IVT belongs to the last regime, requiring neither offline reward labels nor reward gradients. On both biological benchmarks, we rerun DTM and DGM with wall-clock training budgets comparable to IVT. For the other baselines, we use the results and tilt settings reported in DRAKES, SDPO, and GILC. The total tilt $A$ is selected separately for each method, and its value is the same for DTM and IVT on each benchmark.

Besides \emph{Pred-Activity}, we report \emph{ATAC-Acc.}, $3$-mer Corr., JASPAR-Corr., and App-Log-Lik. to assess whether reward optimization preserves realistic properties of regulatory DNA. None of these evaluation metrics is used during fine-tuning. Full experimental and evaluation details are given in \Cref{app:dna-implementation}.

\begin{table}[!htbp]
    \centering
    \scriptsize
    \setlength{\tabcolsep}{1.8pt}
    \renewcommand{\arraystretch}{0.92}
    \vspace{-0.5em}
    \resizebox{\linewidth}{!}{%
    \begin{tabular}{@{}c@{\hspace{3pt}}lccccc@{}}
        \toprule
        & \textbf{Method}
        & \textbf{HepG2 $\uparrow$}
        & \textbf{ATAC (\%) $\uparrow$}
        & \textbf{$3$-mer $\uparrow$}
        & \textbf{JASPAR $\uparrow$}
        & \textbf{Log-lik. $\uparrow$} \\
        \midrule
        & Pretrained
        & $0.170\,(0.040)$
        & $1.50\,(0.20)$
        & $-0.0610\,(0.0340)$
        & $0.2490\,(0.0150)$
        & $-261.00\,(0.60)$ \\
        \midrule
        \multirow{3}{*}{\labelmarker}
        & SDPO~\citep{han2025sdpo}
        & $6.300\,(0.003)$
        & $94.80\,(0.01)$
        & $0.9000\,(0.0030)$
        & $\underline{0.9360\,(0.0030)}$
        & $-246.00\,(0.50)$ \\
        & D2-DPO~\citep{borso2025d2dpo}
        & $2.970\,(0.030)$
        & $35.60\,(0.90)$
        & $\mathbf{0.9440\,(0.0020)}$
        & $0.8830\,(0.0050)$
        & $-252.00\,(0.40)$ \\
        & VRPO~\citep{zhu2025vrpo}
        & $4.600\,(0.010)$
        & $15.80\,(0.20)$
        & $0.8380\,(0.0020)$
        & $0.8650\,(0.0050)$
        & $-255.00\,(0.80)$ \\
        \midrule
        \multirow{2}{*}{\gradientmarker}
        & DRAKES~\citep{wang2024drakes}
        & $5.610\,(0.070)$
        & $92.50\,(0.60)$
        & $0.8870\,(0.0020)$
        & $0.9110\,(0.0020)$
        & $-264.00\,(0.60)$ \\
        & GILC-DB~\citep{dou2026gilc}
        & $\underline{7.040\,(0.260)}$
        & $\underline{95.20\,(2.10)}$
        & $0.9000\,(0.0440)$
        & $0.9350\,(0.0390)$
        & $-267.00\,(1.80)$ \\
        \midrule
        \multirow{7}{*}{\blackboxmarker}
        & SVDD~\citep{li2024derivativefree}
        & $4.840\,(0.280)$
        & $51.90\,(6.30)$
        & $0.8700\,(0.0610)$
        & $0.8260\,(0.0570)$
        & $-269.00\,(3.10)$ \\
        & diffu-GRPO~\citep{zhao2025d1}
        & $5.860\,(0.040)$
        & $33.00\,(0.80)$
        & $0.7830\,(0.0010)$
        & $0.9030\,(0.0040)$
        & $-245.00\,(0.40)$ \\
        & DDPP-IS~\citep{rectorbrooks2025ddpp}
        & $4.070\,(0.020)$
        & $50.00\,(0.30)$
        & $0.7110\,(0.0010)$
        & $0.7230\,(0.0040)$
        & $-253.00\,(0.90)$ \\
        & GILC-PG~\citep{dou2026gilc}
        & $5.210\,(0.180)$
        & $84.00\,(1.50)$
        & $\underline{0.9100\,(0.0270)}$
        & $\mathbf{0.9370\,(0.0310)}$
        & $-270.00\,(2.40)$ \\
        & DTM~\citep{chen2026discrete}
        & $\mathbf{7.116\,(0.016)}$
        & $89.06\,(0.87)$
        & $0.8570\,(0.0004)$
        & $0.9083\,(0.0008)$
        & $-258.04\,(0.09)$ \\
        & DGM~\citep{wan2026dgm}
        & $3.452\,(0.053)$
        & $5.52\,(0.29)$
        & $0.7368\,(0.0021)$
        & $0.9181\,(0.0022)$
        & $\mathbf{-221.38\,(0.30)}$ \\
        \rowcolor{modelstepbg}
        & \textbf{IVT}
        & $6.974\,(0.007)$
        & $\mathbf{97.34\,(0.54)}$
        & $0.8408\,(0.0021)$
        & $0.9332\,(0.0004)$
        & $\underline{-239.85\,(0.12)}$ \\
        \bottomrule
    \end{tabular}%
    }
    \vspace{-0.5em}
    \caption{Model performance on DNA sequence design. Means across three evaluation seeds; parentheses give the reported uncertainties for IVT, DTM, and DGM and the published standard errors for the other baselines. Groups denote offline labels ($\mathsf{L}$), reward gradients ($\nabla$), and black-box rewards ($\blacksquare$). Bold and underlined values denote the best and second-best results.}
    \label{tab:dna-results}
\end{table}

\begin{figure}[t]
    \centering
    \begin{subfigure}[t]{0.48\linewidth}
        \centering
        \includegraphics[width=\linewidth]{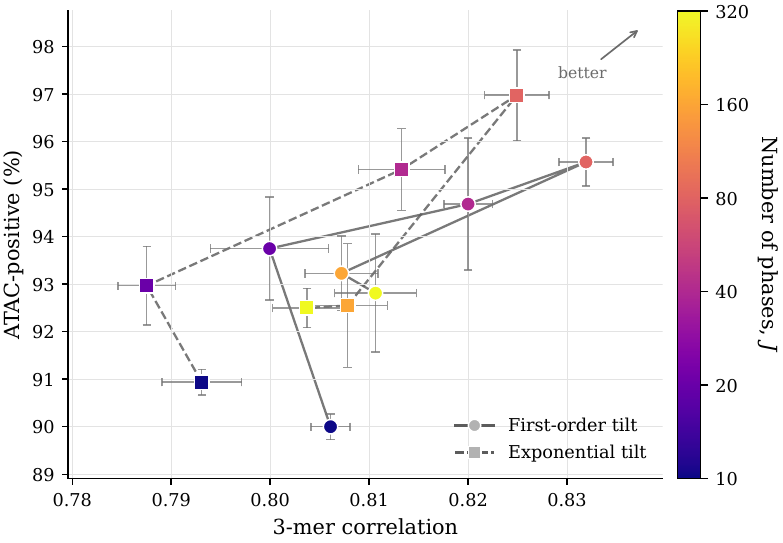}
    \end{subfigure}
    \hfill
    \begin{subfigure}[t]{0.48\linewidth}
        \centering
        \includegraphics[width=\linewidth]{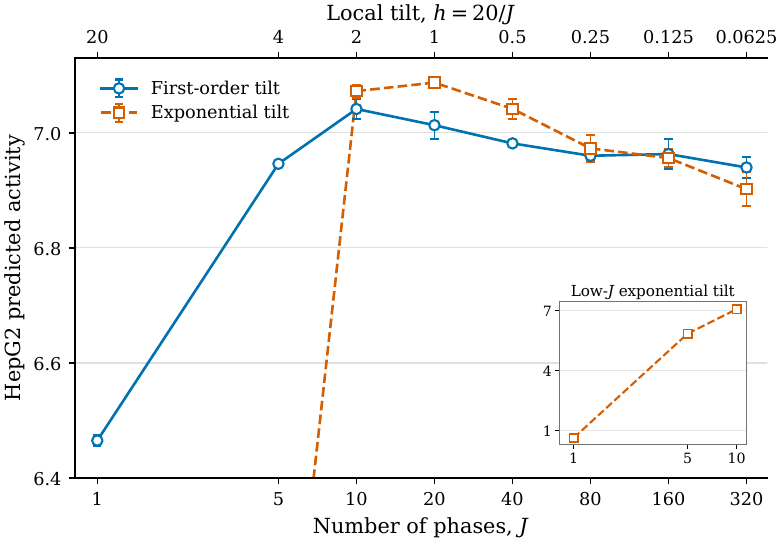}
    \end{subfigure}
    \vspace{-0.5em}
    \caption{Effect of the number of tilting phases at fixed total tilt $A=20$ and fixed compute budget. Left: ATAC-positive rate against $3$-mer correlation, with color indicating the number of phases $J$. Right: held-out HepG2 predicted activity against $J$, with local tilt $h=20/J$; the zoomed view shows the exponential-tilt results for small $J$. Error bars show standard errors across three seeds.}
    \label{fig:dna-tilt-tradeoff}
    \vspace{-0.75em}
\end{figure}

\paragraph{Results.} 
\Cref{tab:dna-results} reports the quantitative results. IVT achieves the highest ATAC-positive rate and the second-highest approximate log likelihood among the methods evaluated, while attaining competitive held-out HepG2 activity.
At fixed compute and final tilt, \Cref{fig:dna-tilt-tradeoff} shows that several smaller tilts improve held-out Pred-Activity over a single update for both estimators. For $J>10$, Pred-Activity, JASPAR-Corr, and App-Log-Lik vary only mildly, while $J=80$ gives the best balance between ATAC-Acc and $3$-mer Corr among the values tested.

\subsection{Protein inverse folding}
\label{subsec:protein-experiments}

We next consider protein inverse folding, where the goal is to generate stable amino-acid sequences compatible with a prescribed three-dimensional backbone. We follow the setup considered in DRAKES \citep{wang2024drakes}, using separate reward models for fine-tuning and evaluation. Starting from the pretrained conditional generator, we apply the exponential-reward variant IVT E2 with $J=64$ phases of size $h=2$, for a total tilt $A=128$. Implementation details are given in \Cref{app:protein-implementation}.

For each of three sampling seeds, we generate $128$ sequences for each of twelve held-out backbones. \emph{Pred-ddG} is computed using the held-out evaluation oracle, while ESMFold self-consistency RMSD (\emph{scRMSD}) checks whether the generated sequence remains compatible with the prescribed backbone \citep{lin2023evolutionary}. Our primary metric is the fraction of sequences satisfying both Pred-ddG $>0$ and scRMSD $<2\,\angstrom$. We additionally report the corresponding individual success rates and median values; full evaluation details are given in \Cref{app:protein-implementation}.

\begin{table}[H]
    \centering
    \scriptsize
    \setlength{\tabcolsep}{1.8pt}
    \renewcommand{\arraystretch}{0.92}
    \vspace{-1em}
    \resizebox{\linewidth}{!}{%
    \begin{tabular}{@{}c@{\hspace{3pt}}lcccc>{}c@{}}
        \toprule
        & \textbf{Method}
        & \textbf{ddG (med.) $\uparrow$}
        & \textbf{ddG $>0$ (\%) $\uparrow$}
        & \textbf{RMSD (med.) $\downarrow$}
        & \textbf{RMSD $<2$ (\%) $\uparrow$}
        & \textbf{Joint (\%) $\uparrow$} \\
        \midrule
        & Pretrained
        & $-0.544\,(0.037)$
        & $36.60\,(1.00)$
        & $\underline{0.849\,(0.013)}$
        & $90.9\,(0.6)$
        & $34.4\,(0.5)$ \\
        \midrule
        \multirow{3}{*}{\labelmarker}
        & SDPO~\citep{han2025sdpo}
        & $1.400\,(0.014)$
        & $87.10\,(0.01)$
        & $0.938\,(0.005)$
        & $88.9\,(0.3)$
        & $75.5\,(0.3)$ \\
        & D2-DPO~\citep{borso2025d2dpo}
        & $0.500\,(0.051)$
        & $66.40\,(0.30)$
        & $0.909\,(0.005)$
        & $\mathbf{93.6\,(0.8)}$
        & $61.0\,(0.5)$ \\
        & VRPO~\citep{zhu2025vrpo}
        & $0.548\,(0.032)$
        & $61.10\,(0.10)$
        & $0.883\,(0.004)$
        & $\underline{93.5\,(0.7)}$
        & $56.6\,(0.3)$ \\
        \midrule
        \multirow{2}{*}{\gradientmarker}
        & DRAKES~\citep{wang2024drakes}
        & $1.095\,(0.026)$
        & $86.40\,(0.20)$
        & $0.918\,(0.006)$
        & $91.8\,(0.5)$
        & $78.6\,(0.7)$ \\
        & GILC-DB~\citep{dou2026gilc}
        & $1.430\,(0.073)$
        & $\mathbf{97.90\,(1.90)}$
        & $0.968\,(0.015)$
        & $84.3\,(2.0)$
        & $\mathbf{82.4\,(2.5)}$ \\
        \midrule
        \multirow{7}{*}{\blackboxmarker}
        & SVDD~\citep{li2024derivativefree}
        & $0.694\,(0.076)$
        & $69.30\,(2.10)$
        & $0.850\,(0.030)$
        & $89.7\,(0.9)$
        & $65.0\,(3.3)$ \\
        & diffu-GRPO~\citep{zhao2025d1}
        & $1.286\,(0.021)$
        & $76.80\,(0.30)$
        & $1.192\,(0.005)$
        & $57.1\,(0.8)$
        & $37.2\,(1.4)$ \\
        & DDPP-IS~\citep{rectorbrooks2025ddpp}
        & $-0.130\,(0.047)$
        & $46.70\,(0.80)$
        & $\mathbf{0.829\,(0.008)}$
        & $89.3\,(0.6)$
        & $43.3\,(0.5)$ \\
        & GILC-PG~\citep{dou2026gilc}
        & $0.719\,(0.091)$
        & $75.60\,(3.50)$
        & $0.914\,(0.012)$
        & $92.4\,(2.3)$
        & $69.8\,(3.2)$ \\
        & DTM~\citep{chen2026discrete}
        & $\mathbf{1.840\,(0.005)}$
        & $91.80\,(0.10)$
        & $1.001\,(0.008)$
        & $86.5\,(1.1)$
        & $78.4\,(1.1)$ \\
        & DGM~\citep{wan2026dgm}
        & $-0.369\,(0.036)$
        & $39.80\,(0.40)$
        & $0.867\,(0.002)$
        & $90.5\,(1.4)$
        & $37.1\,(0.4)$ \\
        \rowcolor{modelstepbg}
        & \textbf{IVT}
        & $\underline{1.530\,(0.014)}$
        & $\underline{97.80\,(0.50)}$
        & $0.954\,(0.022)$
        & $81.7\,(0.6)$
        & $\underline{79.5\,(0.1)}$ \\
        \bottomrule
    \end{tabular}%
    }
    \vspace{-0.5em}
    \caption{Model performance on protein inverse folding. Means across three evaluation seeds; parentheses give sample SD for IVT, DTM, and DGM and published standard errors for the other baselines. Stability and RMSD are per-seed medians. Groups denote offline labels ($\mathsf{L}$), reward gradients ($\nabla$), and black-box rewards ($\blacksquare$). Bold and underlined values denote the best and second-best results.}
    \label{tab:protein-results}
\end{table}
\vspace{-1em}
\Cref{tab:protein-results} reports the quantitative results. IVT achieves the highest positive-stability and joint success rates among methods using only black-box reward evaluations, and ranks second on both metrics across all methods in the table.
\subsection{Sentiment-controlled text generation}
\label{subsec:sentiment-experiments}

{
\setlength{\intextsep}{3pt}
\begin{wraptable}{r}{0.47\linewidth}
    \centering
    \scriptsize
    \setlength{\tabcolsep}{8.5pt}
    \begin{tabular}{@{}lccc@{}}
        \toprule
        \textbf{Method} &
        \shortstack{\textbf{Train}\\\textbf{reward $\uparrow$}} &
        \shortstack{\textbf{Held-out}\\\textbf{sentiment $\uparrow$}} &
        \shortstack{\textbf{Distinct}\\\textbf{positive $\uparrow$}} \\
        \midrule
        Pretrained & $0.385$ & $0.190$ & $3.55$ \\
        DTM ($c=1$) & $0.650$ & $0.298$ & $7.91$ \\
        \rowcolor{modelstepbg}
        \textbf{IVT} & $\mathbf{0.919}$ & $\mathbf{0.622}$ & $\mathbf{21.19}$ \\
        \bottomrule
    \end{tabular}
    \captionsetup{font=small}
    \caption{Results after $30$ phases on $114$ held-out prompts with $32$ continuations each.}
    \label{tab:sentiment-results}
\end{wraptable}
We next evaluate IVT in a large-vocabulary setting, where each masked position can take $50{,}257$ output token values. We steer a pretrained masked diffusion language model toward positive sentiment on $L=48$-token continuations of the neutral OpenWebText prompts released by \citet{liu-etal-2021-dexperts}. We use one classifier for the training reward and a separately trained classifier for evaluation to assess whether sentiment gains transfer across classifiers. \Cref{tab:sentiment-results} compares IVT and DTM after $30$ phases of size $h=4$. IVT achieves higher held-out sentiment than DTM ($0.622$ vs.\ $0.298$) and produces more distinct positive continuations per prompt ($21.19$ vs.\ $7.91$). See \Cref{app:sentiment-implementation} for details.
\par
}
\section{Conclusion and limitations}
\label{sec:conclusion}
We introduced IVT, a method for fine-tuning discrete diffusion models with black-box rewards through successive local tilts, alternating conditional soft-value estimation and denoiser distillation. We analyzed how approximation errors accumulate across phases and demonstrated the benefits of progressive tilting on synthetic and biological benchmarks.

Our experiments focus on continuous-valued rewards, and the effectiveness of IVT for sparse binary rewards remains to be explored. In particular, sparse binary rewards pose challenges for conditional value estimation when successful rollouts are rare. In such settings, directly fine-tuning on successful samples may offer a simpler alternative, provided enough successes can be obtained. Understanding when progressive tilting is preferable to such approaches would be an interesting direction for future work.

Our theoretical analysis characterizes error propagation across tilting phases but assumes prescribed accuracies for value estimation and distillation. Establishing the rollout sample complexity required to achieve these accuracies remains an important direction for future work.

\section*{AI Use statement}
In this work, we used generative AI tools to formulate mathematical claims, assist in the writing and presentation of proofs, help develop theoretical models or conceptual frameworks, provide feedback on research methodology and experimental design, and assist with the implementation of methods. We have not used generative AI tools to provide critical ingredients for proving mathematical claims, propose or refine hypotheses, or interpret experimental results. The generation of synthetic datasets, assistance with translation, cleaning or reformatting of datasets, and qualitative or thematic data analysis are not applicable to this work.

We have reviewed all AI-assisted work. We independently double-checked mathematical claims and AI-assisted proofs, and AI-assisted code was inspected and tested. We also checked AI-assisted contributions to conceptual development and research methodology against the relevant literature to ensure appropriate attribution and identify prior work. We take responsibility for the final content of this work, including all text, claims, code, and other artifacts produced with the aid of generative AI.

\section*{Ethics statement}

This work does not involve human subjects or personally identifiable information. Our biological sequence-design experiments use existing benchmark datasets and predictive models.

\section*{Reproducibility statement}

The main text describes the method and experimental setup. The appendix provides a comprehensive description of the experimental details, including implementation choices, model architectures, hyperparameters, evaluation protocols, and computational budgets.%

\section*{Acknowledgements}
AD and JC have received funding from the Fondation de l'École polytechnique as part of its ``Servir la science'' campaign.
AD and JC are supported by the France 2030 program with the reference ANR-25-PEIA-0001 (THEOREM project).
AD is funded by the European Union (ERC-2022-SYG-OCEAN-101071601). Views and opinions expressed are however those of the author(s) only and do not necessarily reflect those of the European Union or the European Research Council Executive Agency. Neither the European Union nor the granting authority can be held responsible for them.
AD and JC are supported by Hi! Paris and Agence Nationale de la Recherche (Grant 11-LABX-0047).
This work received government funding administered by the National Research Agency (ANR) under the France 2030 program ``Hi! PARIS'', grant number ANR-23-IACL-0005.
This work was granted access to the HPC resources of IDRIS under the allocation 2026-AD011018051 made by GENCI.

    \clearpage
    \appendix
    \addtocontents{toc}{\protect\setcounter{tocdepth}{2}}
    \renewcommand{\contentsname}{Appendix contents}
    \tableofcontents

    \clearpage
    \section{Background and related work}
\subsection{Comparison with the closest methods}
\label{app:related-work}

IVT is most closely related to methods that use conditional value estimates to steer the denoising distribution toward high-reward samples, either for guidance at inference time or as a target for distillation. These methods mainly differ in what value quantity they estimate, how this quantity is used to construct the target denoising distribution, and which distribution provides the samples used to learn each update. We compare the four closest approaches below.

We first compare IVT with Discrete Guidance Matching (DGM; \citealp{wan2026dgm}). DGM studies essentially the same coordinate-wise quantity as our conditional soft value: its guidance network predicts the $\len\times\vocab$ table of corrections needed to transform the denoising distribution toward the reward-tilted target. The main difference lies in how this correction is learned. DGM estimates it directly from the base model toward $p_0^A$, corresponding to a single tilt step. In contrast, IVT decomposes the full tilt into a sequence of intermediate distributions and learns a local correction from samples of the current model at each phase. The two methods also differ in how the learned correction is used. DGM keeps the guidance network separate from the generative model and applies it during sampling, whereas IVT distills the corrected denoising distribution into the model after each phase. These two constructions are therefore different both in the distribution from which the correction is learned and in whether the resulting correction is used only at inference time or incorporated through model updates.

Discrete Tilt Matching (DTM; \citealp{chen2026discrete}) is also closely related to IVT. Like IVT, it follows a sequence of intermediate reward tilts from $p_0^{\mathrm{base}}$ to $p_0^A$ rather than performing a single global update. At each stage, DTM constructs target distributions for the relevant noisy states and distills them into the generative model through a cross-entropy objective, closely paralleling the KL-based distillation step we use. The main difference lies in how these targets are constructed. IVT first learns the conditional soft value and uses it to form a normalized categorical teacher, whereas DTM directly builds stochastic reward-dependent targets whose expectation matches the desired population target, without fitting a separate value model.

Soft Value-Based Decoding (SVDD; \citealp{li2024derivativefree}) is also closely related to IVT through its use of soft values. SVDD-MC learns the first-order approximation of the soft value by regressing the terminal reward on noisy states, while SVDD-PM approximates it by evaluating the reward on the clean prediction of the pretrained model. The main differences are how the tilt is applied and how the resulting value is used. SVDD targets the final reward tilt directly from the pretrained model and uses the value only at inference time to select among candidate reverse transitions. In contrast, IVT decomposes the full tilt into intermediate distributions, learns a local token-wise correction under the current model at each phase, and distills it into the generator. As with DGM, SVDD therefore operates from a fixed pretrained model toward the final tilt, whereas IVT progressively incorporates successive local tilts into the model.

Finally, Value-guided Iterative Distillation for Diffusion models (VIDD; \citealp{su2025vidd}) is also closely related to IVT in that it repeatedly distills reward-tilted teacher policies into the generative model. VIDD samples one-step transitions from a periodically refreshed roll-out policy, approximates their soft values by evaluating the reward on the predicted clean sample, and updates the model through value-weighted maximum likelihood. IVT instead learns the full table of token-wise corrections from current-model samples and their forward corruptions, explicitly normalizes the resulting categorical teacher, and distills it. The iterative constructions also differ: VIDD mixes pretrained and current-model roll-ins and iteratively refreshes its roll-out policy, whereas IVT follows prescribed increments of the reward tilt and resamples from the current model at each phase. Thus, VIDD uses sampled value-weighted transitions and off-policy exploration, while IVT uses a learned dense correction along an explicit annealed tilt path.

Taken together, these comparisons show that IVT combines three existing ideas in a specific way: token-wise value learning, successive local reward tilts, and denoiser distillation.
\subsection{Broader related work}
\label{app:broader-related-work}

More broadly, reward-guided adaptation methods for discrete diffusion models differ in the information they assume about the downstream objective. DRAKES \citep{wang2024drakes} formulates adaptation as KL-regularized reward maximization and differentiates through the reward using a Gumbel--Softmax relaxation. Other methods consider gradient-free adaptation for biological sequences \citep{cao2025glid2e}, optimization from a fixed offline preference dataset \citep{han2025sdpo}, or variational formulations of diffusion alignment \citep{lee2025dav}. These approaches therefore rely on different forms of supervision, even when evaluated on similar downstream tasks. IVT assumes only access to a black-box reward oracle: it does not require reward gradients or a pre-collected reward-labeled dataset, but instead evaluates samples from the current model at each phase and uses the resulting data to learn the next update.

Inference-time guidance provides an alternative to fine-tuning for drawing samples from a desired reward-tilted distribution, while leaving the pretrained generator unchanged. Beyond the value-based approach discussed above, SGDD \citep{chu2025sgdd} performs posterior sampling through a split-Gibbs procedure that alternates reward-guided and diffusion-prior updates, while \citet{ou2025inference} formulate inference-time control through Sequential Monte Carlo with importance weighting and approximate optimal proposals. More recently, GILC \citep{dou2026gilc} uses the pretrained denoising network as a variational proxy and directly applies reward-informed corrections to its clean-prediction logits. IVT instead uses reward information to fine-tune the generative model itself. Once fine-tuning is complete, samples can be generated directly from the adapted model without an additional guidance procedure at inference time, making subsequent sampling cheaper at the cost of an upfront adaptation stage.

The iterative tilting principle has also been developed for continuous generative models. Iterative Tilting \citep{pachebat2025iterative} and Tilt Matching \citep{potaptchik2025tilt} progressively transform a base distribution toward a reward-tilted target through a sequence of local updates, formulated in terms of the score or velocity field of the underlying continuous generative process. IVT follows the same general principle in discrete space, but constructs each local update by learning conditional soft values and using them to form a categorical target for distillation.
\subsection{Relation between the denoising posterior and the LOO}
\label{app:relation_denoiser_loo}
Fix $t$, $x_t$, and $\ell$. Conditional independence and Bayes' rule give
\begin{equation}
    \label{eq:denoiser_loo_conversion}
    \ps{y}{\denoiserDD{\ell}_t(x_t)}
    =\frac{q_{t\tbar0}^{\ell}(x_t^{\ell}\mid y)\ps{y}{\looDD{\ell}_t(x_t^{-\ell})}}
          {\alpha_t \ps{x_t^{\ell}}{\looDD{\ell}_t(x_t^{-\ell})}+(1-\alpha_t)\bfpi(x_t^{\ell})}.
\end{equation}
If $q_{t\tbar0}^{\ell}(x_t^{\ell}\mid y)>0$ for every possible clean token $y$, this relation can be inverted:
\begin{equation}
    \label{eq:loo_denoiser_conversion}
    \ps{y}{\looDD{\ell}_t(x_t^{-\ell})}
    =\frac{\ps{y}{\denoiserDD{\ell}_t(x_t)}/q_{t\tbar0}^{\ell}(x_t^{\ell}\mid y)}
          {\sum_z \ps{z}{\denoiserDD{\ell}_t(x_t)}/q_{t\tbar0}^{\ell}(x_t^{\ell}\mid z)},
\end{equation}
where the sum is over possible clean tokens.
This positivity condition holds for uniform corruption when $t>0$ and for masked corruption at masked positions.
In the latter case, $\denoiserDD{\ell}_t(x_t)=\looDD{\ell}_t(x_t^{-\ell})$; at an unmasked position, $\denoiserDD{\ell}_t(x_t)=\updelta_{x_t^{\ell}}$ and the token is retained during reverse sampling.
The distinction between these posteriors matters when parameterizing reverse transitions; see \citet{gourevitch2026uniform}.

For $\pdataD_t(x_t)>0$, define the discrete (or concrete) score by $s_t^{\ell}(y;x_t)\eqdef\pdataD_t(x_t^{\ell\to y})/\pdataD_t(x_t)$, including $s_t^{\ell}(x_t^{\ell};x_t)=1$.
Conditioning on $X_t^{-\ell}$ yields the LOO representation
\begin{equation}
    \label{eq:score_loo_representation}
    s_t^{\ell}(y;x_t)
    =\frac{\alpha_t \ps{y}{\looDD{\ell}_t(x_t^{-\ell})}+(1-\alpha_t)\bfpi(y)}
          {\alpha_t \ps{x_t^{\ell}}{\looDD{\ell}_t(x_t^{-\ell})}+(1-\alpha_t)\bfpi(x_t^{\ell})}.
\end{equation}
Under the positivity condition used in \eqref{eq:loo_denoiser_conversion}, substitution gives the score directly from the denoiser:
\begin{equation}
    \label{eq:score_denoising_representation}
    s_t^{\ell}(y;x_t)
    =\sum_z \ps{z}{\denoiserDD{\ell}_t(x_t)}
      \frac{q_{t\tbar0}^{\ell}(y\mid z)}{q_{t\tbar0}^{\ell}(x_t^{\ell}\mid z)}.
\end{equation}
Conversely, let $S_t^{\ell}(x_t)=\sum_{z\in\msv}s_t^{\ell}(z;x_t)$.
Since the numerator in \eqref{eq:score_loo_representation} sums to one, for $0<t<1$ we recover
\begin{equation}
    \label{eq:score_posterior_conversion}
    \begin{aligned}
        \ps{y}{\looDD{\ell}_t(x_t^{-\ell})}
        &=\frac{1}{\alpha_t}\left[
            \frac{s_t^{\ell}(y;x_t)}{S_t^{\ell}(x_t)}
            -(1-\alpha_t)\bfpi(y)
        \right],\\
        \ps{y}{\denoiserDD{\ell}_t(x_t)}
        &=q_{t\tbar0}^{\ell}(x_t^{\ell}\mid y)
          S_t^{\ell}(x_t)\ps{y}{\looDD{\ell}_t(x_t^{-\ell})}.
    \end{aligned}
\end{equation}
These inversion formulas apply to exact scores; arbitrary positive score predictions need not yield valid posterior probabilities.
For absorbing-mask corruption, at a masked position and for $y\neq\mask$, \eqref{eq:score_denoising_representation} simplifies to
\begin{equation}
    \label{eq:masked_score_denoiser}
    s_t^{\ell}(y;x_t)=\frac{\alpha_t}{1-\alpha_t}\ps{y}{\denoiserDD{\ell}_t(x_t)},
    \qquad x_t^{\ell}=\mask.
\end{equation}

To connect these scores to continuous-time sampling, set $\beta_t=-\alpha_t'/\alpha_t$ for $t<1$.
The forward rate from $x$ to $x^{\ell\to y}$, for $y\neq x^{\ell}$, is $Q_t(x^{\ell\to y}\mid x)=\beta_t\bfpi(y)$; all other off-diagonal rates vanish.
The time-reversal identity gives
\begin{equation}
    \label{eq:reverse_rate_score}
    \bar Q_t(x_t^{\ell\to y}\mid x_t)
    =s_t^{\ell}(y;x_t)Q_t(x_t\mid x_t^{\ell\to y})
    =\beta_t\bfpi(x_t^{\ell})s_t^{\ell}(y;x_t).
\end{equation}
The diagonal entries are the negatives of the total outgoing rates, and reverse dynamics are simulated in decreasing diffusion time.
Replacing the exact score by a nonnegative approximation therefore defines approximate reverse rates.

    \clearpage
    \section{Leave-one-out formulation of iterative tilting}
\label{app:loo-tilting}

We now give the same local tilt construction when the reverse model is parameterized by the LOO posterior rather than by the denoising posterior. We retain the setting of \Cref{sec:learning-soft-value}: $a\in[0,A)$, $\delta>0$, $a+\delta\leq A$, and the factorized forward process in \eqref{eq:forward_transition}. At tilt level $a$, define the exact LOO posterior by
\[
    \ps{y}{\looDD{a,\ell}_t(x_t^{-\ell})}
    \eqdef
    \mathbb P\!\left(
        X_0^{a,\ell}=y
        \mid
        X_t^{a,-\ell}=x_t^{-\ell}
    \right).
\]
Collecting the rows gives the full LOO table $\looDD{a}_t(x_t)\eqdef\bigl(\looDD{a,\ell}_t(x_t^{-\ell})\bigr)_{\ell=1}^L$. The full table takes $x_t$ as its argument, while its row at position $\ell$ takes the corrupted sequence $x_t^{-\ell}$ with that position omitted. We use the same notation for learned LOO tables and teacher targets. We define the \emph{leave-one-out conditional soft value} by
\begin{equation}
    \label{eq:loo-conditional-soft-value}
    h_t^{a,\looo,\ell}(y;x_t^{-\ell})
    \eqdef
    \log \mathbb E\!\left[
        \rme^{\delta r(X_0^a)}
        \mid
        X_t^{a,-\ell}=x_t^{-\ell},
        X_0^{a,\ell}=y
    \right] \eqsp.
\end{equation}
This definition applies whenever $\ps{y}{\looDD{a,\ell}_t(x_t^{-\ell})}>0$. When this probability is zero, we use any finite extension of $h_t^{a,\looo,\ell}(y;x_t^{-\ell})$, because the corresponding term in every normalized update below has zero weight. The following lemma shows that the LOO conditional soft value is not an additional quantity to learn: under the factorized corruption used throughout the paper, it is exactly the conditional soft value introduced in \eqref{eq:token-denoiser-update}.

\begin{lemma}
\label{lem:soft-value-loo-equivalence}
Under factorized forward corruption as in \eqref{eq:forward_transition}, including the standard masked and uniform corruption processes, the conditional soft value satisfies
\[
h_t^{a,\ell}(x_0^\ell;x_t)
=
h_t^{a,\looo,\ell}(x_0^\ell;x_t^{-\ell}).
\]
\end{lemma}

\begin{proof}

Under factorized forward corruption, the joint distribution of the clean and corrupted sequences is
\[
\mathbb P(X_0^a=x_0,X_t^a=x_t)
=p_0^a(x_0)\prod_{k=1}^L q_{t\tbar0}^k(x_t^k\mid x_0^k).
\]
Fix $X_0^{a,\ell}=y$, and let $x_0$ be any clean sequence such that $x_0^\ell=y$. Splitting the product at position $\ell$, the joint probability appearing in Bayes' formula becomes
\[
    p_0^a(x_0)\,
    q_{t\tbar0}^{\ell}(x_t^{\ell}\mid y)
    \prod_{k\neq\ell}q_{t\tbar0}^k(x_t^k\mid x_0^k).
\]
Bayes' rule therefore gives
\begin{align*}
    &\mathbb P\!\left(
        X_0^{a,-\ell}=x_0^{-\ell}
        \mid X_t^a=x_t,\,X_0^{a,\ell}=y
    \right)\\
    &\quad=
    \frac{
        p_0^a(x_0)
        q_{t\tbar0}^{\ell}(x_t^{\ell}\mid y)
        \displaystyle\prod_{k\neq\ell}q_{t\tbar0}^k(x_t^k\mid x_0^k)
    }{
        \displaystyle\sum_{\tilde{x}_0^{-\ell}\in\msv^{L-1}}
        p_0^a\bigl((y,\tilde{x}_0^{-\ell})\bigr)
        q_{t\tbar0}^{\ell}(x_t^{\ell}\mid y)
        \prod_{k\neq\ell}q_{t\tbar0}^k(x_t^k\mid\tilde{x}_0^k)
    }\\
    &\quad=
    \frac{
        p_0^a(x_0)
        \displaystyle\prod_{k\neq\ell}q_{t\tbar0}^k(x_t^k\mid x_0^k)
    }{
        \displaystyle\sum_{\tilde{x}_0^{-\ell}\in\msv^{L-1}}
        p_0^a\bigl((y,\tilde{x}_0^{-\ell})\bigr)
        \prod_{k\neq\ell}q_{t\tbar0}^k(x_t^k\mid\tilde{x}_0^k)
    }\\
    &\quad=
    \mathbb P\!\left(
        X_0^{a,-\ell}=x_0^{-\ell}
        \mid X_t^{a,-\ell}=x_t^{-\ell},\,X_0^{a,\ell}=y
    \right)\eqsp.
\end{align*}
The second equality cancels the common factor $q_{t\tbar0}^{\ell}(x_t^{\ell}\mid y)$, while the last equality is Bayes' formula when conditioning only on $X_t^{a,-\ell}=x_t^{-\ell}$ and $X_0^{a,\ell}=y$. The two conditional expectations of $\rme^{\delta r(X_0^a)}$ are therefore equal. Taking logarithms proves the claim.
\end{proof}

The LOO posteriors at two consecutive tilt levels are consequently related by the same multiplicative correction as the denoisers.
\begin{mdframed}[
    backgroundcolor=gray!5,
    linecolor=gray!45,
    linewidth=0.6pt,
    roundcorner=2pt,
    innerleftmargin=8pt,
    innerrightmargin=8pt,
    innertopmargin=6pt,
    innerbottommargin=6pt
]
\begin{proposition}
\label{prop:loo-tilt}
For $\ell\in[L]$ and every $x_t\in\msx$ such that $\mathbb P(X_t^{a,-\ell}=x_t^{-\ell})>0$, the LOO posterior at tilt level $a+\delta$ satisfies
\[
\looDD{a+\delta,\ell}_t(x_t^{-\ell})
= \sum_{k\in[K]}
\frac{
\ps{\bfe^k}{\looDD{a,\ell}_t(x_t^{-\ell})}\,
\exp\!\left(h_t^{a,\looo,\ell}(\bfe^k;x_t^{-\ell})\right)\bfe^k
}{
\displaystyle
\sum_{k'\in[K]}
\ps{\bfe^{k'}}{\looDD{a,\ell}_t(x_t^{-\ell})}\,
\exp\!\left(h_t^{a,\looo,\ell}(\bfe^{k'};x_t^{-\ell})\right)
}\eqsp.
\]
\end{proposition}
\end{mdframed}

\begin{proof}
Fix $t$, $\ell$, and $x_t^{-\ell}$ satisfying the stated positivity condition. The relation $p_0^{a+\delta}(x_0)\propto p_0^a(x_0)\rme^{\delta r(x_0)}$ gives, for every $y\in\msv$,
\begin{align*}
    &\mathbb P\!\left(
        X_0^{a+\delta,\ell}=y
        \mid
        X_t^{a+\delta,-\ell}=x_t^{-\ell}
    \right)\\
    &\quad=
    \frac{
        \mathbb P\!\left(
            X_0^{a,\ell}=y
            \mid
            X_t^{a,-\ell}=x_t^{-\ell}
        \right)
        \mathbb E\!\left[
            \rme^{\delta r(X_0^a)}
            \mid
            X_t^{a,-\ell}=x_t^{-\ell},
            X_0^{a,\ell}=y
        \right]
    }{
        \mathbb E\!\left[
            \rme^{\delta r(X_0^a)}
            \mid
            X_t^{a,-\ell}=x_t^{-\ell}
        \right]
    }.
\end{align*}
The two factors in the numerator are respectively $\ps{y}{\looDD{a,\ell}_t(x_t^{-\ell})}$ and $\exp(h_t^{a,\looo,\ell}(y;x_t^{-\ell}))$. Applying the conditional law of total expectation to the denominator and partitioning over $X_0^{a,\ell}$ gives the normalizing sum in \Cref{prop:loo-tilt}. This proves the component-wise identity, and collecting its components gives the stated vector identity.
\end{proof}

Suppose now that the full table $\looDD{\theta_a}_t(x_t)$ approximates the LOO posterior at the current tilt and that $h_t^{\varphi_a,\looo,\ell}(y;x_t^{-\ell})$ approximates the LOO conditional soft value. In view of \Cref{lem:soft-value-loo-equivalence}, the corresponding value model defines the LOO teacher
\begin{equation}
\label{eq:tilted-loo-target}
\wlooDD{a+\delta,\ell}_t(x_t^{-\ell})
\coloneqq
\sum_{k\in[K]}
\frac{
\ps{\bfe^k}{\looDD{\theta_a,\ell}_t(x_t^{-\ell})}\,
\exp\!\left(h_t^{\varphi_a,\looo,\ell}(\bfe^k;x_t^{-\ell})\right)\bfe^k
}{
\displaystyle
\sum_{k'\in[K]}
\ps{\bfe^{k'}}{\looDD{\theta_a,\ell}_t(x_t^{-\ell})}\,
\exp\!\left(h_t^{\varphi_a,\looo,\ell}(\bfe^{k'};x_t^{-\ell})\right)
}\eqsp.
\end{equation}
Thus no conversion from an approximate LOO posterior to an approximate denoiser is needed before taking a tilt step. The target in \eqref{eq:tilted-loo-target} can be distilled directly into a new LOO model by minimizing
\[
\mathrm{L}^{\looo}_{\mathrm{model}}(\theta_{a+\delta})
=
\int_0^1
\mathbb E\!\left[
\sum_{\ell=1}^L
\KL\!\left(
\wlooDD{a+\delta,\ell}_t(X_t^{\theta_a,-\ell})
\,\middle\|\,
\looDD{\theta_{a+\delta},\ell}_t(X_t^{\theta_a,-\ell})
\right)
\right]\rmd t\eqsp,
\]
where $X_0^{\theta_a}\sim p_0^{\theta_a}$ and $X_t^{\theta_a}\sim q_{t\tbar0}(\cdot\mid X_0^{\theta_a})$. As for the denoiser formulation, both the current model and the value model are frozen while this categorical target is distilled into $\theta_{a+\delta}$.

The regression targets are also unchanged. Indeed, \Cref{lem:soft-value-loo-equivalence} gives
\[
\rme^{h_t^{a,\looo,\ell}(y;x_t^{-\ell})}
=
\mathbb E\!\left[
\rme^{\delta r(X_0^a)}
\mid
X_t^a=x_t,
X_0^{a,\ell}=y
\right].
\]
Consequently, the squared and generalized-KL regression objectives in \Cref{sec:learning-soft-value} have the same regression targets for the LOO conditional soft value, with row $\ell$ of the value model evaluated at $x_t^{-\ell}$. A sampled pair $(X_0^{\theta_a},X_t^{\theta_a})$ again supervises, at each position $\ell$, the entry indexed by $X_0^{\theta_a,\ell}$, and the $L\times K$ value table can be produced in one forward evaluation.

For the first-order variant, define
\[
v_t^{a,\looo,\ell}(y;x_t^{-\ell})
\eqdef
\mathbb E\!\left[
r(X_0^a)
\mid
X_t^{a,-\ell}=x_t^{-\ell},
X_0^{a,\ell}=y
\right].
\]
The same cancellation used in \Cref{lem:soft-value-loo-equivalence} shows that $v_t^{a,\looo,\ell}(y;x_t^{-\ell})=v_t^{a,\ell}(y;x_t)$. Moreover, on the support of the current LOO row,
\[
\begin{aligned}
\partial_a\log\ps{y}{\looDD{a,\ell}_t(x_t^{-\ell})}
&=
v_t^{a,\looo,\ell}(y;x_t^{-\ell})\\
&\quad-
\mathbb E\!\left[r(X_0^a)\mid X_t^{a,-\ell}=x_t^{-\ell}\right]\eqsp,\\
h_t^{a,\looo,\ell}(y;x_t^{-\ell})
&=
\delta v_t^{a,\looo,\ell}(y;x_t^{-\ell})
+\mathcal O(\delta^2)\eqsp.
\end{aligned}
\]
The second term in the logarithmic derivative is independent of $y$ and disappears upon normalization. Hence the first-order LOO teacher is obtained from \eqref{eq:tilted-loo-target} by replacing $h_t^{\varphi_a,\looo,\ell}$ with $\delta v_t^{\varphi_a,\looo,\ell}$, exactly as in the denoiser formulation.

Finally, at stage $j$ of IVT, taking $a=a_j$ and $\delta=\delta_j=a_{j+1}-a_j$ in \eqref{eq:tilted-loo-target} links the LOO model at tilt $a_j$ directly to its teacher at tilt $a_{j+1}$. The complete cycle is therefore identical to the one in \Cref{alg:meta}: samples from the current model are rewarded, the common conditional soft value is learned, the locally tilted LOO teacher is constructed, and that teacher is distilled into the next LOO model.

    \clearpage
    \section{Practical implementation of IVT for Masked Diffusion Models}
We give a direct implementation of IVT for absorbing-mask diffusion using the notation of \Cref{sec:learning-soft-value}. At each tilt level $a_j$, a bank of clean sequences is sampled from the current model $p_0^{\theta_{a_j}}$ and evaluated once by the reward oracle. The same bank is then used to learn the conditional soft value $h_t^{\varphi_{a_j},\ell}$ and to distill the resulting target $\widetilde{\denoiserD}_t^{a_{j+1}}$ into the next model $\denoiserD_t^{\theta_{a_{j+1}}}$.

Let $0=a_0<a_1<\cdots<a_J=A$ be the tilt schedule and let $\delta_j\eqdef a_{j+1}-a_j$. At stage $j$, freeze the current model parameters $\theta_{a_j}$ and construct the phase-local rewarded bank
\[
    \mathcal B_j
    =
    \left\{
        \left(X_0^{(i)},r(X_0^{(i)})\right)
        :
        X_0^{(i)}\sim p_0^{\theta_{a_j}}
    \right\}_{i=1}^M.
\]
The oracle is evaluated only on these clean sequences and is never differentiated.

To train the conditional soft value model, sample $X_0^{\theta_{a_j}}$ and its stored reward $r(X_0^{\theta_{a_j}})$ from $\mathcal B_j$, draw $t\sim\Unif([0,1])$, and sample $X_t^{\theta_{a_j}}\sim q_{t\tbar0}(\cdot\mid X_0^{\theta_{a_j}})$.

Only positions $\ell\in\mathcal M(X_t^{\theta_{a_j}})$ are used in the two objectives below. At each such position, the target is normalized over supported clean tokens; in particular, the mask token is excluded. Equivalently, the predicted update may be defined arbitrarily on a zero-probability token because that coordinate retains zero mass after reweighting.

For the exact variant, the samplewise form of $\mathrm L_{\mathrm{gKL}}$ from \Cref{sec:learning-soft-value} is
\begin{equation}
\label{eq:practical-gkl-integrand}
\begin{aligned}
    \ell_{\mathrm{gKL}}(\varphi_{a_j})
    ={}&
    \frac{1}{|\mathcal M(X_t^{\theta_{a_j}})|}
    \sum_{\ell\in\mathcal M(X_t^{\theta_{a_j}})}
    \left\{
        \rme^{h_t^{\varphi_{a_j},\ell}
        (X_0^{\theta_{a_j},\ell};X_t^{\theta_{a_j},-\ell})}
    \right.\\
    &\left.\hspace{29mm}
        -
        \rme^{\delta_j r(X_0^{\theta_{a_j}})}
        h_t^{\varphi_{a_j},\ell}
        (X_0^{\theta_{a_j},\ell};X_t^{\theta_{a_j},-\ell})
    \right\}.
\end{aligned}
\end{equation}
For the first-order variant, the samplewise form of $\mathrm L_{\mathrm{FO}}$ is
\begin{equation}
\label{eq:practical-fo-integrand}
    \ell_{\mathrm{FO}}(\varphi_{a_j})
    =
    \frac{1}{|\mathcal M(X_t^{\theta_{a_j}})|}
    \sum_{\ell\in\mathcal M(X_t^{\theta_{a_j}})}
    \left(
        v_t^{\varphi_{a_j},\ell}
        (X_0^{\theta_{a_j},\ell};X_t^{\theta_{a_j},-\ell})
        -r(X_0^{\theta_{a_j}})
    \right)^2.
\end{equation}
The normalization by $|\mathcal M(X_t^{\theta_{a_j}})|$ first averages the position-wise losses within each corrupted sequence. Consequently, every sequence has the same total weight irrespective of how many of its positions are masked; without this normalization, more strongly corrupted sequences would contribute proportionally more to the optimization. In both variants, the reward supervises only the coordinate indexed by the observed clean token $X_0^{\theta_{a_j},\ell}$. It is not used as the label of a counterfactual coordinate $y\neq X_0^{\theta_{a_j},\ell}$.

After fitting and freezing the conditional soft value model, we construct the target denoiser by plugging the approximate denoiser and conditional soft value into \eqref{eq:token-tilt}, which gives
\begin{equation}
\label{eq:practical-tilted-denoiser}
\begin{aligned}
    \widetilde{\denoiserD}_t^{a_{j+1},\ell}(x_t)
    & =
    \operatorname{softmax}\!\left(
        \log \denoiserD_t^{\theta_{a_j},\ell}(x_t)
    \right.\\
    &\left.\hspace{23mm}
        +\bigl(h_t^{\varphi_{a_j},\ell}(y;x_t)\bigr)_{y\in\msv}
    \right),
\end{aligned}
\end{equation}
where the logarithm and softmax are applied coordinate-wise over the vocabulary. For the first-order variant, the vector $\bigl(h_t^{\varphi_{a_j},\ell}(y;x_t)\bigr)_{y\in\msv}$ in \eqref{eq:practical-tilted-denoiser} is replaced by $\delta_j\bigl(v_t^{\varphi_{a_j},\ell}(y;x_t)\bigr)_{y\in\msv}$. Since the softmax is invariant to a common shift of all its logits, the predicted update may be centered at each position before it is added to the current denoiser logits, for example by subtracting its average over the vocabulary. This operation leaves the target denoiser exactly unchanged.

The parameters of the next model are initialized from the current model, $\theta_{a_{j+1}}\leftarrow\theta_{a_j}$. For a newly sampled time and forward corruption of a sequence from $\mathcal B_j$, the concrete token-wise contribution to $\mathrm L_{\mathrm{model}}$ is
\begin{equation}
\label{eq:practical-model-integrand}
\begin{aligned}
    \ell_{\mathrm{model}}(\theta_{a_{j+1}})
    ={}&
    \frac{1}{|\mathcal M(X_t^{\theta_{a_j}})|}
    \sum_{\ell\in\mathcal M(X_t^{\theta_{a_j}})}
    \sum_{k\in[K]}
    \ps{\bfe^k}{
        \widetilde{\denoiserD}_t^{a_{j+1},\ell}(X_t^{\theta_{a_j}})
    }
    \\
    &\hspace{12mm}\times
    \log
    \frac{
        \ps{\bfe^k}{
            \widetilde{\denoiserD}_t^{a_{j+1},\ell}(X_t^{\theta_{a_j}})
        }
    }{
        \ps{\bfe^k}{
            \denoiserD_t^{\theta_{a_{j+1}},\ell}(X_t^{\theta_{a_j}})
        }
    }.
\end{aligned}
\end{equation}
Thus, at each masked position, the KL divergence is computed as the categorical KL over the $K$ vocabulary probabilities and then averaged across masked positions. Since the target denoiser is frozen, the target-entropy term is constant with respect to $\theta_{a_{j+1}}$, and the same update may be implemented as categorical cross-entropy. The current denoiser and the conditional soft value model remain frozen during this optimization, and gradients are propagated only through $\theta_{a_{j+1}}$.

\begin{algorithm}[H]
\caption{Practical Iterative Value-Guided Tilting}
\label{alg:practical-ivt}
\textbf{Input:} tilt levels $0=a_0<a_1<\cdots<a_J=A$; initial denoiser parameters $\theta_{a_0}$; initial conditional soft value parameters $\varphi_{a_0}$; reward oracle $r$; forward kernel $q_{t\tbar0}$; bank size $M$; conditional soft value and denoiser optimization budgets.
\begin{algorithmic}[1]
\FOR{$j=0,\ldots,J-1$}
    \STATE Set $\delta_j\leftarrow a_{j+1}-a_j$ and freeze $\theta_{a_j}$.
    \STATE Sample $X_0^{(i)}\sim p_0^{\theta_{a_j}}$ and store $r(X_0^{(i)})$ for $i\in\{1,\ldots,M\}$.
    \STATE \textbf{Learning the conditional soft value.}
    \STATE At $j=0$, initialize $\varphi_{a_0}$ with a token-independent output. For $j>0$, \textbf{warm-start} $\varphi_{a_j}\leftarrow\varphi_{a_{j-1}}$ and retain the conditional soft value optimizer state.
    \FOR{each conditional soft value update}
        \STATE Sample $X_0^{\theta_{a_j}}$ and its stored reward from the current bank, sample $t\sim\Unif([0,1])$, and draw $X_t^{\theta_{a_j}}\sim q_{t\tbar0}(\cdot\mid X_0^{\theta_{a_j}})$.
        \STATE Update $\varphi_{a_j}$ using \eqref{eq:practical-gkl-integrand} or \eqref{eq:practical-fo-integrand}.
    \ENDFOR
    \STATE \textbf{Distilling the target into our model.}
    \STATE Freeze $\varphi_{a_j}$ and initialize $\theta_{a_{j+1}}\leftarrow\theta_{a_j}$ while retaining the denoiser optimizer state.
    \FOR{each denoiser update}
        \STATE Sample a sequence from the current bank, sample $t\sim\Unif([0,1])$, and draw a fresh forward corruption $X_t^{\theta_{a_j}}$.
        \STATE Construct $\widetilde{\denoiserD}_t^{a_{j+1},\ell}(X_t^{\theta_{a_j}})$ using \eqref{eq:practical-tilted-denoiser}.
        \STATE Update only $\theta_{a_{j+1}}$ using \eqref{eq:practical-model-integrand}.
    \ENDFOR
    \STATE Retain $\theta_{a_{j+1}}$, $\varphi_{a_j}$, and both optimizer states, and discard the current bank.
\ENDFOR
\end{algorithmic}
\textbf{Output:} reward-tilted masked denoiser with parameters $\theta_{a_J}$.
\end{algorithm}

The rewarded bank is phase-local and is discarded after the transition $a_j\to a_{j+1}$. For every $j>0$, the conditional soft value parameters and their optimizer state are warm-started from the preceding stage because consecutive stages correspond to nearby tilted distributions. The token-independent initialization at the first stage leaves the current denoiser unchanged after the normalization in \eqref{eq:practical-tilted-denoiser}.

        \clearpage
        \section{Convergence of IVT in Kullback-Leibler divergence}

In addition to the theoretical guarantees established using the TV-distance approach, we also establish the convergence of the IVT algorithm using the KL-divergence argument. We present the error analysis in terms of denoiser posteriors; the corresponding analysis using LOO posteriors follows similarly from the identity \eqref{eq:identity}.

\paragraph{Approximation assumptions}

\begin{assumption}[Pre-train accuracy]
\label{ass:convergence-initial}
There exists $\varepsilon_0\geq 0$ such that
\begin{align*}
    E_0 = \int_0^{1} \eta_t
     \E \l[ \sum_{\ell \in \mathcal M(X_t^{a_0})}
        \sum_{y \in \bar\msv}  
        \ps{y}{\denoiserD^{a_0,\ell}_t(X_t^{a_0})}
        \l|
           \log \l(\frac{\ps{y}{\denoiserD^{a_0,\ell}_t(X_t^{a_0})}}{\ps{y}{\denoiserD^{\theta_0,\ell}_t(X_t^{a_0})}}
           \r)
        \r| 
    \r] \rmd t 
    \leq \varepsilon_0 \eqsp.
\end{align*}
\end{assumption}

\begin{assumption}[Per-phase critic fit]
\label{ass:convergence-critic}
For every phase $j\in\{0,\ldots,J-1\}$, there exists  $\varepsilon_{C,j}\geq0$ such that
\begin{align}
    \int_0^1 \eta_t
    \E 
    \l[ 
        \sum_{\ell \in \mathcal M(X_t^{\theta_j})} \Psi \l( 
            \rme^{h^{\theta_j, \ell}_t (X_0^{\theta_j, \ell} ; X_t^{\theta_j})}
            \, , \,
            \rme^{h^{\varphi_j, \ell}_t (X_0^{\theta_j, \ell} ; X_t^{\theta_j}) }
        \r) 
    \r] \rmd t 
    &\leq \varepsilon_{C,j} \eqsp, \label{ass:critic_kl_loss} \\
    \int_0^1 \eta_t
    \E 
    \l[ 
        \sum_{\ell \in \mathcal M(X_t^{\theta_j})}  \l( 
            \rme^{h^{\theta_j, \ell}_t (X_0^{\theta_j, \ell} ; X_t^{\theta_j})}
            -
            \rme^{h^{\varphi_j, \ell}_t (X_0^{\theta_j, \ell} ; X_t^{\theta_j}) }
        \r)^2 
    \r] \rmd t 
    &\leq \varepsilon^2_{C,j} \eqsp, \label{ass:critic_l2_loss}
\end{align}
where $\Psi(u,v) = u\log(u/v) -u+v$ and \(h_t^{\theta_j, \ell}(y;x_t) = \log \E \l[ \rme^{\delta_j r(X_0^{\theta_j})} \mid 
X_t^{\theta_j} = x_t, \, X_0^{\theta_j, \ell} = y \r] \eqsp.\)
Both assumptions concern critic fitting at phase $j$. Their left-hand sides are the excess risks of the entropy-based loss $\mathrm{L}_{\mathrm{gKL}}$ and the quadratic loss $\mathrm{L}_2$, respectively, restricted to masked positions.

\end{assumption}

\begin{assumption}[Per-phase model fit]
\label{ass:convergence-model}
For every phase $j\in\{0,\ldots,J-1\}$, there exists $\varepsilon_{M,j}\geq0$ such that
\begin{align}
   &{\mathrm{L}}_{\mathrm{model}}(\theta_{j+1})=\int_0^1 \eta_t
\mathbb E
\left[
\sum_{\ell \in \mathcal M(X_t^{\theta_j})}
\KL\!\left(
\widetilde\denoiserD^{a_{j+1},\ell}_t(X_t^{\theta_j})
\,\middle\|\,
\denoiserD^{\theta_{j+1},\ell}_t(X_t^{\theta_j})
\right)
\right] \, \rmd t  \leq \varepsilon_{M,j}\eqsp,\label{ass:model_kl_loss} \\
 &{\mathrm{L}}_{\mathrm{model},2}(\theta_{j+1})=\int_0^1 \eta_t
\mathbb E
\left[
\sum_{\substack{\ell \in \mathcal M(X_t^{\theta_j})\\y\in \bar\msv}}
\left(
\ps{y}{\widetilde\denoiserD^{a_{j+1},\ell}_t(X_t^{\theta_j})}
-
\ps{y}
{\denoiserD^{\theta_{j+1},\ell}_t(X_t^{\theta_j})}
\right)^2
\right] \, \rmd t  \leq \varepsilon^2_{M,j} . \label{ass:model_l2_loss}
\end{align}
Assumptions \eqref{ass:model_kl_loss} and \eqref{ass:model_l2_loss} correspond, respectively, to the \(\KL\) loss \(\mathrm{L}_{\mathrm{model}}\) and the quadratic loss used to distill the teacher into the student at each phase.
\end{assumption}

\vspace{-5pt}
\paragraph{Phase-error accumulation}

Define the denoising error after phase $j$ by
\begin{align*}
    E_j
    \eqdef
     \int_0^{1} \eta_t
     \E \l[ \sum_{\ell \in \mathcal M(X_t^{a_j})}
        \sum_{y \in \bar\msv}  \ps{y}{\denoiserD^{a_j,\ell}_t(X_t^{a_j})}
        \l|
           \log 
           \l(\frac{\ps{y}{\denoiserD^{a_j,\ell}_t(X_t^{a_j})}}
           {\ps{y}{\denoiserD^{\theta_j,\ell}_t(X_t^{a_j})}}
           \r)
        \r| 
    \r] \rmd t \eqsp.
\end{align*}
The convergence of the IVT algorithm for the masked corruption process is established as follows.

\begin{mdframed}[
    backgroundcolor=gray!5,
    linecolor=gray!45,
    linewidth=0.6pt,
    roundcorner=2pt,
    innerleftmargin=8pt,
    innerrightmargin=8pt,
    innertopmargin=6pt,
    innerbottommargin=6pt
]
\begin{theorem}
\label{theo:tilt-path-convergence}
Assume \Cref{ass:convergence-reward,ass:convergence-initial,ass:convergence-critic,ass:convergence-model} and suppose there exist constants $C_1, C_2, C_3, C_4, \in (0,\infty)$ such that 
\begin{align*}
 p_0^{a_j} (x_0) &\leq C_1 p_0^{\theta_j}(x_0) \\
     C_2 {\rme^{h_t^{\varphi_j, \ell} (y;x_t)} }&\leq 
    {\rme^{h_t^{\theta_j, \ell}(y;x_t)}}\leq C_3 {\rme^{h_t^{\varphi_j, \ell} (y;x_t)} } \eqsp,
     \\
    {\P(X_0^{\theta_j, \ell} = y | X_t^{\theta_j} = x_t) }
   & \leq C_4 {{\ps{y}{\denoiserD^{\theta_{j}, \ell}_t(x_t)}}  }
\end{align*}
for every $j$, $t, x_0, x_t, y$. Then the denoising error satisfies the recursion
\begin{align*}
     E_{j+1} 
    &\leq 
    \rme^{4\delta_j B_r} E_j
    +  
    \sqrt{2}C_3' \rme^{6\delta_j B_r}(8 \, \delta_j B_r L + \sqrt{L}/C_2) \sqrt{E_j} + c_j \varepsilon_{C,j}
    + d_j \varepsilon_{M,j}
   \eqsp,
\end{align*}
where $C_3' = 1/\min\{1, 1/C_3\}$ and
$c_j := C_1 \bigl[\rme^{3\delta_j B_r}(\sqrt{L}+1)
    + C_3'\rme^{5\delta_j B_r}\sqrt{L}\bigr]$.
The model-error coefficient is
$d_j :=C_1C_3C_4/C_2 \rme^{4\delta_j B_r} (1+ \sqrt{L |\bar\msv|}) $.
Consequently, for any fixed $J \in \N^*$, define 
\begin{align*}
    \varepsilon = \max \l\{ 
        \varepsilon_0 \, , \, 
        \max_{j} \varepsilon_{C,j} \, , \, 
        \max_j \varepsilon_{M,j}
    \r\}  \eqsp,
\end{align*}
and assume $\varepsilon \in [0,1]$. Then
there exists a finite constant $\widetilde{C}_J$ depending on $C_1, C_2, C_3, C_4, |\msv|, L, B_r, \{\delta_j\}_{j=0}^{J-1}$ such that
the generated error satisfies
\begin{align*}
    \KL 
    \l( 
    p^{a_J}_0 \middle\|
    p^{\theta_J}_0
    \r) 
    \leq 
    \widetilde{C}_J 
    \varepsilon^{2^{-J}} \eqsp.
\end{align*}
In particular, $\KL(p_0^{a_J}\| p_0^{\theta_J}) \to 0$ as $\varepsilon \to 0$.
\end{theorem}
\end{mdframed}
\vspace{-1em}
\begin{proof}
    The proof is postponed to \Cref{app:convergence_proofs}
\end{proof}

    \clearpage
    \section{Proofs}
\subsection{Proof of Equation~\ref{eq:tilted-time-marginal}}
\label{app:proof-tilted-time-marginal}

\begin{proofstatement}
\restatedstatement{eq:tilted-time-marginal}
For every $x_t$ such that $p_t^a(x_t)>0$,
\begin{equation*}
    \begin{aligned}
        p_t^{a+\delta}(x_t)
        &\propto
        \rme^{H_t^a(x_t)}p_t^a(x_t)\eqsp,\\
        H_t^a(x_t)
        &=
        \log\sum_{x_0\in\msv^L}
        p_{0\tbar t}^a(x_0\mid x_t)\rme^{\delta r(x_0)}\eqsp.
    \end{aligned}
    \tag{\ref{eq:tilted-time-marginal}}
\end{equation*}
\end{proofstatement}

\backtostatement{eq:tilted-time-marginal}
\begin{proof}[Proof of \eqref{eq:tilted-time-marginal}]
Define the normalization constant
\begin{align*}
    Z_{a,\delta}
    \eqdef
    \sum_{x_0\in\msv^L}p_0^a(x_0)\rme^{\delta r(x_0)}\eqsp.
\end{align*}
Then $p_0^{a+\delta}(x_0)=Z_{a,\delta}^{-1}p_0^a(x_0)\rme^{\delta r(x_0)}$. For every $x_t$ such that $p_t^a(x_t)>0$, expanding the time-$t$ marginal and using Bayes' rule gives
\begin{align*}
    p_t^{a+\delta}(x_t)
    &=\sum_{x_0\in\msv^L}q_{t\tbar0}(x_t\mid x_0)p_0^{a+\delta}(x_0)\\
    &=Z_{a,\delta}^{-1}
    \sum_{x_0\in\msv^L}q_{t\tbar0}(x_t\mid x_0)p_0^a(x_0)\rme^{\delta r(x_0)}\\
    &=Z_{a,\delta}^{-1}p_t^a(x_t)
    \sum_{x_0\in\msv^L}p_{0\tbar t}^a(x_0\mid x_t)\rme^{\delta r(x_0)}\\
    &=Z_{a,\delta}^{-1}\rme^{H_t^a(x_t)}p_t^a(x_t)\eqsp.
\end{align*}
Since $Z_{a,\delta}$ does not depend on $x_t$, this proves the claimed proportionality.
\end{proof}

\subsection{Derivation of the denoising target}
\label{app:proofs}
\label{proof:token-tilt}

\begin{proofstatement}
We recall the denoising identity \eqref{eq:token-tilt}.
Let $\ell\in\{1,\ldots,L\}$.
Then the denoiser at tilt level $a+\delta$ satisfies the following identity for $\ell\in[L]$ and $x_t\in\msx$:
\[
\denoiserD_t^{a+\delta,\ell}(x_t)
= \sum_{j\in[K]}
\frac{
\ps{\bfe^j}{\denoiserD_t^{a,\ell}(x_t)}\,
\exp(h_t^{a,\ell}(\bfe^j;x_t))\bfe^j
}{
\displaystyle
\sum_{j'\in[K]}
\ps{\bfe^{j'}}{\denoiserD_t^{a,\ell}(x_t)}\,
\exp(h_t^{a,\ell}(\bfe^{j'};x_t))
}\eqsp.
\]
For reference, the token-wise function used above is defined, for $x_0^\ell\in\msv$, by
\begin{equation*}
    h_t^{a,\ell}(x_0^\ell;x_t)
    =
    \log\frac{
        \displaystyle\sum_{x_0^{-\ell}\in\msv^{L-1}}
        \rme^{\delta r(x_0)}p_{0\tbar t}^a(x_0\mid x_t)
    }{
        \ps{x_0^\ell}{\denoiserD_t^{a,\ell}(x_t)}
    }\eqsp.
    \tag{\ref{eq:token-denoiser-update}}
\end{equation*}
\end{proofstatement}

\backtostatement{eq:token-tilt}
\begin{proof}
Fix $t$, $\ell$, and $x_t$ with $p_t^a(x_t)>0$. Bayes' rule and the relation $p_0^{a+\delta}(x_0)=Z_{a,\delta}^{-1}p_0^a(x_0)\rme^{\delta r(x_0)}$ give the clean posterior directly as
\begin{align*}
    p_{0\tbar t}^{a+\delta}(x_0\mid x_t)
    &=
    \frac{
        q_{t\tbar0}(x_t\mid x_0)p_0^a(x_0)\rme^{\delta r(x_0)}
    }{
        \displaystyle\sum_{\tilde{x}_0\in\msv^L}
        q_{t\tbar0}(x_t\mid \tilde{x}_0)
        p_0^a(\tilde{x}_0) \rme^{\delta r(\tilde{x}_0)}
    }\\
    &=
    \frac{
        p_{0\tbar t}^a(x_0\mid x_t)\rme^{\delta r(x_0)}
    }{
        \displaystyle\sum_{\tilde{x}_0\in\msv^L}
        p_{0\tbar t}^a(\tilde{x}_0\mid x_t)
        \rme^{\delta r(\tilde{x}_0)}
    }\eqsp.
\end{align*}
The first denominator is the sum of the numerator over every possible clean sequence, and the common factor $Z_{a,\delta}^{-1}$ has canceled. In the second equality, the common factor $p_t^a(x_t)$ arising from Bayes' rule has likewise canceled.

The $\ell$-t row of our denoiser is the marginal of this denoising posterior at position $\ell$.
Thus, for a token \(y\in\msv\), writing \(x_0=(y,x_0^{-\ell})\) for any clean sequence satisfying \(x_0^\ell=y\), we obtain
\begin{align*}
    \ps{y}{\denoiserD_t^{a+\delta,\ell}(x_t)}
    &=
    \sum_{x_0^{-\ell}\in\msv^{L-1}}
    p_{0\tbar t}^{a+\delta}\bigl((y,x_0^{-\ell})\mid x_t\bigr)\\
    &=
    \frac{
        \displaystyle\sum_{x_0^{-\ell}\in\msv^{L-1}}
        p_{0\tbar t}^a\bigl((y,x_0^{-\ell})\mid x_t\bigr)
        \rme^{\delta r((y,x_0^{-\ell}))}
    }{
        \displaystyle\sum_{\tilde{x}_0\in\msv^L}
        p_{0\tbar t}^a(\tilde{x}_0\mid x_t)
        \rme^{\delta r(\tilde{x}_0)}
    }\eqsp.
\end{align*}
By the definition of $h_t^{a,\ell}$, the numerator of this ratio is
\(
    \ps{y}{\denoiserD_t^{a,\ell}(x_t)}
    \rme^{h_t^{a,\ell}(y;x_t)}.
\)
Partitioning the denominator according to the value $z$ of the clean token at position $\ell$ gives
\begin{align*}
    &\sum_{\tilde{x}_0\in\msv^L}
    p_{0\tbar t}^a(\tilde{x}_0\mid x_t)
    \rme^{\delta r(\tilde{x}_0)}\\
    &\qquad=
    \sum_{z\in\msv}
    \sum_{\tilde{x}_0^{-\ell}\in\msv^{L-1}}
    p_{0\tbar t}^a\bigl((z,\tilde{x}_0^{-\ell})\mid x_t\bigr)
    \rme^{\delta r((z,\tilde{x}_0^{-\ell}))}\\
    &\qquad=
    \sum_{z\in\msv}
    \ps{z}{\denoiserD_t^{a,\ell}(x_t)}
    \rme^{h_t^{a,\ell}(z;x_t)}\eqsp.
\end{align*}
Substitution yields the claimed normalized update for the component indexed by $y$. Multiplying this component identity by the corresponding one-hot vector and summing over $y\in\msv$ gives the vector identity in \eqref{eq:token-tilt}. If the current denoiser assigns zero probability to $y$, the corresponding marginal sum is zero at both tilt levels, and the same formula holds under the stated finite extension of $h_t^{a,\ell}$.
\end{proof}

\subsection{Proof of Lemma~\ref{lem:conditional-soft-value-derivative}}
\label{app:proof-conditional-soft-value-derivative}

\begin{proofstatement}
\restatedstatement{lem:conditional-soft-value-derivative}
Let $(X_t^a)_{t\in[0,1]}$ be the forward process initialized from $p_0^a$ in \eqref{eq:tilted-path}, with transitions independent of $a$. For $a\in(0,A)$, $t\in[0,1]$, $\ell\in[L]$, $x_t\in\msx$, and $y\in\msv$, whenever $\mathbb P(X_t^a=x_t,X_0^{a,\ell}=y)>0$, we have
\begin{equation}
\partial_a\log\ps{y}{\denoiserD_t^{a,\ell}(x_t)}
=
v_t^{a,\ell}(y;x_t)
-
\mathbb E\!\left[r(X_0^a)\mid X_t^a=x_t\right] \eqsp.
\end{equation}
The identity also holds at $a=0$ and $a=A$ with one-sided derivatives. Moreover, for $a<A$, as $\delta\downarrow0$ with $a+\delta\leq A$,
\[
h_t^{a,\ell}(y;x_t)
=\delta\,v_t^{a,\ell}(y;x_t)+\mathcal O(\delta^2)\eqsp.
\]
\end{proofstatement}

\backtostatement{lem:conditional-soft-value-derivative}
\begin{proof}
Fix $t$, $\ell$, $x_t$, and $y$ satisfying the positivity condition. Set
$w_t^a(x_0;x_t)\coloneqq p_0^{\mathrm{base}}(x_0)\rme^{a r(x_0)}q_{t\tbar0}(x_t\mid x_0)$.
By Bayes' rule and \eqref{eq:tilted-path},
\[
\ps{y}{\denoiserD_t^{a,\ell}(x_t)}
=
\frac{\displaystyle\sum_{x_0\in\msx:\,x_0^\ell=y}w_t^a(x_0;x_t)}
{\displaystyle\sum_{x_0\in\msx}w_t^a(x_0;x_t)}.
\]
Both sums are positive on the stated support, which is independent of $a$. Since $\msx$ is finite and the forward kernel does not depend on $a$, we can differentiate term by term, using $\partial_a w_t^a(x_0;x_t)=r(x_0)w_t^a(x_0;x_t)$. Taking the logarithmic derivative yields
\begin{align*}
\partial_a\log\ps{y}{\denoiserD_t^{a,\ell}(x_t)}
&=
\frac{\displaystyle\sum_{x_0\in\msx:\,x_0^\ell=y}r(x_0)w_t^a(x_0;x_t)}
{\displaystyle\sum_{x_0\in\msx:\,x_0^\ell=y}w_t^a(x_0;x_t)}
-
\frac{\displaystyle\sum_{x_0\in\msx}r(x_0)w_t^a(x_0;x_t)}
{\displaystyle\sum_{x_0\in\msx}w_t^a(x_0;x_t)}
\\
&=
\mathbb E\!\left[r(X_0^a)\mid X_t^a=x_t,X_0^{a,\ell}=y\right]
-
\mathbb E\!\left[r(X_0^a)\mid X_t^a=x_t\right].
\end{align*}
The first expectation is $v_t^{a,\ell}(y;x_t)$ by definition, proving \eqref{eq:update_densoising_derivative}. The same calculation gives the one-sided derivatives at the endpoints.

Finally, $r$ is bounded because $\msx$ is finite. Expanding the conditional exponential moment at $\delta=0$ gives
\[
\mathbb E\!\left[
\rme^{\delta r(X_0^a)}\mid X_t^a=x_t,X_0^{a,\ell}=y
\right]
=1+\delta\,v_t^{a,\ell}(y;x_t)+\mathcal O(\delta^2).
\]
Taking logarithms and using $\log(1+u)=u+\mathcal O(u^2)$ proves the expansion of $h_t^{a,\ell}$.
\end{proof}
\subsection{Proof of Theorem~\ref{theo:tilt-path-convergence_tv}}\label{app:convergence_proofs_tv}

\begin{proofstatement}
\restatedstatement{theo:tilt-path-convergence_tv}
Assume \Cref{ass:convergence-reward}, \Cref{ass:convergence-initial_tv,ass:convergence-critic_tv,ass:convergence-model_tv} and suppose there exist $C_1,C_2\in (0,\infty)$ such that 
\begin{align*}
    \sqrt{1+\chi^2(p_0^{a_j}\| p_0^{\theta_j})} \leq C_1 \eqsp, \qquad 
\rme^{-C_2\delta_j B_r} \leq {\rme^{h_t^{\varphi_j, \looo, \ell} (y;x_t^{-\ell})} }\leq \rme^{C_2\delta_j B_r} \eqsp.
\end{align*}
for every $j$, $t, x_t^{-\ell}, y, \ell$. Let $\delta_{\max}\eqdef\max_{0\leq j<J}\delta_j$. Then it holds that
\begin{align*}
    &\| p_0^{a_J} - p_0^{\theta_J} \|_{\tv} \\
    &\leq \rme^{AB_r(2+16L \rme^{|2-2C_2|\delta_{\max} B_r} + 4C_2 \rme^{2C_2 \delta_{\max} B_r})} \\ &\qquad {}\times \l[\varepsilon_0 + \sqrt{2L }C_1  \rme^{2\delta_{\max} B_r} \varepsilon_{M} + 2C_1 \sqrt{L} \rme^{3\delta_{\max} B_r} \varepsilon_{C} \r],
\end{align*}
where \[
\varepsilon_M = \sum_{j=0}^{J-1} \varepsilon_{M,j} \eqsp, \qquad \varepsilon_C = \sum_{j=0}^{J-1} \varepsilon_{C,j} \eqsp.\]
In particular, $\|p_0^{a_J}- p_0^{\theta_J}\|_{\tv} \to 0$ as $\varepsilon_M, \varepsilon_C, \varepsilon_0 \to 0$.
\end{proofstatement}

\backtostatement{theo:tilt-path-convergence_tv}
\begin{proof}[Proof of \Cref{theo:tilt-path-convergence_tv}]

We begin by expressing the upper bound of TV distance between the generated and the ground-truth distribution at phase $j$ thanks to \Cref{lem:integral}:
\begin{align*}
    \| p_0^{a_j} - p_0^{\theta_j} \|_{\tv} &= \frac{1}{2}\sum_{x} 
    |\bar p_1^{a_j}(x) - \bar p_1^{\theta_j}(x)
    | \\
    &\leq \frac{1}{2}\int_0^1
    \E_{\bar X_t^{a_j} \sim \bar P^{a_j}_t} 
    \l[
        \sum_{z} \l|\bar Q_t^{a_j}(z|\bar X_t^{a_j}) 
        - \bar Q_t^{\theta_j} (z|\bar X_t^{a_j})
        \r|
    \r] \rmd t \eqsp.
\end{align*}
By the zero-row-sum convention $\bar Q_t(x|x) = -\sum_{z\neq x} \bar Q_t(z|x)$, we get 
\begin{align*}
    &\sum_z \l|\bar Q_t^{a_j}(z|\bar X_t^{a_j}) -\bar Q_t^{\theta_j}(z|\bar X_t^{a_j})
    \r| \\
    &=
    \sum_{z \neq \bar X_t^{a_j}} \l|\bar Q_t^{a_j}(z|\bar X_t^{a_j}) -\bar Q_t^{\theta_j}(z|\bar X_t^{a_j})
    \r|
    + 
     \l|\bar Q_t^{a_j}(\bar X_t^{a_j}|\bar X_t^{a_j}) -\bar Q_t^{\theta_j}(\bar X_t^{a_j}|\bar X_t^{a_j})
    \r| \\
    &\leq 2 \sum_{z \neq \bar X_t^{a_j}} \l|\bar Q_t^{a_j}(z|\bar X_t^{a_j}) -\bar Q_t^{\theta_j}(z|\bar X_t^{a_j})
    \r| \eqsp.
\end{align*}
By definition of the exact and learned reversed generators, we are only left with the unmasking cases
\begin{align*}
     &\sum_z \l|\bar Q_t^{a_j}(z|\bar X_t^{a_j}) -\bar Q_t^{\theta_j}(z|\bar X_t^{a_j})
    \r|  \\
    &\leq 
    2\sum_{\ell\in \mathcal M(\bar X_t^{a_j})} \sum_{y\in \bar \msv} 
    \l|\bar Q_t^{a_j}((\bar X_t^{a_j})^{\ell \to y}|\bar X_t^{a_j}) -\bar Q_t^{\theta_j}((\bar X_t^{a_j})^{\ell \to y}|\bar X_t^{a_j})
    \r| \eqsp.
\end{align*}
This together with the relation
\begin{align*}
    \bar Q_t^{a_j} (x_t^{\ell \to y} |x_t)
    = 
    \eta_{1-t}\, \ps{y}{\looDD{a_j,\ell}_{1-t}(x_t^{-\ell})} \eqsp, \qquad 
    \bar Q_t^{\theta_j} (x_t^{\ell \to y}|x_t)
    = 
    \eta_{1-t}\, \ps{y}{\looDD{\theta_j,\ell}_{1-t}(x_t^{-\ell})} 
\end{align*}
for masked position $\ell \in \mathcal M(x_t)$ of $x_t$, where $\eta_t = -\dot\alpha_t/(1-\alpha_t)$, give
\begin{align*}
   & \|p_0^{a_j} - p_0^{\theta_j}\|_{\tv} \\
    &\leq \int_0^1 \eta_{1-t}
    \E \l[ 
    \sum_{\ell \in \mathcal M(X^{a_j}_{1-t})} \sum_{y\in \bar \msv} 
    \l|
        \ps{y}{\looDD{a_j,\ell}_{1-t}(X_{1-t}^{a_j, -\ell})}
        -
        \ps{y}{\looDD{\theta_j,\ell}_{1-t}(X_{1-t}^{a_j, -\ell})}
    \r|
    \r] \rmd t \eqsp.
\end{align*}
Here we used the definition of the true reversed process $\bar X^{a_j}_t = X^{a_j}_{1-t}$. 
Let us show that for any function $\mathcal R$,
\begin{align}\label{eq:identity}
     &\E \l[ \sum_{\ell \in \mathcal M(X_{t}^{a_{j}})}
        \mathcal R(y, X_t^{a_j, -\ell})
    \r]
    = (1-\alpha_t)
     \E \l[ \sum_{\ell =1}^L 
        \mathcal R(y, X_t^{a_j, -\ell})
    \r] \eqsp.
\end{align}
Indeed,
\begin{align*}
    \text{LHS \eqref{eq:identity}} &= 
    \sum_{ x_t} 
    \sum_{\ell=1}^L \1_{\{x_t^\ell = \mask\}}  \mathcal R(y, x_t^{-\ell}) 
    \P(X_t^{a_j} = x_t) \\
    &= 
    \sum_{\ell=1}^L \sum_{x_t^{-\ell}}
     \mathcal R
     (y, x_t^{-\ell})
       \P(X_t^{a_j, -\ell} = x_t^{-\ell}) 
   \sum_{x_t^\ell} 
   \1_{\{x_t^\ell = \mask\}} 
   \P(X_t^{a_j, \ell} = x_t^\ell | X_t^{a_j, -\ell} = x_t^{-\ell}) \eqsp.
\end{align*}
By definition of the independent masking corruption, 
\begin{align*}
     &\sum_{x_t^\ell} 
   \1_{\{x_t^\ell = \mask\}} 
   \P(X_t^{a_j, \ell} = x_t^\ell | X_t^{a_j, -\ell} = x_t^{-\ell}) =  \P(X_t^{a_j, \ell} = \mask |X_t^{a_j, -\ell} = x_t^{-\ell}) =
    1-\alpha_t \eqsp,
\end{align*}
thus 
\begin{align*}
    \text{LHS \eqref{eq:identity}} &=
    (1-\alpha_t) \sum_{\ell=1}^L \sum_{x_t^{-\ell}}
 \mathcal R(y, x_t^{-\ell}) 
    \P(
    X_t^{a_j, -\ell} = x_t^{-\ell}) = \text{RHS \eqref{eq:identity}} \eqsp.
\end{align*} 
Therefore, we can simplify the singularity component $1/(1-\alpha_t)$ of $\eta_t$ and obtain
\begin{align*}
    \|p_0^{a_j} - p_0^{\theta_j}\|_{\tv} &\leq \int_0^1 (-\dot\alpha_{1-t})
    \E \l[ 
    \sum_{\ell =1}^L \sum_{y\in \bar \msv} 
    \l|
        \ps{y}{\looDD{a_j,\ell}_{1-t}(X_{1-t}^{a_j, -\ell})}
        -
        \ps{y}{\looDD{\theta_j,\ell}_{1-t}(X_{1-t}^{a_j, -\ell})}
    \r|
    \r] \rmd t \\
    &=
    \int_0^1 (-\dot\alpha_{t})
    \E \l[ 
    \sum_{\ell =1}^L \sum_{y\in \bar \msv} 
    \l|
        \ps{y}{\looDD{a_j,\ell}_{t}(X_{t}^{a_j, -\ell})}
        -
        \ps{y}{\looDD{\theta_j,\ell}_{t}(X_{t}^{a_j, -\ell})}
    \r|
    \r] \rmd t \eqsp,
\end{align*}
where the last equality follows from the change of variables $t$.
Define 
\begin{align*}
    V_j &= \int_0^1 (-\dot\alpha_{t})
    \E \l[ 
    \sum_{\ell =1}^L \sum_{y\in \bar \msv} 
    \l|
        \ps{y}{\looDD{a_j,\ell}_{t}(X_{t}^{a_j, -\ell})}
        -
        \ps{y}{\looDD{\theta_j,\ell}_{t}(X_{t}^{a_j, -\ell})}
    \r|
    \r] \rmd t \eqsp.
\end{align*}
Recall that $p^{a_j}$ satisfies the tilt-update 
\begin{align*}
    p_t^{a_{j+1}}(x) &=
    \frac{\rme^{H_t^{a_j}(x)} p_t^{a_j}(x)}{\displaystyle \sum_{y \in \msx} \rme^{H_t^{a_j}(y)} p_t^{a_j}(y)} \overset{(\Cref{ass:convergence-reward})}{\leq}
    \rme^{2\delta_j B_r} p_t^{a_j}(x) \eqsp, \qquad x \in \msx.
\end{align*}
where $H$ is defined in \eqref{eq:tilted-time-marginal} and $\delta_j = a_{j+1} - a_j$. This relation allows us to write $V_{j+1}$ in terms of the previous tilted model $X^{a_j}$:
\begin{align*}
    V_{j+1}
    &\leq 
    \rme^{2\delta_j B_r} \int_0^1 (-\dot\alpha_{t})
    \E \l[ 
    \sum_{\ell =1}^L \sum_{y\in \bar \msv} 
    \l|
        \ps{y}{\looDD{a_{j+1},\ell}_{t}(X_{t}^{a_j, -\ell})}
        -
        \ps{y}{\looDD{\theta_{j+1},\ell}_{t}(X_{t}^{a_j, -\ell})}
    \r|
    \r] \rmd t \eqsp.
\end{align*}
By the triangle inequality, 
\begin{align*}
    V_{j+1}
    &\leq 
    \rme^{2\delta_j B_r} \int_0^1 (-\dot\alpha_{t})
    \E \l[ 
    \sum_{\ell =1}^L \sum_{y\in \bar \msv} 
    \l|
        \ps{y}{\wlooDD{a_{j+1},\ell}_{t}(X_{t}^{a_j, -\ell})}
        -
        \ps{y}{\looDD{\theta_{j+1},\ell}_{t}(X_{t}^{a_j, -\ell})}
    \r|
    \r] \rmd t \\
    &+ \rme^{2\delta_j B_r} \int_0^1 (-\dot\alpha_{t})
    \E \l[ 
    \sum_{\ell =1}^L \sum_{y\in \bar \msv} 
    \l|
        \ps{y}{\looDD{a_{j+1},\ell}_{t}(X_{t}^{a_j, -\ell})}
        -
        \ps{y}{\wlooDD{a_{j+1},\ell}_{t}(X_{t}^{a_j, -\ell})}
    \r|
    \r] \rmd t \eqsp. 
\end{align*}
We denote by $V_{j+1}^1, V_{j
+1}^2$ the first and the second quantity above, respectively.
By definition of TV distance and Pinsker's inequality, we have
\begingroup
\small
\begin{align*}
    &V_{j+1}^1 
    =  
    2\rme^{2\delta_j B_r}\int_0^1 (-\dot\alpha_{t})
   \sum_{\ell =1}^L \E \l[ \frac{p_t^{a_j, -\ell}(X_t^{\theta_j, -\ell})}{p_t^{\theta_j, -\ell}(X_t^{\theta_j, -\ell})}
    \l\|
        {\wlooDD{a_{j+1},\ell}_{t}(X_{t}^{\theta_j, -\ell})}
        -
        {\looDD{\theta_{j+1},\ell}_{t}(X_{t}^{\theta_j, -\ell})}
    \r\|_{\tv}
    \r] \rmd t \\
    &\leq
     \sqrt{2} 
    \rme^{2\delta_j B_r} \int_0^1 (-\dot\alpha_{t})
   \sum_{\ell =1}^L  \E \l[ \frac{p_t^{a_j, -\ell}(X_t^{\theta_j, -\ell})}{p_t^{\theta_j, -\ell}(X_t^{\theta_j, -\ell})}
     \sqrt{\KL\l(
        {\wlooDD{a_{j+1},\ell}_{t}(X_{t}^{\theta_j, -\ell})}
        \middle\|
        {\looDD{\theta_{j+1},\ell}_{t}(X_{t}^{\theta_j, -\ell})}
    \r)}
    \r] \rmd t
    \eqsp.
\end{align*}
\endgroup
Applying Cauchy-Schwarz inequalities yields
\begin{align}
    V_{j+1}^1 &\leq
     \sqrt{2} 
    \rme^{2\delta_j B_r} \int_0^1 (-\dot\alpha_{t})
   \sum_{\ell =1}^L \sqrt{\E \l[ \l( \frac{p_t^{a_j,-\ell}(X_t^{\theta_j, -\ell})}{p_t^{\theta_j,-\ell}(X_t^{\theta_j, -\ell})}\r)^2\r]} \notag\\
   &\hspace{4cm}\sqrt{\E\l[\KL\l(
        {\wlooDD{a_{j+1},\ell}_{t}(X_{t}^{\theta_j, -\ell})}
        \middle\|
        {\looDD{\theta_{j+1},\ell}_{t}(X_{t}^{\theta_j, -\ell})}
    \r)\r]}
    \rmd t \notag
    \\
    &=  \sqrt{2} 
    \rme^{2\delta_j B_r} \int_0^1 (-\dot\alpha_{t})
   \sum_{\ell =1}^L \sqrt{1+\chi^2(p_t^{a_j,-\ell}\| p_t^{\theta_j, -\ell})}\notag\\
   &\hspace{4cm}\sqrt{\E\l[\KL\l(
        {\wlooDD{a_{j+1},\ell}_{t}(X_{t}^{\theta_j, -\ell})}
        \middle\|
        {\looDD{\theta_{j+1},\ell}_{t}(X_{t}^{\theta_j, -\ell})}
    \r)\r]}
    \rmd t \notag \eqsp,
\end{align}
where we used the fact that 
\begin{align*}
    1+ \chi^2(p_t^{a_j,-\ell}\| p_t^{\theta_j, -\ell}) = 1+ \sum_{x_t^{-\ell}} \frac{\l(p_t^{a_j,-\ell}(x_t^{-\ell})- p_t^{\theta_j,-\ell}(x_t^{-\ell}) \r)^2}{p_t^{\theta_j,-\ell}(x_t^{-\ell})} = \E \l[ \l( \frac{p_t^{a_j,-\ell}(X_t^{\theta_j, -\ell})}{p_t^{\theta_j,-\ell}(X_t^{\theta_j, -\ell})}\r)^2 \r] \eqsp.  
\end{align*} 
On the other hand, by the data processing inequality, we get that
\begin{align*}
    \chi^2(p_t^{a_j,-\ell}\| p_t^{\theta_j, -\ell}) \leq \chi^2(p_0^{a_j}\| p_0^{\theta_j})\eqsp.
\end{align*}
This together with Cauchy-Schwarz inequality imply
\begin{align}
    V_{j+1}^1
     &\leq \sqrt{2L} C_1 \rme^{2\delta_j B_r}  \sqrt{\int_0^1 (-\dot\alpha_t) \rmd t} \notag
    \\
    &\hspace{1cm}
    \sqrt{\int_0^1 (-\dot\alpha_{t})
    \E \l[ 
    \sum_{\ell =1}^L 
    \KL\l(
        {\wlooDD{a_{j+1},\ell}_{t}(X_{t}^{\theta_j, -\ell})}
        \middle\|{\looDD{\theta_{j+1},\ell}_{t}(X_{t}^{\theta_j, -\ell})}
    \r)
    \r] \rmd t } \notag 
    \\
    &\overset{\Cref{ass:convergence-model_tv}}{\leq } \sqrt{2L }  C_1 \rme^{2\delta_j B_r} \varepsilon_{M,j} \eqsp, \label{eq:v_j+1_1}
\end{align}
where the last derivation follows from \Cref{ass:convergence-model_tv} on the model-quadratic loss and the fact that 
\begin{align*}
    \int_0^1 (-\dot\alpha_t) \rmd t = \alpha_0 - \alpha_1 = 1-0 =1 \eqsp.
\end{align*}
Concerning $V_{j+1}^2$, the triangle inequality gives
\begin{align*}
    V_{j+1}^2 &\leq V_{j+1}^{2.1} + V_{j+1}^{2.2} + V_{j+1}^{2.3} + 
    V_{j+1}^{2.4} \eqsp,
\end{align*}
where 
\begin{align*}
    &V_{j+1}^{2.1} = 
    \rme^{2\delta_j B_r}\int_0^1
    (-\dot\alpha_t)
    \E \Bigg[
    \sum_{\ell=1}^L \sum_{y \in \bar\msv}
     \Bigg|
        \frac{\ps{y}{\looDD{a_{j},\ell}_{t}(X_{t}^{a_j, -\ell}) }\rme^{h_t^{a_j,\looo, \ell}(y; X_t^{a_j,-\ell})} }{\sum_{z}\ps{z}{\looDD{a_{j},\ell}_{t}(X_{t}^{a_j, -\ell}) }\rme^{h_t^{a_j,\looo, \ell}(z; X_t^{a_j,-\ell})} }\\
        &\hspace{4.5cm}
        -
        \frac{\ps{y}{\looDD{a_{j},\ell}_{t}(X_{t}^{a_j, -\ell}) }\rme^{h_t^{\theta_j,\looo, \ell}(y; X_t^{a_j,-\ell})} }{\sum_z\ps{z}{\looDD{a_{j},\ell}_{t}(X_{t}^{a_j, -\ell}) }\rme^{h_t^{\theta_j,\looo, \ell}(z; X_t^{a_j,-\ell})} }
        \Bigg|
    \Bigg] \rmd t \\
    &V_{j+1}^{2.2} = \rme^{2\delta_j B_r} \int_0^1 (-\dot\alpha_t)
   \E \Bigg[
    \sum_{\ell=1}^L \sum_{y \in \bar\msv}
     \Bigg|
        \frac{\ps{y}{\looDD{a_{j},\ell}_{t}(X_{t}^{a_j, -\ell}) }\rme^{h_t^{\theta_j,\looo, \ell}(y; X_t^{a_j,-\ell})} }{\sum_{z}\ps{z}{\looDD{a_{j},\ell}_{t}(X_{t}^{a_j, -\ell}) }\rme^{h_t^{\theta_j,\looo, \ell}(z; X_t^{a_j,-\ell})} }\\
        &\hspace{4.5cm}
        -
        \frac{\ps{y}{\looDD{a_{j},\ell}_{t}(X_{t}^{a_j, -\ell}) }\rme^{h_t^{\varphi_j,\looo, \ell}(y; X_t^{a_j,-\ell})} }{\sum_z\ps{z}{\looDD{a_{j},\ell}_{t}(X_{t}^{a_j, -\ell}) }\rme^{h_t^{\varphi_j,\looo, \ell}(z; X_t^{a_j,-\ell})} }
        \Bigg|
    \Bigg] \rmd t  \\
    &V_{j+1}^{2.3} = 
    \rme^{2\delta_j B_r} \int_0^1 (-\dot\alpha_t)
    \E \Bigg[
    \sum_{\ell=1}^L \sum_{y \in \bar\msv}
     \Bigg|
        \frac{\ps{y}{\looDD{a_{j},\ell}_{t}(X_{t}^{a_j, -\ell}) }\rme^{h_t^{\varphi_j,\looo, \ell}(y; X_t^{a_j,-\ell})} }{\sum_{z}\ps{z}{\looDD{a_{j},\ell}_{t}(X_{t}^{a_j, -\ell}) }\rme^{h_t^{\varphi_j,\looo, \ell}(z; X_t^{a_j,-\ell})} }\\
        &\hspace{4.5cm}
        -
        \frac{\ps{y}{\looDD{a_{j},\ell}_{t}(X_{t}^{a_j, -\ell}) }\rme^{h_t^{\varphi_j,\looo, \ell}(y; X_t^{a_j,-\ell})} }{\sum_z\ps{z}{\looDD{\theta_{j},\ell}_{t}(X_{t}^{a_j, -\ell}) }\rme^{h_t^{\varphi_j,\looo, \ell}(z; X_t^{a_j,-\ell})} }
        \Bigg|
    \Bigg] \rmd t \\
   & V_{j+1}^{2.4} =
    \rme^{2\delta_j B_r}\int_0^1
    (-\dot\alpha_t)\\
    &\hspace{1cm}\E \l[
    \sum_{\ell=1}^L \frac{\sum_{y}
    \rme^{h_t^{\varphi_j,\looo, \ell}(y; X_t^{a_j,-\ell})}
     \l|
        \ps{y}{\looDD{a_{j},\ell}_{t}(X_{t}^{a_j, -\ell})} 
        -
         \ps{y}{\looDD{\theta_{j},\ell}_{t}(X_{t}^{a_j, -\ell})} 
        \r|}{\sum_z\ps{z}{\looDD{\theta_{j},\ell}_{t}(X_{t}^{a_j, -\ell}) }\rme^{h_t^{\varphi_j,\looo, \ell}(z; X_t^{a_j,-\ell})} }
    \r] \rmd t \eqsp.
\end{align*}
 To estimate $V_{j+1}^{2.1}$, we leverage the normalization inequality
\begin{align*}
    \sum_i \l| \frac{a_i}{\sum_i a_i}
    -
    \frac{b_i}{\sum_i b_i}
    \r| \leq \frac{2\sum_i|a_i-b_i|}{\sum_i a_i} \eqsp,
\end{align*}
and the fact $ \sum_{z\in \bar\msv}\ps{z}{\looDD{a_{j},\ell}_{t}(x_t^{-\ell})}\rme^{h_t^{a_j,\looo, \ell}(z; x_t^{-\ell})} \overset{\Cref{ass:convergence-reward}}{\geq} \rme^{-\delta_j B_r} $
to obtain
\begin{align*}
   & V_{j+1}^{2.1} 
    \leq 2 \rme^{3\delta_j B_r} \int_0^1 (-\dot\alpha_t) 
    \E
    \l[ 
        \sum_{\ell=1}^L \l| \rme^{h_t^{a_j,\looo, \ell}(X_0^{a_j,\ell}; X_t^{a_j,-\ell})}
        -
        \rme^{h_t^{\theta_j,\looo, \ell}(X_0^{a_j,\ell}; X_t^{a_j,-\ell})}
        \r|
    \r] \rmd t\\
    &\leq 2 \rme^{3\delta_j B_r} \int_0^1 (-\dot\alpha_t) 
     \sum_{\ell=1}^L\E_{(x_0^\ell, x_t^{-\ell}) \sim p^{a_j,\ell}_{0,t}}  \\
     &
     \Bigg[
        \Bigg|
       \E \l[\rme^{\delta_j r(X_0^{a_j})}
       \middle|
       X_0^{a_j, \ell} = x_0^\ell\, , X_t^{a_j, -\ell} = x_t^{-\ell}
       \r] 
       -
        \E \l[\rme^{\delta_j r(X_0^{\theta_j})}
       \middle|
       X_0^{\theta_j, \ell} = x_0^\ell\, , X_t^{\theta_j, -\ell} = x_t^{-\ell}
       \r]
        \Bigg|
    \Bigg] \rmd t
\end{align*}
By \Cref{ass:convergence-reward}, $\rme^{\delta_j r(x_0)} \in [\rme^{-\delta_j B_r}\, , \,  \rme^{\delta_j B_r}]$ for any $x_0 \in \bar\msv^L$, thus
\begin{align*}
    & \Bigg|
       \E \l[\rme^{\delta_j r(X_0^{a_j})}
       \middle|
       X_0^{a_j, \ell} = x_0^\ell\, , X_t^{a_j, -\ell} = x_t^{-\ell}
       \r] 
       -
        \E \l[\rme^{\delta_j r(X_0^{\theta_j})}
       \middle|
       X_0^{\theta_j, \ell} = x_0^\ell\, , X_t^{\theta_j, -\ell} = x_t^{-\ell}
       \r]
        \Bigg| \\
        &= 
        \l|
            \sum_{x_0^{-\ell} \in \bar\msv^{L-1}} 
            (\rme^{\delta_j r(x_0) } - \rme^{-\delta_j B_r})
            \l(
                \P^{a_j, \ell}_{0|t}( x_0^{-\ell} |  x_0^\ell\, ,  x_t^{-\ell})
                - 
                \P^{\theta_j, \ell}_{0|t}( x_0^{-\ell} | 
                 x_0^\ell\, , x_t^{-\ell})
            \r)
        \r| \\
        &\leq 
        (\rme^{\delta_j B_r} - \rme^{-\delta_j B_r}) 
        \sum_{x_0^{-\ell}}\l|
        \P^{a_j, \ell}_{0|t}( x_0^{-\ell} |  x_0^\ell\, ,  x_t^{-\ell})
                - 
                \P^{\theta_j, \ell}_{0|t}( x_0^{-\ell}| 
                 x_0^\ell\, , x_t^{-\ell})
        \r| \eqsp,
\end{align*}
where we denote
\begin{align*}
    \P^{a_j, \ell}_{0|t}(x_0^{-\ell} | x_0^\ell, x_t^{-\ell})
    &= 
    \P\l( X_0^{a_j, -\ell} = x_0^{-\ell} \middle| X_0^{a_j, \ell}= x_0^\ell \, ,\, X_t^{a_j, -\ell} = x_t^{-\ell} \r) \\
    \P^{\theta_j, \ell}_{0|t}(x_0^{-\ell} | x_0^\ell, x_t^{-\ell})
    &= 
    \P\l( X_0^{\theta_j, -\ell} = x_0^{-\ell} \middle| X_0^{\theta_j, \ell}= x_0^\ell \, ,\, X_t^{\theta_j, -\ell} = x_t^{-\ell} \r) \eqsp.
\end{align*}
The preceding upper bound together with the inequality $\rme^x \geq x+1$ yields
\begin{align*}
    V_{j+1}^{2.1} 
    &\leq 
      4\delta_j B_r\rme^{4\delta_j B_r}
     \int_0^1 (-\dot\alpha_t)
      \sum_{\ell=1}^L \E_{(x_0^\ell, x_t^{-\ell}) \sim p^{a_j,\ell}_{0,t}}
     \\
     &\hspace{4cm}\l[
    \sum_{x_0^{-\ell}}
     \l|
        \P^{a_j, \ell}_{0|t}( x_0^{-\ell}|  x_0^\ell\, ,  x_t^{-\ell})
                - 
                \P^{\theta_j, \ell}_{0|t}( x_0^{-\ell} | 
                 x_0^\ell\, , x_t^{-\ell})
        \r| 
        \r] \rmd t\eqsp.
\end{align*}
Since $\P^{a_j}_{[0,1]}$ and $\P^{\theta_j}_{[0,1]}$ are driven by the same forward kernel, we get that
\begin{align*}
    & \E_{(x_0^\ell, x_t^{-\ell}) \sim p^{a_j,\ell}_{0,t}}
\l[
     \sum_{x_0^{-\ell}}
     \l|
        \P^{a_j, \ell}_{0|t}( x_0^{-\ell}|  x_0^\ell\, ,  x_t^{-\ell})
                - 
                \P^{\theta_j, \ell}_{0|t}( x_0^{-\ell} | 
                 x_0^\ell\, , x_t^{-\ell})
        \r| 
        \r]\\
        &= \sum_{x_0,x_t^{-\ell}} \l|\P^{a_j, \ell}_{0|t}( x_0^{-\ell}|  x_0^\ell\, ,  x_t^{-\ell})
                - 
                \P^{\theta_j, \ell}_{0|t}( x_0^{-\ell} | 
                 x_0^\ell\, , x_t^{-\ell})
        \r| p_{0,t}^{a_j,\ell}(x_0^\ell, x_t^{-\ell}) \\
        &\leq \sum_{x_0,x_t^{-\ell}} \l|p_{0,t}^{a_j,\ell}(x_0, x_t^{-\ell}) 
        - p_{0,t}^{\theta_j,\ell}(x_0, x_t^{-\ell}) \r| \\
        &\qquad + \sum_{x_0,x_t^{-\ell}}
        \l| \P^{\theta_j, \ell}_{0|t}( x_0^{-\ell} | 
                 x_0^\ell\, , x_t^{-\ell}) \l(p_{0,t}^{a_j,\ell}(x_0^\ell, x_t^{-\ell}) 
                 - p_{0,t}^{\theta_j,\ell}(x_0^\ell, x_t^{-\ell}) \r)\r|\\
        &\leq 
        \sum_{x_0,x_t^{-\ell}} q_{t|0}(x_t^{-\ell}|x_0) \l|p_{0}^{a_j}(x_0)
        - p_{0}^{\theta_j}(x_0) \r| + \sum_{x_0^\ell, x_t^{-\ell}}  \l| p_{0,t}^{a_j,\ell}(x_0^\ell, x_t^{-\ell}) 
                 - p_{0,t}^{\theta_j,\ell}(x_0^\ell, x_t^{-\ell}) \r| \\
        &\leq \sum_{x_0}  \l|p_{0}^{a_j}(x_0)
        - p_{0}^{\theta_j}(x_0) \r| +
        \sum_{x_0,x_t^{-\ell}} \l|p_{0,t}^{a_j,\ell}(x_0, x_t^{-\ell}) 
        - p_{0,t}^{\theta_j,\ell}(x_0, x_t^{-\ell}) \r|\\
       & \leq 4 \l\|p_{0}^{a_j}
        - p_{0}^{\theta_j}\r\|_{\tv} \leq 4V_j \eqsp.
\end{align*}
The bound on $V_{j+1}^{2.1}$ thus follows
\begin{align}
    V_{j+1}^{2.1} &\leq 16 \delta_j B_r \rme^{4 \delta_j B_r}L V_j \int_0^1 (-\dot\alpha_t) \rmd t = 16 \delta_j B_r \rme^{4 \delta_j B_r}L V_j \eqsp. \label{eq:v_j+1_2.1}
\end{align}
For $V_{j+1}^{2.2}$, exploiting the normalization inequality and the uniform lower bound $\rme^{h_t^{\theta_j, \looo, \ell}(z,x_t^{-\ell})} \geq \rme^{-\delta_j B_r}$ again gives
\begin{align}
    V_{j+1}^{2.2} &\leq 2\rme^{3\delta_j B_r}\int_0^1
    (-\dot\alpha_t)
    \E \l[
    \sum_{\ell=1}^L 
     \l|
       \rme^{h_t^{\theta_j,\looo, \ell}(X_0^{a_j,\ell}; X_t^{a_j,-\ell})}
        -
        \rme^{h_t^{\varphi_j,\looo, \ell}(X_0^{a_j,\ell}; X_t^{a_j,-\ell})}
        \r|
    \r] \rmd t \notag \\
    &\leq 2\rme^{3\delta_j B_r}\int_0^1
    (-\dot\alpha_t)\\
    &\hspace{1cm}
    \sum_{\ell=1}^L  \E \l[
   \frac{p_{0,t}^{a_j;\ell,-\ell}(X_0^{\theta_j,\ell}, X_t^{\theta_j, -\ell})}{p_{0,t}^{\theta_j;\ell,-\ell}(X_0^{\theta_j,\ell}, X_t^{\theta_j, -\ell})}
     \l|
       \rme^{h_t^{\theta_j,\looo, \ell}(X_0^{\theta_j,\ell}; X_t^{\theta_j,-\ell})}
        -
        \rme^{h_t^{\varphi_j,\looo, \ell}(X_0^{\theta_j,\ell}; X_t^{\theta_j,-\ell})}
        \r|
    \r] \rmd t \notag \\
    &\leq 
    2C_1\sqrt{L}\rme^{3\delta_j B_r}\sqrt{\int_0^1
    (-\dot\alpha_t) \rmd t} \notag\\
    &\hspace{2cm}
    \sqrt{\int_0^1
    (-\dot\alpha_t) \E \l[
    \sum_{\ell=1}^L 
     \l(
       \rme^{h_t^{\theta_j,\looo, \ell}(X_0^{\theta_j,\ell}; X_t^{\theta_j,-\ell})}
        -
        \rme^{h_t^{\varphi_j,\looo, \ell}(X_0^{\theta_j,\ell}; X_t^{\theta_j,-\ell})}
        \r)^2
    \r] \rmd t} \notag \\
    &\overset{\Cref{ass:convergence-critic_tv}}{\leq} 2C_1\sqrt{L}\rme^{3\delta_j B_r} \varepsilon_{C,j} \eqsp, \label{eq:v_j+1_2.2}
\end{align}
where the second inequality follows the Cauchy-Schwarz inequality and the data processing inequality for $\chi^2$ divergence, similarly to $V_{j+1}^1$. 

For $V_{j+1}^{2.3}$, we leverage the uniform bound of learned critic $\rme^{h_t^{\varphi_j, \looo, \ell}(y,x_t^{-\ell})} \in [\rme^{-C_2 \delta_j B_r}, \rme^{C_2 \delta_j B_r}]$:
\begin{align*}
    &V_{j+1}^{2.3} \leq 
    \rme^{(2+3C_2)\delta_j B_r} \int_0^1 (-\dot\alpha_t)\\
   &\hspace{1cm} 
   \E \Bigg[
    \sum_{\ell=1}^L 
     \Bigg| \sum_{z}\rme^{h_t^{\varphi_j,\looo, \ell}(z; X_t^{a_j,-\ell})} \l( \ps{z}{\looDD{a_{j},\ell}_{t}(X_{t}^{a_j, -\ell}) } 
     - \ps{z}{\looDD{\theta_{j},\ell}_{t}(X_{t}^{a_j, -\ell}) } \r)
        \Bigg|
    \Bigg] \rmd t \\
    &=  \rme^{(2+3C_2)\delta_j B_r} \int_0^1 (-\dot\alpha_t) 
   \E \Bigg[
    \sum_{\ell=1}^L 
     \Bigg| \sum_{z}\l(\rme^{h_t^{\varphi_j,\looo, \ell}(z; X_t^{a_j,-\ell})}
     - \rme^{-C_2\delta_j B_r}\r) \\
     &\hspace{5cm}
     \l( \ps{z}{\looDD{a_{j},\ell}_{t}(X_{t}^{a_j, -\ell}) } 
     - \ps{z}{\looDD{\theta_{j},\ell}_{t}(X_{t}^{a_j, -\ell}) } \r)
        \Bigg|
    \Bigg] \rmd t \\
    &\leq 
    \rme^{(2+4C_2)\delta_jB_r} (1-\rme^{-2C_2\delta_j B_r}) \\
    &\hspace{3cm}\int_0^1 (-\dot\alpha_t) 
   \E \Bigg[
    \sum_{\ell=1}^L 
     \sum_{z \in \bar\msv}\Bigg| 
     \ps{z}{\looDD{a_{j},\ell}_{t}(X_{t}^{a_j, -\ell}) } 
     - \ps{z}{\looDD{\theta_{j},\ell}_{t}(X_{t}^{a_j, -\ell}) } 
        \Bigg|
    \Bigg] \rmd t \\
    &\leq 2C_2\delta_j B_r \rme^{(2+4C_2)\delta_j B_r} V_j \eqsp.
\end{align*}
The last addend $V_{j+1}^{2.4}$ is managed by the assumption $\rme^{h_t^{\varphi_j, \looo, \ell}(y,x_t^{-\ell})} \in [\rme^{-C_2 \delta_j B_r}, \rme^{C_2 \delta_j B_r}]$ again:
\begin{align}
     V_{j+1}^{2.4} &\leq 
    \rme^{(2+2C_2)\delta_j B_r}\int_0^1
    (-\dot\alpha_t)
    \E \l[
    \sum_{\ell=1}^L \sum_{y \in \bar\msv}
     \l|
       \ps{y}{\looDD{a_{j},\ell}_{t}(X_{t}^{a_j, -\ell})} 
        -
         \ps{y}{\looDD{\theta_{j},\ell}_{t}(X_{t}^{a_j, -\ell})} 
        \r|
    \r] \rmd t \notag\\
    &= \rme^{(2+2C_2)\delta_j B_r} V_j \eqsp. \label{eq:v_j+1_2.3}
\end{align}
Putting all \eqref{eq:v_j+1_1}, \eqref{eq:v_j+1_2.1}, \eqref{eq:v_j+1_2.2} and \eqref{eq:v_j+1_2.3} together yields the recursion
\begin{align}
    V_{j+1} &\leq \rme^{(2+2C_2)\delta_j B_r}
    [1+ \delta_j B_r(16L \rme^{(2-2C_2)\delta_jB_r} + 2C_2 \rme^{2C_2 \delta_j B_r}) ]V_j \notag\\
    &\hspace{4cm}+ 
     \sqrt{2L }C_1  \rme^{2\delta_j B_r} \varepsilon_{M,j} + 2C_1 \sqrt{L} \rme^{3\delta_j B_r} \varepsilon_{C,j} \notag\\
     &\leq 
     \rme^{ \delta_j B_r(2+16L \rme^{|2-2C_2|\delta_{\max} B_r} + 4C_2 \rme^{2C_2 \delta_{\max} B_r})} V_j + 
     \sqrt{2L }C_1  \rme^{2\delta_j B_r} \varepsilon_{M,j} + 2C_1 \sqrt{L} \rme^{3\delta_j B_r} \varepsilon_{C,j} 
     \eqsp. \label{eq:recursion_tv}
\end{align}
Unrolling this recursion yields
\begin{align*}
    &V_J \leq \rme^{\sum_{j=0}^{J-1}\delta_j B_r(2+16L \rme^{|2-2C_2|\delta_{\max} B_r} + 4C_2 \rme^{2C_2 \delta_{\max} B_r})} \\
    &\hspace{3cm}\l[V_0 + \sqrt{2L }C_1  \rme^{2\delta_{\max} B_r} \sum_{j=0}^{J-1}\varepsilon_{M,j} + 2C_1 \sqrt{L} \rme^{3\delta_{\max} B_r} \sum_{j=0}^{J-1}\varepsilon_{C,j} \r] \\
    &\overset{\Cref{ass:convergence-initial_tv}}{\leq} \rme^{AB_r(2+16L \rme^{|2-2C_2|\delta_{\max} B_r} + 4C_2 \rme^{2C_2 \delta_{\max} B_r})} \l[\varepsilon_0 + \sqrt{2L }C_1  \rme^{2\delta_{\max} B_r} \varepsilon_{M} + 2C_1 \sqrt{L} \rme^{3\delta_{\max} B_r} \varepsilon_{C} \r] \eqsp,
\end{align*}
where we used $\sum_{j=0}^{J-1} \delta_j =A$ and
\begin{align*}
    \varepsilon_{M} = \sum_{j=0}^{J-1} \varepsilon_{M,j} \eqsp, \qquad 
     \varepsilon_{C} = \sum_{j=0}^{J-1} \varepsilon_{C,j} \eqsp.
\end{align*}
As a result, 
\begin{align*}
    &\| p_0^{a_J} - p_0^{\theta_J} \|_{\tv} \\
    &\leq \rme^{AB_r(2+16L \rme^{|2-2C_2|\delta_{\max} B_r} + 4C_2 \rme^{2C_2 \delta_{\max} B_r})} \l[\varepsilon_0 + \sqrt{2L }C_1  \rme^{2\delta_{\max} B_r} \varepsilon_{M} + 2C_1 \sqrt{L} \rme^{3\delta_{\max} B_r} \varepsilon_{C} \r] \eqsp,
\end{align*}
 which converges to $0$ as $\varepsilon_0, \varepsilon_M, \varepsilon_C \to 0$. The proof then concludes.

\end{proof}
\subsection{Proof of Theorem~\ref{theo:tilt-path-convergence}}\label{app:convergence_proofs}

\begin{proofstatement}
\restatedstatement{theo:tilt-path-convergence}
    Assume \Cref{ass:convergence-reward,ass:convergence-initial,ass:convergence-critic,ass:convergence-model} and suppose there exist constants $C_1, C_2, C_3, C_4, \in (0,\infty)$ such that 
\begin{align*}
 p_0^{a_j} (x_0) &\leq C_1 p_0^{\theta_j}(x_0) \\
     C_2 {\rme^{h_t^{\varphi_j, \ell} (y;x_t)} }&\leq 
    {\rme^{h_t^{\theta_j, \ell}(y;x_t)}}\leq C_3 {\rme^{h_t^{\varphi_j, \ell} (y;x_t)} } \eqsp,
     \\
    {\P(X_0^{\theta_j, \ell} = y | X_t^{\theta_j} = x_t) }
   & \leq C_4 {{\ps{y}{\denoiserD^{\theta_{j}, \ell}_t(x_t)}}  }
\end{align*}
for every $j$, $t, x_0, x_t, y$. Then the denoising error satisfies the recursion
\begin{align*}
     E_{j+1} 
    &\leq 
    \rme^{4\delta_j B_r} E_j
    +  
    \sqrt{2}C_3' \rme^{6\delta_j B_r}(8 \, \delta_j B_r L + \sqrt{L}/C_2) \sqrt{E_j} + c_j \varepsilon_{C,j}
    + d_j \varepsilon_{M,j}
   \eqsp,
\end{align*}
where $C_3' = 1/\min\{1, 1/C_3\}$ and
$c_j := C_1 \bigl[\rme^{3\delta_j B_r}(\sqrt{L}+1)
    + C_3'\rme^{5\delta_j B_r}\sqrt{L}\bigr]$.
The model-error coefficient is
$d_j :=C_1C_3C_4/C_2 \rme^{4\delta_j B_r} (1+ \sqrt{L |\bar\msv|}) $.
Consequently, for any fixed $J \in \N^*$, define 
\begin{align*}
    \varepsilon = \max \l\{ 
        \varepsilon_0 \, , \, 
        \max_{j} \varepsilon_{C,j} \, , \, 
        \max_j \varepsilon_{M,j}
    \r\}  \eqsp,
\end{align*}
and assume $\varepsilon \in [0,1]$. Then
there exists a finite constant $\widetilde{C}_J$ depending on $C_1, C_2, C_3, C_4, |\msv|, L, B_r, \{\delta_j\}_{j=0}^{J-1}$ such that
the generated error satisfies
\begin{align*}
    \KL 
    \l( 
    p^{a_J}_0 \middle\|
    p^{\theta_J}_0
    \r) 
    \leq 
    \widetilde{C}_J 
    \varepsilon^{2^{-J}} \eqsp.
\end{align*}
In particular, $\KL(p_0^{a_J}\| p_0^{\theta_J}) \to 0$ as $\varepsilon \to 0$.
\end{proofstatement}

\backtostatement{theo:tilt-path-convergence}
\begin{proof}[Proof of \Cref{theo:tilt-path-convergence}]

For any phase $j \in \{0,1,\ldots, J\}$, the data processing inequality and Girsanov's theorem \cite[Theorem G.0.1]{conforti2025nonasymptoticconvergencediscretediffusion} give
\begin{align}
    \KL 
    \l(                     p_{0}^{a_j}  \,       \middle\| \,
        p_0^{\theta_j}
    \r) 
    &= 
    \KL
    \l(
         \mathrm{Law}(\baX_{1}^{a_j})   \,      \middle\| \,
        \mathrm{Law}(\baX_{1}^{\theta_j})
    \r)
    \leq \KL 
    \l(
        \baP_{[0,1]}^{a_j} \,
        \middle\| \,
        \baP_{[0,1]}^{\theta_j}
    \r) \notag\\
    &= \KL 
    \l(\bap_0^{a_j} \, \middle\| \, 
    \bap_0^{\theta_j} \r)
    + 
    \int_0^{1}
    \E \, 
    \big[ 
        \sum_{y \neq \baX^{a_j}_t} \Psi (\bar Q^{a_j}_t (y | \baX_t^{a_j}), \bar Q_t^{\theta_j} (y |\baX_t^{a_j} )) 
    \big] \rmd t \eqsp, \label{eq:kl}
\end{align}
where $\Psi(u,v) = u\log(u/v)-u+v$.
Here $(\baX_t)_{t\in [0,1]}$, $\baP_{[0,1]}$, $(\bar Q_t)_{t\in [0,1]}$ denote the time-reversed process, its law and its generator, respectively.
We define by $X^{\theta_j}_{[0,1]}$ the forward corruption initialized from $p_0^{\theta_j}$ whereas $\bar X^{\theta_j}_{[0,1]}$ describes the learned reversed process driven by $\denoiserD^{\theta_j,\ell}$.
The initial error $\KL (\bap_0^{a_j} \, \| \, 
    \bap_0^{\theta_j})$ vanishes as $\bap_0^{a_j} = \bap_0^{\theta_j} = \bfpi^{\otimes L}$. It remains to control the propagation error to finish the proof. To this end, denote
\begin{align*}
    E_j &= 
    \int_0^{1}
     \E \l[ 
        \sum_{y \neq \baX^{a_j}_t}  \bar Q^{a_j}_t (y| \baX_t^{a_j} ) 
        \l|
           \log 
           \l(
           \frac{\bar Q^{a_j}_t (y|\baX_t^{a_j} )}
           {\bar Q_t^{\theta_j} (y|\baX_t^{a_j}))}
           \r)
        \r|
    \r] \rmd t \eqsp,
\end{align*}
The definition of the masking process and the relation
\begin{align*}
    \bar Q_t^a (x_t^{\ell \to y} |x_t)
    = 
    \eta_{1-t}\, \ps{y}{\denoiserD^{a,\ell}_{1-t}(x_t)} \eqsp, \qquad 
    \bar Q_t^\theta (x_t^{\ell \to y}|x_t)
    = 
    \eta_{1-t}\, \ps{y}{\denoiserD^{\theta,\ell}_{1-t}(x_t)} 
\end{align*}
for masked position $\ell \in \mathcal M(x_t)$ of $x_t$ give
\begin{align*}
    E_{j} 
    &= \int_0^{1}
     \E \l[ \sum_{\ell \in \mathcal M(\baX_{t}^{a_{j}})}
        \sum_{y \in \bar\msv}  \bar Q^{a_{j}}_t 
        \l|
           \log 
           \l(
           \frac{\bar Q^{a_{j}}_t }
           {\bar Q_t^{\theta_{j}} }
           \r)
        \r| ((\baX_t^{a_{j}})^{\ell \to y}
        | \baX_t^{a_{j}} ) 
    \r] \rmd t \\
    &= 
     \int_0^{1} \eta_{1-t}
     \E \l[ \sum_{\ell \in \mathcal M(X_{1-t}^{a_{j}})}
        \sum_{y \in \bar\msv}  \ps{y}{\denoiserD_{1-t}^{a_{j}, \ell}(X_{1-t}^{a_{j}})}
        \l|
           \log \l(\frac{\ps{y}{\denoiserD_{1-t}^{a_{j}, \ell}(X_{1-t}^{a_{j}})}}
           {\ps{y}{\denoiserD_{1-t}^{\theta_{j}, \ell}(X_{1-t}^{a_{j}})}}
           \r)
        \r| 
    \r] \rmd t  \\
    &= 
    \int_0^{1} \eta_{1-t}
     \E \l[ \sum_{\ell \in \mathcal M(X_{1-t}^{a_{j}})}
        \l|
           \log \l(\frac{\ps{X_0^{a_{j}, \ell}}{\denoiserD_{1-t}^{a_{j}, \ell}(X_{1-t}^{a_{j}})}}
           {\ps{X_0^{a_{j}, \ell}}{\denoiserD_{1-t}^{\theta_{j}, \ell}(X_{1-t}^{a_{j}})}}
           \r)
        \r| 
    \r] \rmd t 
    \eqsp,
\end{align*}
where
\(
\eta_t := -{\dot{\alpha}_t}/{(1-\alpha_t)} \eqsp.
\)
On the other hand,
plugging the relation between the backward generator and the denoiser into $\KL(\bar\P^{a_j}_{[0,1]} \| \bar\P^{\theta_j}_{[0,1]}) $ gives
\begin{align*}
     &\KL 
    \l(                     p_{0}^{a_j}  \,       \middle\| \,
        p_0^{\theta_j}
    \r) \leq \KL(\bar\P^{a_j}_{[0,1]} \| \bar\P^{\theta_j}_{[0,1]}) \\
    &\overset{\eqref{eq:kl}}{=} 
     \int_0^{1} \eta_{1-t}
    \E \, 
    \Big[ 
        \sum_{\ell \in \mathcal{M}  (X_{1-t}^{a_j})}
        \sum_{y \in \bar \msv}
        \Psi 
        \l(
            \ps{y}{\denoiserD_{1-t}^{a_{j}, \ell}(X_{1-t}^{a_{j}})}
            \, , \, 
            \ps{y}{\denoiserD_{1-t}^{\theta_{j}, \ell}(X_{1-t}^{a_{j}})}
        \r)
    \Big] \rmd t \leq E_j \eqsp,
\end{align*}
since 
\begin{align*}
    \sum_{y \in \bar \msv} 
    \ps{y}{\denoiserD_{1-t}^{a_{j}, \ell}(X_{1-t}^{a_{j}})}
    = 1
    = 
    \sum_{y \in \bar \msv} \ps{y}{\denoiserD_{1-t}^{\theta_{j}, \ell}(X_{1-t}^{a_{j}})} \eqsp.
\end{align*}
Suppose that there exists $C_1 \in (0,\infty)$ such that
\begin{align}
     p_0^{a_j} (x_0) &\leq C_1 p_0^{\theta_j}(x_0)  \quad \text{for all $j,x_0$} \eqsp.\label{cond:j_1}
\end{align}
Recall that $p^{a}$ satisfies the tilt-update 
\begin{align*}
    p_t^{a_{j+1}}(x) &=
    \frac{\rme^{H_t^{a_j}(x)} p_t^{a_j}(x)}{\displaystyle \sum_{y \in \msx} \rme^{H_t^{a_j}(y)} p_t^{a_j}(y)} \overset{(\Cref{ass:convergence-reward})}{\leq}
    \rme^{2\delta_j B_r} p_t^{a_j}(x) \eqsp, \qquad x \in \msx.
\end{align*}
where $H$ is defined in \eqref{eq:tilted-time-marginal} and $\delta_j = a_{j+1} - a_j$. This relation allows us to write $E_{j+1}$ in terms of the previous tilt $a_j$:
\begin{align*}
    E_{j+1}
    &\leq 
    \rme^{2\delta_j B_r} 
    \int_0^{1} \eta_{1-t}
     \E \l[ \sum_{\ell \in \mathcal M(X_{1-t}^{a_{j}})}
        \sum_{y \in \bar\msv}  \ps{y}{\denoiserD_{1-t}^{a_{j+1}, \ell}(X_{1-t}^{a_{j}})}
        \l|
           \log 
           \l(\frac{\ps{y}{\denoiserD_{1-t}^{a_{j+1}, \ell}(X_{1-t}^{a_{j}})}}
           {\ps{y}{\denoiserD_{1-t}^{\theta_{j+1}, \ell}(X_{1-t}^{a_{j}})}} 
           \r)
        \r| 
    \r] \rmd t \\
    &= 
    \rme^{2\delta_j B_r} 
    \int_{0}^1 \eta_{t}
     \E \l[ \sum_{\ell \in \mathcal M(X_{t}^{a_{j}})}
        \sum_{y \in \bar\msv}  \ps{y}{\denoiserD_{t}^{a_{j+1}, \ell}(X_{t}^{a_{j}})}
        \l|
           \log 
           \l(\frac{\ps{y}{\denoiserD_{t}^{a_{j+1}, \ell}(X_{t}^{a_{j}})}}
           {\ps{y}{\denoiserD_{t}^{\theta_{j+1}, \ell}(X_{t}^{a_{j}})}} 
           \r)
        \r| 
    \r] \rmd t \eqsp,
\end{align*}
where the last line follows from the change of variables.
Substitute the token-wise tilt update in \eqref{eq:token-tilt}
\begin{align*}
    \ps{y}{\denoiserD^{a_{j+1}, \ell}_t(x_t)} &=  \ps{y}{\denoiserD^{a_{j}, \ell}_t(x_t)}  \rme^{h_t^{a_j,\ell} (y; x_t)}/Z_t^{a_j, \ell}(x_t) \eqsp, \\ Z_t^{a_j, \ell}(x_t) 
        &=
       \sum_{z\in \bar\msv} \ps{z}{\denoiserD^{a_{j}, \ell}_t(x_t)} \rme^{h_t^{a_j,\ell} (z; x_t)} \eqsp,
\end{align*}
and decompose
\begin{align*}
    &\l| \log 
           \l(\frac{
           \ps{y}{\denoiserD^{a_{j+1}, \ell}_t(x_t)} }
           {\ps{y}{\denoiserD^{\theta_{j+1}, \ell}_t(x_t)}} \r)
        \r| = 
    \Bigg|
        \log 
        \l( 
            \frac{\ps{y}{\denoiserD^{a_{j}, \ell}_t(x_t)}}{\ps{y}{\denoiserD^{\theta_{j}, \ell}_t(x_t)} } 
             \r)
            +
            \log 
            \l( 
                \frac{\rme^{h_t^{\theta_j,\ell} (y; x_t)}}{\rme^{h_t^{\varphi_j,\ell} (y; x_t)}}
            \r) \\
            &  \qquad 
            +
            \log 
            \l(
                \frac{\ps{y}{\widetilde{\denoiserD}^{a_{j+1}, \ell}_t(x_t)}}{\ps{y}{\denoiserD^{\theta_{j+1}, \ell}_t(x_t)}}
            \r)
            +
            \log 
            \l( \frac{\rme^{h_t^{a_j,\ell} (y; x_t)}}{\rme^{h_t^{\theta_j,\ell} (y; x_t)}}
            \r)
            + 
            \log 
            \l( 
            \frac{Z_t^{\theta_j, \varphi_j, \ell}(x_t)}{Z_t^{a_j, \ell}(x_t)}
            \r)
    \Bigg|      \eqsp,
\end{align*}
where ${\widetilde{\denoiserD}^{a_{j+1}, \ell}_t(x_t)}$ denotes the intermediate denoiser update after learning $h^{\varphi_j,\ell_t}$:
\begin{align*}
   \ps{y}{\widetilde\denoiserD^{a_{j+1}, \ell}_t(x_t)} &= \ps{y}{\denoiserD^{\theta_{j}, \ell}_t(x_t)} \rme^{h_t^{\varphi_j,\ell} }(y; x_t)/Z_t^{\theta_j, \varphi_j, \ell}(x_t) \eqsp, \\
    Z_t^{\theta_j, \varphi_j, \ell}(x_t)
    &=
    \sum_{z\in \bar\msv}
    \ps{z}{\denoiserD^{\theta_{j}, \ell}_t(x_t)} \rme^{h_t^{\varphi_j,\ell}} (z; x_t) \eqsp.
\end{align*}
By definition and \Cref{ass:convergence-reward},
\begin{align*}
    \rme^{-\delta_j B_r} \leq \rme^{h_t^{a_j,\ell}(y;x_t)} = \E 
    \l[ 
        \rme^{\delta_j r(X_0^{a_j})} \middle| 
        X_0^{a_j, \ell} =y \, , \, X_t^{a_j}= x_t 
    \r] \leq \rme^{\delta_j B_r} \eqsp.
\end{align*}
Similarly, $Z_t^{a_j, \ell} \in [\rme^{-\delta_j B_r}, \rme^{\delta_j B_r}]$. 
Combining the above estimates and applying the triangle inequality to \(E_{j+1}\), we obtain
\begin{align*}
    E_{j+1} \leq \widetilde E_1 + \widetilde E_2
    + 
    \widetilde E_3 
    + \widetilde E_4 
    +
    \widetilde E_5
    \eqsp,
\end{align*}
with 
\begingroup
\small
\begin{align}
    \widetilde E_1 
    &= 
    \rme^{4\delta_j B_r} \int_0^1 \eta_t 
     \E \l[ \sum_{\ell \in \mathcal M(X_{t}^{a_{j}})}
        \sum_{y \in \bar\msv}  \ps{y}{\denoiserD^{a_{j}, \ell}_t(X^{a_j}_t)} 
        \l|
           \log 
          \l( \frac{\ps{y}{\denoiserD^{a_{j}, \ell}_t(X^{a_j}_t)}}
           {\ps{y}{\denoiserD^{\theta_{j}, \ell}_t(X_t^{a_j})}}
           \r)
        \r| 
    \r] \rmd t \eqsp, \notag\\
    \widetilde E_2
    &= \rme^{3\delta_j B_r} \int_0^1 \eta_t 
     \E \l[ \sum_{\ell \in \mathcal M(X_{t}^{a_{j}})}
        \sum_{y \in \bar\msv}  
        \ps{y}{\denoiserD^{a_{j}, \ell}_t(X^{a_j}_t)}
        \rme^{h_t^{a_j, \ell}(y;X_t^{a_j})}
        \l|
           \log 
            \l( 
                \frac{\rme^{h_t^{\theta_j,\ell} (y; X^{a_j}_t)}}{\rme^{h_t^{\varphi_j,\ell} (y; X^{a_j}_t)}}
            \r)
        \r|
    \r] \rmd t \eqsp, \notag\\
    \widetilde E_3 
    &= 
     \rme^{3\delta_j B_r} \int_0^1 \eta_t 
     \E \l[ \sum_{\ell \in \mathcal M(X_{t}^{a_{j}})}
        \sum_{y \in \bar\msv} 
        \rme^{h_t^{a_j, \ell}(y;X_t^{a_j})}
       \ps{y}{\denoiserD^{a_{j}, \ell}_t(X^{a_j}_t)} 
        \l|
           \log 
          \l( \frac{\ps{y}{\widetilde\denoiserD^{a_{j+1}, \ell}_t(X^{a_j}_t)}}
           {\ps{y}{\denoiserD^{\theta_{j+1}, \ell}_t(X^{a_j}_t)}}
           \r)
        \r| 
    \r] \rmd t \eqsp, \notag\\
    \widetilde E_4 
    &=
    \rme^{3\delta_j B_r} \int_0^1 \eta_t 
     \E 
     \Bigg[ \sum_{\ell \in \mathcal M(X_{t}^{a_{j}})}
        \sum_{y \in \bar\msv}  
        \ps{y}{\denoiserD^{a_{j}, \ell}_t(X^{a_j}_t)}
        \rme^{h_t^{a_j, \ell}(y;X_t^{a_j})} 
        \l|
           \log 
            \l( 
                \frac{\rme^{h_t^{a_j,\ell} (y; X^{a_j}_t)}}{\rme^{h_t^{\theta_j,\ell} (y; X^{a_j}_t)}}
            \r)
        \r|
    \Bigg] \rmd t \eqsp,\notag  \\
    \widetilde E_5 &= 
     \rme^{3\delta_j B_r} \int_0^1 \eta_t 
     \E 
     \Bigg[ \sum_{\ell \in \mathcal M(X_{t}^{a_{j}})}
        \sum_{y \in \bar\msv}  
        \ps{y}{\denoiserD^{a_{j}, \ell}_t(X^{a_j}_t)}
        \rme^{h_t^{a_j, \ell}(y;X_t^{a_j})} 
        \l|
           \log 
            \l( \frac{Z_t^{\theta_j, \varphi_j,\ell}(X_t^{a_j})}{Z_t^{a_j,\ell}(X_t^{a_j})}
            \r)
        \r|
    \Bigg] \rmd t
    \eqsp. \notag
\end{align}
\endgroup
By definition,
\begin{align}
    \widetilde E_1 = \rme^{4\delta_j B_r} E_j \eqsp. \label{eq:tilde_e1}
\end{align}
We rewrite $\widetilde E_2$ using the definition of $h^{a_j}_t$ and tower property:
\begin{align*}
    \widetilde E_2 
    &= 
    \rme^{3\delta_j B_r} \int_0^1 \eta_t 
     \E \l[ \sum_{\ell \in \mathcal M(X_{t}^{a_{j}})}
        \rme^{\delta_j r(X_0^{a_j})}
        \l|
           \log 
            \l( 
                \frac{\rme^{h_t^{\theta_j,\ell} (X_0^{a_j, \ell}; X^{a_j}_t)}}{\rme^{h_t^{\varphi_j,\ell} (X_0^{a_j, \ell}; X^{a_j}_t)}}
            \r)
        \r|
    \r] \rmd t \eqsp.
\end{align*}
\eqref{cond:j_1} implies
\begin{align}\label{cond:pa_ptheta}
    p_{0,t}^{a_j}(x_0, x_t)
    \leq 
    C_1 p_{0,t}^{\theta_j}(x_0, x_t) \quad \text{for all $x_0, x_t, t$}
\end{align}
since $X^{a_j}_{[0,1]}$ and $X^{\theta_j}_{[0,1]}$ have the same forward kernel. 
That allows us to change the measure from \(\mathbb P^{a_j}\) to \(\mathbb P^{\theta_j}\) as follows:
\begin{align*}
    \widetilde E_2 
    &\leq 
    C_1 \rme^{3 \delta_j B_r} 
    \int_0^1 \eta_t 
     \E \l[ \sum_{\ell \in \mathcal M(X_{t}^{\theta_{j}})}
        \rme^{\delta_j r(X_0^{\theta_j})}
        \l|
           \log 
            \l( 
                \frac{\rme^{h_t^{\theta_j,\ell} (X_0^{\theta_j, \ell}; X^{\theta_j}_t)}}{\rme^{h_t^{\varphi_j,\ell} (X_0^{\theta_j, \ell}; X^{\theta_j}_t)}}
            \r)
        \r|
    \r] \rmd t \eqsp.
\end{align*}
Leveraging the tower property gives
\begin{align*}
    \widetilde E_2 
    &\leq
     C_1  \rme^{3 \delta_j B_r} 
    \int_0^1 
    \eta_t
     \E \l[ \sum_{\ell \in \mathcal M(X_{t}^{\theta_{j}})}
       \rme^{h_t^{\theta_j,\ell} (X_0^{\theta_j, \ell}; X^{\theta_j}_t)}
        \l|
           \log 
            \l( 
                \frac{\rme^{h_t^{\theta_j,\ell} (X_0^{\theta_j, \ell}; X^{\theta_j}_t)}}{\rme^{h_t^{\varphi_j,\ell} (X_0^{\theta_j, \ell}; X^{\theta_j}_t)}}
            \r)
        \r|
    \r] \rmd t \\
    &\leq
     C_1  \rme^{3 \delta_j B_r} \int_0^1 \eta_t
    \E 
    \l[ 
        \sum_{\ell \in \mathcal M(X_{t}^{\theta_{j}})} \Psi
        \l(
          \rme^{h_t^{\theta_j,\ell} (X_0^{\theta_j, \ell}; X^{\theta_j}_t)} \, , 
          \, 
          \rme^{h_t^{\varphi_j,\ell} (X_0^{\theta_j, \ell}; X^{\theta_j}_t)}
        \r)
    \r] \rmd t \\
    &\qquad + 
    C_1  \rme^{3 \delta_j B_r} \int_0^1 \eta_t
    \E 
    \l[ 
        \sum_{\ell \in \mathcal M(X_{t}^{\theta_{j}})} 
        \l|
          \rme^{h_t^{\theta_j,\ell} (X_0^{\theta_j, \ell}; X^{\theta_j}_t)} 
          -\rme^{h_t^{\varphi_j,\ell} (X_0^{\theta_j, \ell}; X^{\theta_j}_t)}
        \r|
    \r] \rmd t \eqsp.
\end{align*}
The first term corresponds to the entropy-based critic loss, while the second can be related to the quadratic critic loss by applying Cauchy-Schwarz inequality:
\begin{align*}
   & \int_0^1 \eta_t
    \E 
    \l[ 
        \sum_{\ell=1}^L 
        \1_{\{X_t^{\theta_j, \ell}= \mask \}}
        \l|
          \rme^{h_t^{\theta_j,\ell} (X_0^{\theta_j, \ell}; X^{\theta_j}_t)} 
          -\rme^{h_t^{\varphi_j,\ell} (X_0^{\theta_j, \ell}; X^{\theta_j}_t)}
        \r|
    \r] \rmd t \\
    &\leq 
    \int_0^1 \eta_t
    \E 
    \l[ 
        \sqrt{ 
        \sum_{\ell=1}^L \1_{\{X_t^{\theta_j, \ell}= \mask \}} }
        \sqrt{\sum_{\ell =1}^L 
        \1_{\{X_t^{\theta_j, \ell}= \mask \}} 
        \l(
          \rme^{h_t^{\theta_j,\ell} (X_0^{\theta_j, \ell}; X^{\theta_j}_t)} 
          -\rme^{h_t^{\varphi_j,\ell} (X_0^{\theta_j, \ell}; X^{\theta_j}_t)}
        \r)^2 
        }
    \r] \rmd t \\
    &\leq 
     \int_0^1 \eta_t
        \sqrt{  \E 
        \l[\sum_{\ell=1}^L \1_{\{X_t^{\theta_j, \ell}= \mask \}}  \r]
        \E 
    \l[\sum_{\ell \in \mathcal M(X_{t}^{\theta_{j}})} 
        \l(
          \rme^{h_t^{\theta_j,\ell} (X_0^{\theta_j, \ell}; X^{\theta_j}_t)} 
          -\rme^{h_t^{\varphi_j,\ell} (X_0^{\theta_j, \ell}; X^{\theta_j}_t)}
        \r)^2 
        \r] }
     \rmd t \\
     &\leq 
     \sqrt{\int_0^1 L \eta_t (1-\alpha_t) \rmd t}
     \sqrt{\int_0^1 \eta_t 
     \E 
    \l[\sum_{\ell \in \mathcal M(X_{t}^{\theta_{j}})} 
        \l(
          \rme^{h_t^{\theta_j,\ell} (X_0^{\theta_j, \ell}; X^{\theta_j}_t)} 
          -\rme^{h_t^{\varphi_j,\ell} (X_0^{\theta_j, \ell}; X^{\theta_j}_t)}
        \r)^2 
        \r] \rmd t
     } \\
     &\overset{\Cref{ass:convergence-critic}}{\leq} \sqrt{L} \varepsilon_{C,j}\eqsp.
\end{align*}
Here the second and third inequalities follow from the fact that
\begin{align*}
     \E 
        \l[\sum_{\ell=1}^L \1_{\{X_t^{\theta_j, \ell}= \mask \}}  \r] 
        &= 
        L \P ( X_t^{\theta_j, \ell}= \mask ) 
        =
        L (1-\alpha_t)\eqsp,
\end{align*}
and 
\begin{align*}
    \int_0^1 \eta_t(1-\alpha_t) \rmd t = \int_0^1 (-\dot{\alpha_t}) \rmd t = \alpha_0 - \alpha_1 = 1 \eqsp.
\end{align*}
Therefore, \Cref{ass:convergence-critic} implies the upper bound on $\widetilde E_2$:
\begin{align}\label{eq:tilde_e2}
    \widetilde E_2 \leq 
     C_1  \rme^{3 \delta_j B_r}  (\sqrt{L}+1) \varepsilon_{C,j}
   \eqsp.
\end{align}
Changing the measure from $\P^{a_j}$ to $\P^{\theta_j}$ analogously for $\widetilde E_3$, we obtain
\begin{align*}
    \widetilde E_3
    &\leq
    C_1 \rme^{3\delta_j B_r}
    \int_{0}^1 \eta_t
    \E 
    \l[
        \sum_{\ell \in \mathcal M(X_{t}^{\theta_{j}})}  \rme^{h^{\theta_j, \ell}_t (X_0^{\theta_j, \ell}; X_t^{\theta_j})} 
        \l|
            \log
            \l(\frac{\ps{X_0^{\theta_j, \ell}}{\widetilde\denoiserD^{a_{j+1}, \ell}_t(X^{\theta_j}_t)}
                }{\ps{X_0^{\theta_j, \ell}}{\denoiserD^{\theta_{j+1}, \ell}_t(X^{\theta_j}_t)}
                }
            \r)
        \r|
    \r] \rmd t \eqsp.
\end{align*}
If there exist $C_2, C_3, C_4 \in (0,\infty)$ such that
\begin{align}
    C_2 \rme^{h_t^{\varphi_j, \ell} (y;x_t)}  \leq 
    \rme^{h_t^{\theta_j, \ell}(y;x_t)} \leq C_3 \rme^{h_t^{\varphi_j, \ell} (y;x_t)}  \label{eq:theta_varphi}
\end{align}
and 
\begin{align}\label{ass:link_real_learned_denoiser}
  {\P(X_0^{\theta_j, \ell} = y | X_t^{\theta_j} = x_t) }
    \leq C_4 {{\ps{y}{\denoiserD^{\theta_{j}, \ell}_t(x_t)}}  }
\end{align}
for every phase $j$, $y \in \bar\msv$, $x_t \in \msx$, $t \in [0,1]$ and $\ell \in [L]$, $\widetilde E_3$
satisfies
\begin{align*}
   \widetilde E_3 
    &\leq 
    C_1 C_3 C_4\rme^{3\delta_j B_r}
    \int_{0}^1 \eta_t
    \E 
    \Bigg[
       \sum_{\ell \in \mathcal M(X_{t}^{\theta_{j}})}  
        \sum_{y \in \bar\msv}
        \rme^{h^{\varphi_j, \ell}_t 
        (y; X_t^{\theta_j})} 
        \ps{y}{\denoiserD^{\theta_{j}, \ell}_t(X^{\theta_j}_t)} \\
        & \hspace{7cm} 
        \l|
            \log
            \l(\frac{\ps{y}{\widetilde\denoiserD^{a_{j+1}, \ell}_t(X^{\theta_j}_t)}
                }{\ps{y}{\denoiserD^{\theta_{j+1}, \ell}_t(X^{\theta_j}_t)}
                }
            \r)
        \r|
    \Bigg] \rmd t \\
    &=
    C_1 C_3 C_4\rme^{3\delta_j B_r}
    \int_{0}^1 \eta_t
    \E 
    \Bigg[
        \sum_{\ell \in \mathcal M(X_{t}^{\theta_{j}})}  
        \sum_{y \in \bar\msv} 
        Z_t^{\theta_j, \varphi_j, \ell} (X_t^{\theta_j})
       \ps{y}{\widetilde\denoiserD^{a_{j+1}, \ell}_t(X^{\theta_j}_t)} \\
        &\hspace{7cm}
        \l|
            \log
            \l(\frac{\ps{y}{\widetilde\denoiserD^{a_{j+1}, \ell}_t(X^{\theta_j}_t)}
                }{\ps{y}{\denoiserD^{\theta_{j+1}, \ell}_t(X^{\theta_j}_t)}
                }
            \r)
        \r|
    \Bigg] \rmd t \eqsp.
\end{align*}
The normalization constant $Z_t^{\theta_j, \varphi_j, \ell}$ obeys
\begin{align*}
    Z_t^{\theta_j, \varphi_j, \ell}
    (x_t)
    &=
    \sum_{z \in \bar\msv}
    \rme^{h^{\varphi_j, \ell}_t 
        (z; x_t)} 
        \ps{z}{\denoiserD_t^{\theta_j, \ell}(x_t)} \\
        &\overset{\eqref{eq:theta_varphi}}{\leq} 
         \sum_{z \in \bar\msv}
    \rme^{h^{\theta_j, \ell}_t 
        (z; x_t)} 
        \ps{z}{\denoiserD_t^{\theta_j, \ell}(x_t)} /C_2
        \leq 
        \rme^{\delta_j B_r}/C_2 \eqsp,
\end{align*}
where the last inequality follows from \Cref{ass:convergence-reward}. Consequently,
\begingroup
\thinmuskip=1.5mu
\medmuskip=2mu
\thickmuskip=2.5mu
\begin{align*}
    \widetilde E_3
    &\leq 
    \frac{C_1 C_3 C_4}{C_2}   \rme^{4\delta_j B_r}
    \int_{0}^1 \eta_t
    \E 
    \l[
        \sum_{\ell \in \mathcal M(X_{t}^{\theta_{j}})}  
        \sum_{y \in \bar\msv} 
       \ps{y}{\widetilde\denoiserD^{a_{j+1}, \ell}_t(X^{\theta_j}_t)} 
        \l|
            \log
            \l(\frac{\ps{y}{\widetilde\denoiserD^{a_{j+1}, \ell}_t(X^{\theta_j}_t)}
                }{\ps{y}{\denoiserD^{\theta_{j+1}, \ell}_t(X^{\theta_j}_t)}
                }
            \r)
        \r|
    \r] \rmd t \eqsp.
\end{align*}
\endgroup
Note that $\Psi(u,v) = u \log(u/v) -u+v \geq u(1-v/u)-u+v =0$ for any $u,v >0$. Therefore the triangle inequality yields $|u\log (u/v)| \leq \Psi(u,v) + |u-v|$, hence
\begin{align*}
   & \int_{0}^1 \eta_t
    \E 
    \l[
        \sum_{\ell \in \mathcal M(X_{t}^{\theta_{j}})} 
        \sum_{y \in \bar\msv} 
       \ps{y}{\widetilde\denoiserD^{a_{j+1}, \ell}_t(X^{\theta_j}_t)}
        \l|
            \log
            \l(\frac{\ps{y}{\widetilde\denoiserD^{a_{j+1}, \ell}_t(X^{\theta_j}_t)}
                }{\ps{y}{\denoiserD^{\theta_{j+1}, \ell}_t(X^{\theta_j}_t)}
                }
            \r)
        \r|
    \r] \rmd t  \\
    &\leq 
    \int_{0}^1 \eta_t
    \E 
    \l[
        \sum_{\ell \in \mathcal M(X_{t}^{\theta_{j}})} 
        \sum_{y \in \bar\msv} 
        \Psi\l(
        \ps{y}{\widetilde\denoiserD^{a_{j+1}, \ell}_t(X^{\theta_j}_t)}
        \, , \,
        \ps{y}{\denoiserD^{\theta_{j+1}, \ell}_t(X^{\theta_j}_t)}
        \r)
    \r] \rmd t \\
   & \qquad +
    \int_{0}^1 \eta_t
    \E 
    \l[
        \sum_{\ell \in \mathcal M(X_{t}^{\theta_{j}})}  
        \sum_{y \in \bar\msv} 
        \l|
        \ps{y}{\widetilde\denoiserD^{a_{j+1}, \ell}_t(X^{\theta_j}_t)}
        -
        \ps{y}{\denoiserD^{\theta_{j+1}, \ell}_t(X^{\theta_j}_t)}
        \r|
    \r] \rmd t \eqsp.
\end{align*}
The $\KL$ model loss controls the first term 
\begin{align*}
   & \int_{0}^1 \eta_t
    \E 
    \l[
        \sum_{\ell \in \mathcal M(X_{t}^{\theta_{j}})} 
        \sum_{y \in \bar\msv} 
        \Psi\l(
        \ps{y}{\widetilde\denoiserD^{a_{j+1}, \ell}_t(X^{\theta_j}_t)}
        \, , \,
        \ps{y}{\denoiserD^{\theta_{j+1}, \ell}_t(X^{\theta_j}_t)}
        \r)
    \r] \rmd t \\
    &= 
    \int_{0}^1 \eta_t
    \E 
    \l[
        \sum_{\ell \in \mathcal M(X_{t}^{\theta_{j}})}  
        \KL 
        \l(
        \widetilde\denoiserD_t^{a_{j+1}, \ell}(X_t^{\theta_j})
        \, \middle\| \, 
        \denoiserD_t^{\theta_{j+1},\ell}(X_t^{\theta_j})
        \r)
    \r] \rmd t 
    \overset{\Cref{ass:convergence-model}}{\leq } 
     \varepsilon_{M,j} 
    \eqsp,
\end{align*}
since the last two terms cancel out thanks to
\[\sum_{y \in \bar\msv} \ps{y}{\widetilde\denoiserD_t^{a_{j+1}, \ell}(X_t^{\theta_j})}
=1 
= 
\sum_{y \in \bar\msv}  \ps{y}{\denoiserD_t^{\theta_{j+1},\ell}(X_t^{\theta_j})}
\eqsp.
\]
The second term is addressed by the Cauchy-Schwarz inequality and \Cref{ass:convergence-model} similarly as before:
\begin{align*}
    &  \int_{0}^1 \eta_t
    \E 
    \l[
        \sum_{\ell \in \mathcal M(X_{t}^{\theta_{j}})}  
        \sum_{y \in \bar\msv} 
        \l|
        \ps{y}{\widetilde\denoiserD^{a_{j+1}, \ell}_t(X^{\theta_j}_t)}
        -
        \ps{y}{\denoiserD^{\theta_{j+1}, \ell}_t(X^{\theta_j}_t)}
        \r|
    \r] \rmd t  \\
    &\leq 
    \sqrt{L |\bar\msv|} \sqrt{
    \int_{0}^1 \eta_t
    \E 
    \l[
        \sum_{\ell \in \mathcal M(X_{t}^{\theta_{j}})} 
        \sum_{y \in \bar\msv} 
        \l(
        \ps{y}{\widetilde\denoiserD^{a_{j+1}, \ell}_t(X^{\theta_j}_t)}
        -
        \ps{y}{\denoiserD^{\theta_{j+1}, \ell}_t(X^{\theta_j}_t)}
        \r)^2
    \r] \rmd t
    } \\
    &\leq \sqrt{L |\bar\msv|} \varepsilon_{M,j} \eqsp.
\end{align*}
Therefore,
\begin{align}
    \widetilde E_3 
    \leq \mathbf C  \rme^{4\delta_j B_r}(1+\sqrt{L |\bar\msv|}) \varepsilon_{M,j} \eqsp, \label{eq:tilde_e3}
\end{align}
where $\mathbf C = C_1 C_3C_4 /C_2$.
Regarding $\widetilde E_4$, using the inequality 
\begin{align*}
    \l| 
    \log
    \frac{u}{v}
    \r| \leq \frac{|u-v|}{\min(u,v)} 
\end{align*}
and the fact that both $\rme^{h_t^{a, \ell}(x_0^\ell;x_t)}$ and $\rme^{h_t^{\theta, \ell}(x_0^\ell;x_t)}$ admit the uniform lower bound $\rme^{-\delta_j B_r}$, we obtain that
\begin{align*}
     \widetilde E_4 
    &=
    \rme^{3\delta_j B_r} \int_0^1 \eta_t 
     \E 
     \Bigg[ \sum_{\ell \in \mathcal M(X_{t}^{a_{j}})}
        \rme^{h_t^{a_j, \ell}(X_0^{a_j, \ell} ;X_t^{a_j})} 
        \l|
           \log 
            \l( 
                \frac{\rme^{h_t^{a_j,\ell} (X_0^{a_j, \ell}; X^{a_j}_t)}}{\rme^{h_t^{\theta_j,\ell} (X_0^{a_j, \ell}; X^{a_j}_t)}}
            \r)
        \r|
    \Bigg] \rmd t \\
    &\leq 
     \rme^{5\delta_j B_r} \int_0^1 \eta_t 
     \E 
     \Bigg[ \sum_{\ell \in \mathcal M(X_{t}^{a_{j}})}
        \l|
        \rme^{h_t^{a_j,\ell} (X_0^{a_j, \ell}; X^{a_j}_t)}
        -
        \rme^{h_t^{\theta_j,\ell} (X_0^{a_j, \ell}; X^{a_j}_t)}
        \r|
    \Bigg] \rmd t \eqsp.
\end{align*}
Plugging the definition of the conditional soft value gives
\begingroup
\thickmuskip=4.5mu
\begin{align*}
     \widetilde E_4 
     &\leq 
      \rme^{5\delta_j B_r} \int_0^1 \eta_t 
     \E_{(x_0^\ell, x_t) \sim \P^{a_j}}  \\
     &
     \Bigg[ \sum_{\ell \in \mathcal M(x_t)}
        \Bigg|
       \E \l[\rme^{\delta_j r(X_0^{a_j})}
       \middle|
       X_0^{a_j, \ell} = x_0^\ell\, , X_t^{a_j} = x_t
       \r] 
       -
        \E \l[\rme^{\delta_j r(X_0^{\theta_j})}
       \middle|
       X_0^{\theta_j, \ell} = x_0^\ell\, , X_t^{\theta_j} = x_t
       \r]
        \Bigg|
    \Bigg] \rmd t \eqsp.
\end{align*}
\endgroup
By \Cref{ass:convergence-reward}, $\rme^{\delta_j r(x_0)} \in [\rme^{-\delta_j B_r}\, , \,  \rme^{\delta_j B_r}]$ for any $x_0 \in \bar\msv^L$, thus
\begin{align*}
    & \Bigg|
       \E \l[\rme^{\delta_j r(X_0^{a_j})}
       \middle|
       X_0^{a_j, \ell} = x_0^\ell\, , X_t^{a_j} = x_t
       \r] 
       -
        \E \l[\rme^{\delta_j r(X_0^{\theta_j})}
       \middle|
       X_0^{\theta_j, \ell} = x_0^\ell\, , X_t^{\theta_j} = x_t
       \r]
        \Bigg| \\
        &= 
        \l|
            \sum_{x_0^{-\ell} \in \bar\msv^{L-1}} 
            (\rme^{\delta_j r(x_0) } - \rme^{-\delta_j B_r})
            \l(
                \P^{a_j, \ell}_{0|t}( x_0 |  x_0^\ell\, ,  x_t)
                - 
                \P^{\theta_j, \ell}_{0|t}( x_0 | 
                 x_0^\ell\, , x_t)
            \r)
        \r| \\
        &\leq 
        2(\rme^{\delta_j B_r} - \rme^{-\delta_j B_r}) 
        \l\|
        \P^{a_j, \ell}_{0|t}( \cdot |  x_0^\ell\, ,  x_t)
                - 
                \P^{\theta_j, \ell}_{0|t}( \cdot | 
                 x_0^\ell\, , x_t)
        \r\|_{\mathrm{TV}} \eqsp,
\end{align*}
where we denote
\begin{align*}
    \P^{a_j, \ell}_{0|t}(x_0 | x_0^\ell, x_t)
    &= 
    \P\l( X_0^{a_j} = x_0 \middle| X_0^{a_j, \ell}= x_0^\ell \, ,\, X_t^{a_j} = x_t \r) \\
    \P^{\theta_j, \ell}_{0|t}(x_0 | x_0^\ell, x_t)
    &= 
    \P\l( X_0^{\theta_j} = x_0 \middle| X_0^{\theta_j, \ell}= x_0^\ell \, ,\, X_t^{\theta_j} = x_t \r) \eqsp.
\end{align*}
The preceding upper bound together with the inequality $\rme^x \geq x+1$ yield
\begin{align*}
    \tilde E_4 
    &\leq 
      4\delta_j B_r\rme^{6\delta_j B_r}
     \int_0^1 \eta_t 
     \E_{(x_0^\ell, x_t) \sim \P^{a_j}}
     \l[
     \sum_{\ell \in \mathcal M(x_t)}
     \l\|
        \P^{a_j, \ell}_{0|t}( \cdot |  x_0^\ell\, ,  x_t)
                - 
                \P^{\theta_j, \ell}_{0|t}( \cdot | 
                 x_0^\ell\, , x_t)
        \r\|_{\mathrm{TV}} 
        \r] \rmd t\eqsp.
\end{align*}
Applying Pinsker's and Cauchy--Schwarz inequalities and the chain rule for $\KL$ together, we obtain
\begin{align*}
    &\widetilde E_4 \\
    &\leq 
    4\delta_j B_r\rme^{6\delta_j B_r}
     \int_0^1 \eta_t 
     \sum_{\ell=1}^L
     \E_{(x_0^\ell, x_t) \sim \P^{a_j}}
     \l[ 
     \1_{\{x_t^\ell = \mask\}}
     \sqrt{1/2
     \KL\l(
        \P^{a_j, \ell}_{0|t}( \cdot |  x_0^\ell\, ,  x_t)
                \middle\|
                \P^{\theta_j, \ell}_{0|t}( \cdot | 
                 x_0^\ell\, , x_t)
        \r)}
        \r] \rmd t \\
        &\leq 
        2\sqrt{2}\delta_j B_r\rme^{6\delta_j B_r}
     \int_0^1 \eta_t 
     \sum_{\ell=1}^L
     \sqrt{ 
     (1-\alpha_t)
     \E_{(x_0^\ell, x_t) \sim \P^{a_j}}
     \l[ 
     \KL\l(
        \P^{a_j, \ell}_{0|t}( \cdot |  x_0^\ell\, ,  x_t)
                \middle\|
                \P^{\theta_j, \ell}_{0|t}( \cdot | 
                 x_0^\ell\, , x_t)
        \r)
        \r] }\rmd t \\
        &\leq 
        2\sqrt{2}\delta_j B_r\rme^{6\delta_j B_r}
     \int_0^1 \eta_t 
     \sum_{\ell=1}^L
     \sqrt{ 
     (1-\alpha_t)
     \KL 
     \l(\P^{a_j}_{0,t} \middle\|
        \P^{\theta_j}_{0,t} 
     \r)}\rmd t \eqsp.
\end{align*}
Note that $\KL(\P^{a_j}_{0,t} \|
        \P^{\theta_j}_{0,t}) = \KL (p_0^{a_j} \| p_0^{\theta_j})$ as the two processes have the same forward kernel.
Thus, the data processing inequality implies 
\begin{align*}
     \KL 
     \l(\P^{a_j}_{0,t} \middle\|
        \P^{\theta_j}_{0,t} 
     \r) & =
     \KL (p_0^{a_j} \| p_0^{\theta_j})
     \leq 
      \KL 
     \l(\bar\P^{a_j}_{[0,1]} \middle\|
        \bar\P^{\theta_j}_{[0,1]} 
     \r) \leq E_j \eqsp,
\end{align*}
for any $t \in [0,1]$. Therefore 
\begin{align}
    \widetilde E_4 
    &\leq 
     2\sqrt{2} \, \delta_j B_r L\rme^{6\delta_j B_r} \sqrt{E_j}
     \int_0^1 (-\dot{\alpha_t}/\sqrt{1-\alpha_t}) \rmd t \notag\\
     &\leq 
     2\sqrt{2} \, \delta_j B_r L\rme^{6\delta_j B_r} \sqrt{E_j} \,
     (2\sqrt{1-\alpha_1} - 2\sqrt{1-\alpha_0}) \notag\\
      &= 4\sqrt{2} \, \delta_j B_r L\rme^{6\delta_j B_r} \sqrt{E_j} \eqsp.%
     \label{eq:tilde_e4}
\end{align}

It remains to control $\widetilde E_5$ to close the recursion. \Cref{ass:convergence-reward} implies
\begin{align*}
     \widetilde E_5 &\leq 
     \rme^{4\delta_j B_r} \int_0^1 \eta_t 
     \E 
     \Bigg[ \sum_{\ell \in \mathcal M(X_{t}^{a_{j}})}
        \underbrace{\sum_{y \in \bar\msv}  
        \ps{y}
        {\denoiserD_t^{a_j, \ell} (X_t^{a_j})}
        }_{=1}
        \l|
           \log 
            \l( \frac{Z_t^{\theta_j, \varphi_j,\ell}(X_t^{a_j})}{Z_t^{a_j,\ell}(X_t^{a_j})}
            \r)
        \r|
    \Bigg] \rmd t
    \\
    &\leq   \rme^{4\delta_j B_r} \int_0^1 \eta_t 
     \E 
     \Bigg[ \sum_{\ell \in \mathcal M(X_{t}^{a_{j}})}
        \l|
           \log 
            \l( \frac{Z_t^{\theta_j, \varphi_j,\ell}(X_t^{a_j})}{Z_t^{a_j,\ell}(X_t^{a_j})}
            \r)
        \r|
    \Bigg] \rmd t \eqsp.
\end{align*}
Using the inequality $|\log(u/v)| \leq |u-v|/\min(u,v)$ together with the triangle inequality, we get
\begin{align*}
    &\l|
           \log 
            \l( \frac{Z_t^{\theta_j, \varphi_j,\ell}(x_t)}{Z_t^{a_j,\ell}(x_t)}
            \r)
        \r| \leq \frac{\l|
       Z_t^{a_j,\ell}(x_t)
        -
       Z_t^{\theta_j, \varphi_j,\ell}(x_t) \r|}{\rme^{-\delta_j B_r}\min\{1, 1/C_3\}} \\
       &\leq 
       C_3' \,\rme^{\delta_j B_r}
       \Bigg(
       \l|
             Z_t^{a_j,\ell}(x_t)
            -Z_t^{a_j, \theta_j,\ell}(x_t)
        \r|
        +
        \l|
            Z_t^{a_j, \theta_j,\ell}(x_t)
            -
            Z_t^{a_j, \varphi_j,\ell}(x_t)
        \r|
            \\
            &\hspace{7cm}+
        \l|    
             Z_t^{a_j, \varphi_j,\ell}(x_t)
             -
             Z_t^{\theta_j, \varphi_j,\ell}(x_t) 
       \r|
       \Bigg) \eqsp,
\end{align*}
where $C_3' \eqdef 1/\min\{1,1/C_3\} \geq 1$ and 
\begin{align*}
    Z_t^{a_j, \theta_j, \ell}(x_t) &\eqdef \sum_{z \in \bar \msv} \ps{z}{\denoiserD^{a_j, \ell}_t(x_t)} \rme^{h^{\theta_j,\ell}_t (z;x_t)} \\
    Z_t^{a_j, \varphi_j, \ell}(x_t) &\eqdef \sum_{z \in \bar \msv} \ps{z}{\denoiserD^{a_j, \ell}_t(x_t)} \rme^{h^{\varphi_j, \ell}_t (z;x_t)}
\end{align*}
Therefore, the quantity $\widetilde E_5$ is controlled by 
\begin{align*}
    \widetilde E_5 
    &\leq
    \widetilde E_{5.1}
    +
    \widetilde E_{5.2}
    +
    \widetilde E_{5.3}
    \eqsp,
\end{align*}
where 
\begin{align*}
    \widetilde E_{5.1}
    &= 
    C_3' \,\rme^{5\delta_j B_r} \int_0^1 \eta_t
     \E 
     \Bigg[  \sum_{\ell \in \mathcal M(X_{t}^{a_{j}})}
       \l|
             Z_t^{a_j,\ell}(X_t^{a_j})
            -
            Z_t^{a_j,\theta_j,\ell}(X_t^{a_j})
        \r|
    \Bigg] \rmd t \eqsp, \\
    \widetilde E_{5.2}
    &= 
   C_3' \, \rme^{5\delta_j B_r} \int_0^1 \eta_t 
     \E 
     \Bigg[  \sum_{\ell \in \mathcal M(X_{t}^{a_{j}})}
        \l|    
             Z_t^{a_j,\theta_j,\ell}(X_t^{a_j})
             -
             Z_t^{a_j, \varphi_j,\ell}(X_t^{a_j}) 
       \r|
    \Bigg] \rmd t \eqsp,\\
    \widetilde E_{5.3}
    &= 
   C_3' \, \rme^{5\delta_j B_r} \int_0^1 \eta_t 
     \E 
     \Bigg[  \sum_{\ell \in \mathcal M(X_{t}^{a_{j}})}
        \l|    
             Z_t^{a_j,\varphi_j,\ell}(X_t^{a_j})
             -
             Z_t^{\theta_j, \varphi_j,\ell}(X_t^{a_j}) 
       \r|
    \Bigg] \rmd t 
    \eqsp.
\end{align*}
By definition of the normalization constant and the tower property, we obtain
\begin{align*}
    &\widetilde E_{5.1} \leq
     C_3'\, \rme^{5\delta_j B_r} \\
    &\int_0^1 \eta_t 
     \E_{x_t \sim p_t^{a_j}} 
     \Bigg[  \sum_{\ell \in \mathcal M(x_t)}
       \Bigg| \sum_{y \in \bar \msv} 
            \ps{y}{\denoiserD^{a_j, \ell}_t (x_t)}
             \E\l[
                \rme^{\delta_j r(X_0^{a_j})}
                \middle|
                X_t^{a_j} = x_t, X_0^{a_j, \ell} = y
             \r] \\
            & \hspace{3cm}- \sum_{y \in \bar \msv} \ps{y}{\denoiserD^{a_j, \ell}_t(x_t)}
            \E\l[
                \rme^{\delta_j r(X_0^{\theta_j})}
                \middle|
                X_t^{\theta_j} = x_t, X_0^{\theta_j, \ell} =y
                \r]
        \Bigg|
    \Bigg] \rmd t \\
    &\leq 
    C_3' \,  \rme^{5\delta_j B_r}  \int_0^1 \eta_t 
     \E_{(x_0^\ell, x_t) \sim p^{a_j,\ell}_{0,t}} 
     \Bigg[  \sum_{\ell \in \mathcal M(x_t)}
       \Bigg|
             \E\l[
                \rme^{\delta_j r(X^{a_j}_0)}
                \middle|
                X_t^{a_j} = x_t, X_0^{a_j, \ell} = x_0^\ell
             \r] \\
            &\hspace{6cm}
            -
            \E\l[
                \rme^{\delta_j r(X_0^{\theta_j)}}
                \middle|
                X_t^{\theta_j} = x_t, X_0^{\theta_j, \ell } =x_0^\ell
                \r]
        \Bigg|
    \Bigg] \rmd t
\end{align*}
Arguing analogously to the treatment of \(\widetilde E_4\), we arrive at
\begin{align*}
    &\widetilde E_{5.1}
    \leq
   4\sqrt{2} \, C_3'\,\delta_j B_r L\rme^{6\delta_j B_r} \sqrt{E_j}
\end{align*}
For $\widetilde E_{5.2}$, by tower property, we have 
\begin{align*}
     \widetilde E_{5.2}
    &= 
   C_3'\, \rme^{5\delta_j B_r} \int_0^1 \eta_t
   \E_{x_t \sim p_t^{a_j}} 
     \Bigg[  \sum_{\ell \in \mathcal M(x_t)}
        \l|  \sum_{y \in \bar \msv}
        \ps{y}{\denoiserD^{a_j, \ell}_t(x_t)}
             \l(
             \rme^{h_t^{\theta_j , \ell}(y; x_t)}
             -
             \rme^{h_t^{\varphi_j , \ell}(y;x_t)}
             \r)
       \r|
    \Bigg] \rmd t \\
    &\leq 
     C_3'\, \rme^{5\delta_j B_r} \int_0^1 \eta_t  
   \E
     \Bigg[  \sum_{\ell \in \mathcal M(X_{t}^{a_{j}})}
        \l|  
             \rme^{h_t^{\theta_j,\ell}
             (X_0^{a_j, \ell}; X_t^{a_j})}
             -
             \rme^{h_t^{\varphi_j,\ell}(X_0^{a_j,\ell};X_t^{a_j})}
       \r|
    \Bigg] \rmd t \eqsp.
\end{align*}
\eqref{cond:pa_ptheta} allows us to change the measure from $p_{0,t}^{a_j,\ell}$ to $p_{0,t}^{\theta_j,\ell}$:
\begin{align*}
   & \widetilde E_{5.2} 
   \leq 
    C_1 C_3'\, \rme^{5\delta_j B_r} \int_0^1 \eta_t  
   \E
     \Bigg[  \sum_{\ell \in \mathcal M(X_{t}^{\theta_{j}})}
        \l|  
             \rme^{h_t^{\theta_j, \ell}
             (X_0^{\theta_j, \ell}; X_t^{\theta_j})}
             -
             \rme^{h_t^{\varphi_j, \ell}(X_0^{\theta_j,\ell};X_t^{\theta_j})}
       \r|
    \Bigg] \rmd t \\
    &\leq 
    \sqrt{L} C_1 C_3'\, \rme^{5\delta_j B_r} \sqrt{\int_0^1 \eta_t  
   \E
     \Bigg[ \sum_{\ell \in \mathcal M(X_{t}^{\theta_{j}})}
        \l(  
             \rme^{h_t^{\theta_j, \ell}
             (X_0^{\theta_j, \ell}; X_t^{\theta_j})}
             -
             \rme^{h_t^{\varphi_j , \ell}(X_0^{\theta_j,\ell};X_t^{\theta_j})}
       \r)^2
    \Bigg] \rmd t} \\
    &\overset{\Cref{ass:convergence-critic}}{\leq} 
    \sqrt{L} C_1 C_3'\, \rme^{5\delta_j B_r} \varepsilon_{C,j} \eqsp,
\end{align*}
where the second inequality follows from the Cauchy-Schwarz inequality.
The final term $\widetilde E_{5.3}$ is addressed as follows
\begin{align*}
    \widetilde E_{5.3}
    &\leq 
    C_3'\, \rme^{5\delta_j B_r} \int_0^1 \eta_t
     \E_{x_t\sim p_t^{a_j}} 
     \Bigg[ \sum_{\ell \in \mathcal M(x_t)}
     \sum_{y \in \bar \msv} 
     \rme^{h_t^{\varphi_j,\ell}(y;x_t)}\\
     &\hspace{6cm}
       \Bigg| 
              \l(
             \ps{y}{\denoiserD^{a_j, \ell}_t (x_t)}
             -
             \ps{y}{\denoiserD^{\theta_j, \ell}_t(x_t)}
             \r) 
        \Bigg|
    \Bigg] \rmd t \\
    &\overset{\eqref{eq:theta_varphi}}{\leq} C_3'/C_2 \rme^{6\delta_j B_r} \int_0^1 \eta_t
     \E 
     \Bigg[ \sum_{\ell \in \mathcal M(X_{t}^{a_{j}})}
     2
       \l\| 
              \l(
             {\denoiserD^{a_j, \ell}_t (X_t^{a_j})}
             -
             {\denoiserD^{\theta_j, \ell}_t(X_t^{a_j})}
             \r) 
        \r\|_{\tv}
    \Bigg] \rmd t \eqsp.
\end{align*}
By Pinsker's inequality and the Cauchy-Schwarz inequality, we arrive at 
\begin{align*}
    \widetilde E_{5.3} 
    &\leq 
     C_3'/C_2\, \rme^{6\delta_j B_r}\int_0^1 \eta_t 
     \E
     \Bigg[ \sum_{\ell \in \mathcal M(X_{t}^{a_{j}})}
            \sqrt{2 \KL\l(
           {\looDD{a_j, \ell}_t (X_t^{a_j})} 
             \middle\|
             {\looDD{\theta_j, \ell}_t (X_t^{a_j})} \r)}
    \Bigg] \rmd t \\
    &\leq \sqrt{2 L} 
    C_3'/C_2\, \rme^{6\delta_j B_r}
            \sqrt{ \int_0^1 \eta_t \E\l[\sum_{\ell \in \mathcal M(X_{t}^{a_{j}})}
            \KL\l(
             {\looDD{a_j, \ell}_t (X_t^{a_j})} 
             \middle\|
             {\looDD{\theta_j, \ell}_t (X_t^{a_j})} \r)\r]\rmd t } \\
             &\leq \sqrt{2 L} 
    C_3'/C_2\, \rme^{6\delta_j B_r} \sqrt{E_j} \eqsp.
\end{align*}

Putting $\widetilde E_{5.1}$, $\widetilde E_{5.2}$ and $\widetilde E_{5.3}$ together yields
\begin{align}
    \widetilde E_5 
    \leq 
    \sqrt{2} \, C_3' \rme^{6\delta_j B_r} (4\delta_j B_r L
    +\sqrt{L} 
    /C_2 )\sqrt{E_j}
    +
     \sqrt{L} C_1 C_3'\, \rme^{5\delta_j B_r} \varepsilon_{C,j} 
     \eqsp. \label{eq:tilde_e5}
\end{align}
Combining \eqref{eq:tilde_e1}, \eqref{eq:tilde_e2}, \eqref{eq:tilde_e3}, \eqref{eq:tilde_e4} and \eqref{eq:tilde_e5} while noting that $C_3' \geq 1$, we obtain the recursion
\begin{align}
    E_{j+1} 
    &\leq 
    \rme^{4\delta_j B_r}  E_j
    +  
    \sqrt{2} \, C_3' \rme^{6\delta_j B_r} (8\delta_j B_r L
    +\sqrt{L} 
    /C_2 )\sqrt{E_j} \notag\\
    &\qquad + c_j\varepsilon_{C,j}
    + \mathbf C \rme^{4\delta_j B_r} (1+ \sqrt{L |\bar\msv|}) \varepsilon_{M,j}
   \eqsp. \label{eq:recursion}
\end{align}
Define 
\begin{align*}
    \varepsilon = \max \l\{
        \varepsilon_0 \, ,
        \,
        \max_{j} \varepsilon_{C,j} \, , \,
        \max_j \varepsilon_{M,j}
    \r\} \eqsp,
\end{align*}    
and assume $0 \leq \varepsilon \leq 1$. \
Fix $J \in \N^*$ and
let us prove by induction that for every phase $0 \leq j \leq J$, there exists $\widetilde C_j$ depending on $B_r, L, |\bar\msv|, \{\delta_k\}_{k=0}^{j-1}, C_1, C_2, C_3, C_4$ such that 
\begin{align}\label{eq:bound_ej}
    E_j \leq \widetilde C_j \varepsilon^{2^{-j}} \eqsp.
\end{align}
For $j=0$, by \Cref{ass:convergence-initial}, \eqref{eq:bound_ej} holds as 
\begin{align*}
    E_0 \leq \varepsilon_0 \leq \varepsilon \eqsp.
\end{align*}
Suppose \eqref{eq:bound_ej} holds for phase $j \in \{0,\ldots, J-1\}$, \ie, there exists $\widetilde C_j$ independent of $\varepsilon$ such that $E_j \leq \widetilde C_j \varepsilon^{2^{-j}}$. Plugging that into \eqref{eq:recursion} yields
\begin{align*}
    E_{j+1} \leq  \rme^{4\delta_j B_r} \widetilde C_j \varepsilon^{2^{-j}}
    + \sqrt{2 \widetilde C_j}C_3' \rme^{6\delta_j B_r} (8\delta_j B_r L
    +\sqrt{L} 
    /C_2 ) \varepsilon^{2^{-(j+1)}}
    + 
    b_j \varepsilon \eqsp,
\end{align*}
where
\begin{align*}
    b_j = c_j+d_j \eqsp.
\end{align*}
The fact that $\varepsilon \in [0,1]$ leads to 
\begin{align*}
    \varepsilon^{2^{-j}} \leq \varepsilon^{2^{-(j+1)}} \qquad \text{and} \qquad \varepsilon \leq \varepsilon^{2^{-(j+1)}} \eqsp.
\end{align*}
Therefore 
\begin{align*}
    E_{j+1}
    &\leq 
    \underbrace{\l( 
        \rme^{4\delta_j B_r} \widetilde C_j 
    + \sqrt{2 \widetilde C_j}C_3' \rme^{6\delta_j B_r} (8\delta_j B_r L
    +\sqrt{L} 
    /C_2 ) 
        + b_j
    \r)}_{=: \widetilde C_{j+1}} \varepsilon^{2^{-(j+1)}} \eqsp,
\end{align*}    
which concludes the proof by induction.
We deduce that there exists $\widetilde C_J$ such that
\begin{align*}
    E_J \leq \widetilde C_J \varepsilon^{2^{-J}} \eqsp.
\end{align*}
Recall that $\KL (\bar\P^{a_J}_{[0,1]} \| \bar\P^{\theta_J}_{[0,1]}) \leq E_J$, thus \eqref{eq:kl} implies 
\begin{align*}
    \KL (p^{a_J}_0 \| 
    p^{\theta_J}_0 ) \leq 
    \widetilde C_J \varepsilon^{2^{-J}} \eqsp,
\end{align*}
which yields the convergence of our IVT algorithm as $\varepsilon \to 0$. The proof then concludes.

\end{proof}
\subsection{Supporting lemmas}
\begin{proofstatement}
\begin{lemma}\label{lem:integral}
    Let $(P_{t|s})_{0\leq s \leq t}$, $(\tilde P_{t|s})_{0\leq s \leq t}$ be two transition densities associated with generators $(q_t)_{t\in \R^+}$ and $(\tilde q_t)_{t\in \R^+}$, respectively. Then for $0 \leq s \leq t$,
    \begin{align*}
        P_{t|s} - \tilde P_{t|s} = \int_s^t P_{\tau|s}   (q_{\tau} - \tilde q_\tau) \tilde P_{t|\tau} \rmd \tau \eqsp.
\end{align*}
Let $(P_t)_{t\in \R^+}$, $(\tilde P_t)_{t\in \R^+}$ be the two marginal densities. If $P_0 = \tilde P_0$, then it holds that 
\begin{align*}
    \sum_{x\in \msx} |P_t(x) - \tilde P_t(x)|  \leq \int_0^t \E_{X_s \sim P_s} 
    \l[ 
        \sum_{y\in \msx} \l| q_s(y|X_s) - \tilde q_s(y|X_s) \r| 
    \r] \rmd s
\end{align*}
\end{lemma}
\end{proofstatement}

\begin{proof}[Proof of \Cref{lem:integral}]
    Fix $0\leq s \leq t$ and define $H(\tau) \eqdef P_{\tau|s} \tilde P_{t|\tau}$. Clearly, $H(t)= P_{t|s}$ and $H(s)= \tilde P_{t|s}$, thus
    \begin{align*}
        P_{t|s} - \tilde P_{t|s} &= H(t) - H(s) = \int_s^t \partial_\tau H(\tau) \rmd \tau = \int_s^t \l[(\partial_\tau P_{\tau|s} ) \tilde P_{t|\tau} +  P_{\tau|s} (\partial_\tau \tilde P_{t|\tau} )\r] \rmd \tau \eqsp.
    \end{align*}
    Invoking Kolmogorov forward and backward equations yields
    \begin{align*}
         P_{t|s} - \tilde P_{t|s} &= \int_s^t \l[P_{\tau|s}q_{\tau} \tilde P_{t|\tau} +  P_{\tau|s} (-\tilde q_{\tau} \tilde P_{t|\tau})\r] \rmd \tau = \int_s^t P_{\tau|s}\l[ q_{\tau} - \tilde q_{\tau} \r] \tilde P_{t|\tau}\rmd \tau \eqsp,
    \end{align*}
and we conclude the first claim.
Given this equality, we have 
\begin{align*}
    \sum_{x\in \msx} |P_t(x) - \tilde P_t(x)|  
    &= \sum_{x\in \msx}
    \l|
        \sum_{x_0\in \msx} 
        P_{t|0}(x|x_0) P_0(x_0) 
        -\sum_{x_0 \in \msx}
        \tilde P_{t|0}(x|x_0)
        \tilde P_0(x_0)
    \r| \\
    &\leq \sum_{x\in \msx}
        \sum_{x_0\in \msx} P_0(x_0) 
        \l|
        P_{t|0}(x|x_0) 
        -
        \tilde P_{t|0}(x|x_0)
    \r| \eqsp,
\end{align*}
since $P_0 = \tilde P_0$. Leveraging the first claim yields
\begin{align*}
    \sum_{x\in \msx} |P_t(x) - \tilde P_t(x)|  
    &\leq
    \sum_{x,x_0} P_0(x_0)
    \l|
        \int_0^t \sum_{u,v} P_{s|0}(u|x_0) 
        \l[
            q_s(v|u) - \tilde q_s(v|u)
        \r]
        \tilde P_{t|s}(x|v) \rmd s
    \r| \\
    &\leq 
    \int_0^t
    \sum_{u,v} P_s(u) 
    | q_s(v|u) - \tilde q_s(v|u) 
    |  \underbrace{\sum_{x\in \msx}\tilde P_{t|s}(x|v)}_{=1} \rmd s\\
    &=
    \int_0^t
    \E_{X_s \sim P_s}
    \l[\sum_{v\in \msx} \l|
        q_s(v|X_s) - \tilde q_s(v|X_s)
    \r| \r]\rmd s \eqsp.
\end{align*}
The proof is finished.
\end{proof}

    \clearpage
    \section{Experimental details}
\subsection{Two-dimensional experiments}
\label{app:2d-additional}

\subsubsection{Architecture and implementation details}
\label{app:2d-architecture}

\paragraph{Denoiser parameterization.}
Both experiments use length-two sequences with tokens in
$\{1,\ldots,91\}$ and the mask token $\mask$. The denoiser is a table of
logits $\Theta\in\R^{92\times92\times91\times2}$. For each partially masked
state, it assigns a probability to every valid choice of a masked position and
its token. When both positions are masked, the model chooses which position to
reveal first and which token to place there; when one position remains masked,
it only chooses its token. The probability of a completed sequence is the sum
of the probabilities of generating it through the two possible reveal orders.

\paragraph{Initialization.}
The denoiser is initialized to the uniform base distribution: the
$2\times91$ transitions from $(\mask,\mask)$ have probability
$1/(2\cdot91)$, and the $91$ transitions from any state with one mask have
probability $1/91$.

\begin{figure}[t]
    \centering
    \includegraphics[width=0.8\linewidth]{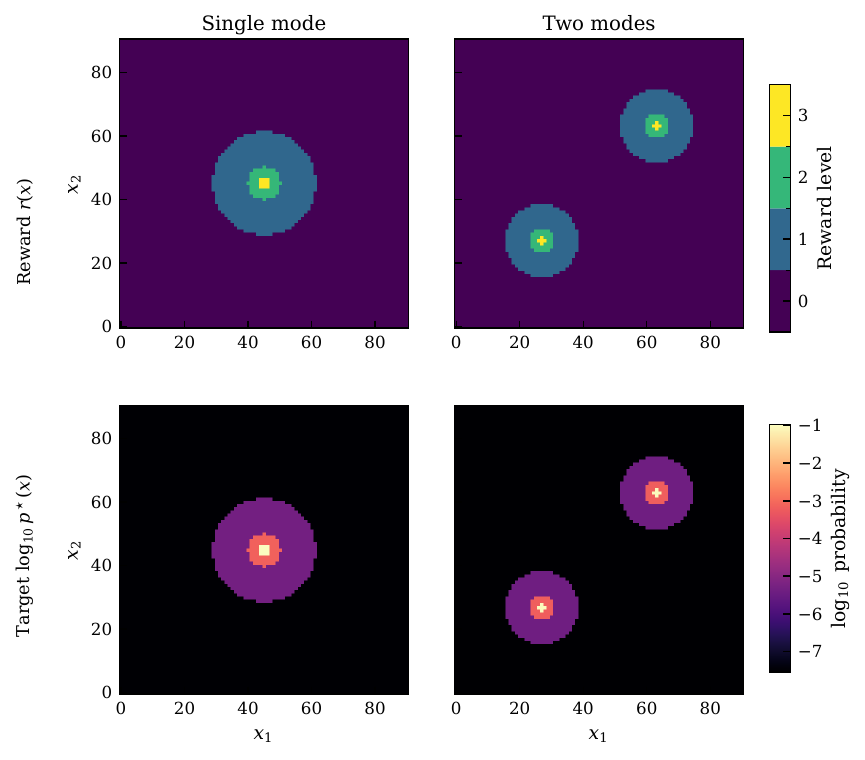}
    \caption{Reward landscapes (top) and corresponding exact targets under the
    final tilt $A=5$ (bottom) for the single-mode and two-mode experiments.
    Target probabilities are shown on a base-$10$ logarithmic scale.}
    \label{fig:toy-rewards}
\end{figure}

\paragraph{Reward geometry.}
The $91\times91$ grid has coordinates in $\{0,\ldots,90\}^2$, corresponding
to tokens $1$ through $91$. For the single-mode target, let $d^2$ be the
squared distance to $(45,45)$. The reward is $3$ for $d^2\leq2$, $2$ for
$2<d^2\leq25$, $1$ for $25<d^2\leq261$, and $0$ otherwise. For the two-mode
target, $d^2$ is the minimum squared distance to $(27,27)$ and $(63,63)$, with
cutoffs $1$, $13$, and $130$. The rewards and exact targets appear in
\Cref{fig:toy-rewards}. With final tilt $A=5$, phase $j$ targets
\(
    p_{a_j}(x)\propto p_0(x)\rme^{a_j r(x)},
     a_j=\frac{5j}{J}.
\)

\paragraph{Conditional soft value model.}
Given a partially masked two-token state, the value model predicts the value obtained by assigning each of the $91$ possible tokens to either position. It therefore produces $2\times91$ outputs in a single forward pass. The input encodes the two current tokens with learned $32$-dimensional embeddings, together with the normalized coordinates and mask status of both positions, and is processed by two width-$256$ SiLU layers. Initially, output weights are zero and output biases equal the
logarithm of the empirical mean of $\rme^{(A/J)r}$ on the first terminal bank.
Parameters are warm-started across phases, but Adam is reset each phase. The
batch size is $256$, the learning rate is $10^{-3}$, and weight decay is zero.

\paragraph{Phase-local training.}
Each phase freezes the denoiser as the teacher and samples a new terminal bank.
Value-model minibatches are drawn with replacement; distillation uses every
endpoint once in random order. For re-noising, $t\sim\Unif([0,1])$ and each
position is retained independently with probability $t$; fully unmasked states
are rejected, leaving one or two masks with equal probability. Distillation
enumerates all tokens at every masked position and minimizes categorical
forward KL to the locally tilted teacher. With one mask, candidate rewards are
evaluated exactly. Denoiser Adam uses learning rate $10^{-2}$ and zero weight
decay, and its parameters and optimizer state persist across phases. Neither
optimizer uses clipping or a learning-rate schedule.

\paragraph{Evaluation.}
We enumerate all $91^2$ completed states to compute the model distribution,
target normalizer, and total variation distance exactly. All runs are executed on CPU.

\subsubsection{Resource accounting for the fixed-total-compute experiments}
\label{app:2d-resource-accounting}

\Cref{tab:toy-total-resources} reports the full-run budgets used in
\Cref{fig:tv-by-phases}, where $D$, $Q$, and $U$ denote the numbers of
terminal rollouts, value-model updates, and denoiser updates, respectively.
For \(J\) phases, the total budgets \(D\), \(Q\), and \(U\) are divided approximately evenly across phases.
Thus, changing \(J\) changes only their per-phase allocation, not the total compute budget.

\begin{table}[ht]
    \centering
    \small
    \setlength{\tabcolsep}{8pt}
    \renewcommand{\arraystretch}{1.05}
    \begin{tabular}{@{}lrrr@{}}
        \toprule
        \textbf{Compute level}
        & \textbf{Rollouts $D$}
        & \textbf{Value updates $Q$}
        & \textbf{Denoiser updates $U$} \\
        \midrule
        $0.1\times$ & $32{,}000$  & $1{,}600$  & $1{,}000$ \\
        $0.3\times$ & $96{,}000$  & $4{,}800$  & $3{,}000$ \\
        $1\times$   & $320{,}000$ & $16{,}000$ & $10{,}000$ \\
        \bottomrule
    \end{tabular}
    \caption{Full-run compute budgets.}
    \label{tab:toy-total-resources}
\end{table}

\subsubsection{Additional visualizations}

The following heat maps show the best number of phases at each compute level.
Columns compare the pretrained distribution, exact target, and alignment
variants; rows correspond to compute levels.

\begin{figure}[!ht]
    \centering
    \includegraphics[width=\linewidth]{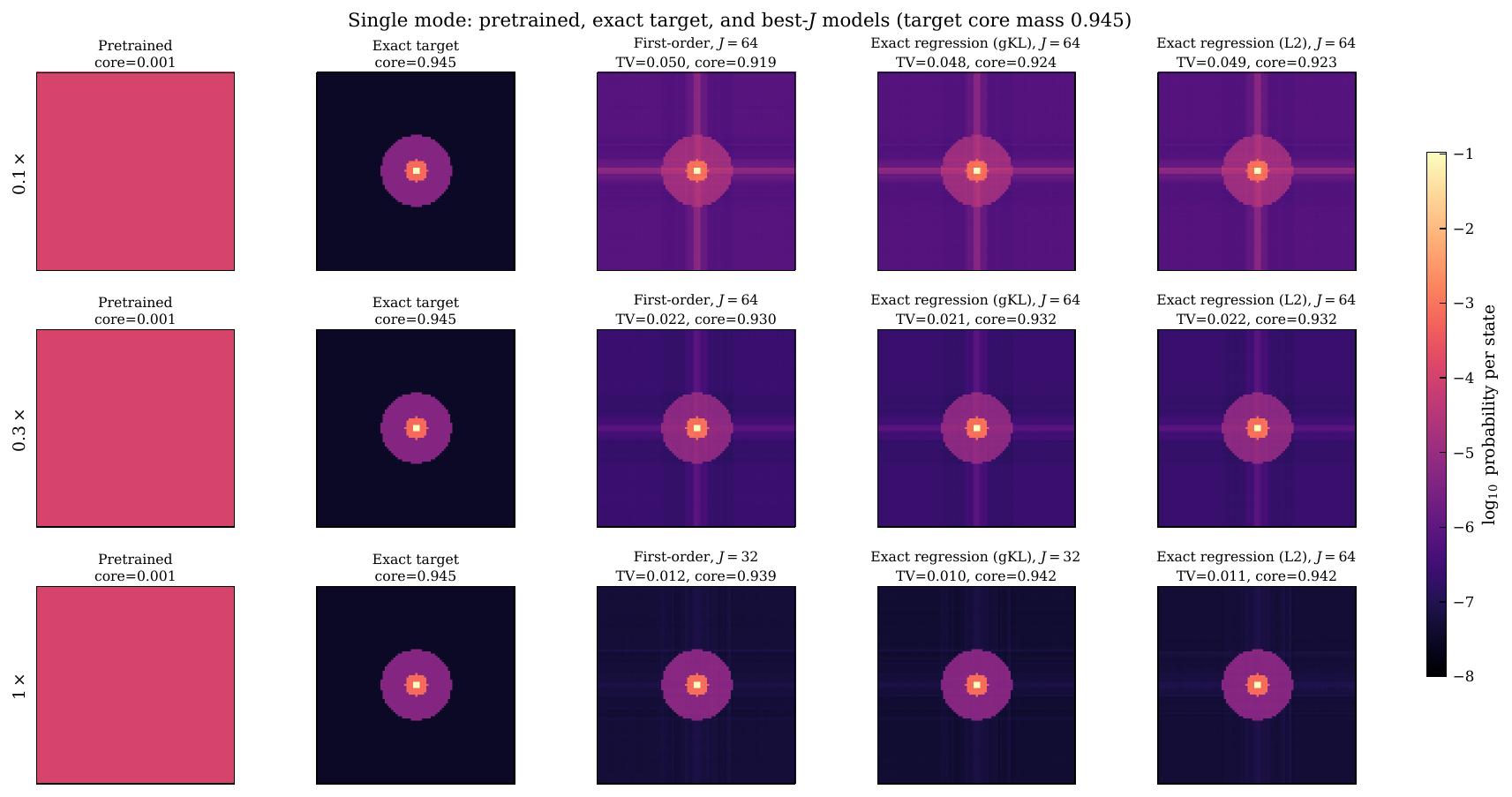}
    \caption{Best single-mode distributions at each compute level, with total
    variation and target-core mass.}
    \label{fig:toy-best-single}
\end{figure}

\clearpage

\begin{figure}[p]
    \centering
    \includegraphics[width=\linewidth]{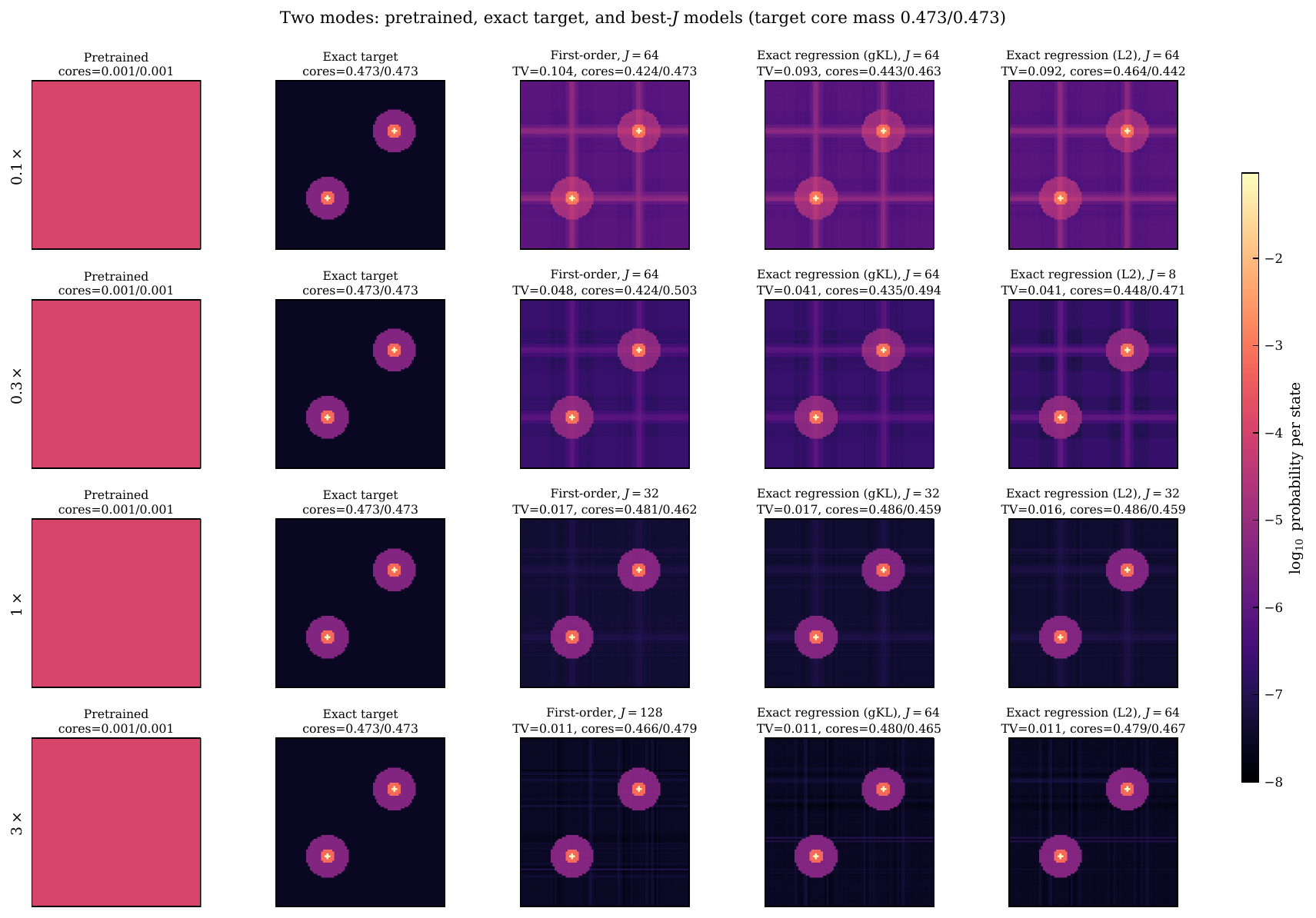}
    \caption{Best two-mode distributions at each compute level, with total
    variation and separate core masses for the two modes.}
    \label{fig:toy-best-two}
\end{figure}

\clearpage
\subsection{Regulatory DNA experiment}
\label{app:dna-implementation}

We use the Gosai regulatory-DNA benchmark and the pretrained masked diffusion model released with DRAKES \citep{wang2024drakes}, together with the data representation and evaluation protocol used by DRAKES and SDPO \citep{han2025sdpo}. The goal is to generate enhancer sequences with high activity in the HepG2 cell line while preserving the other properties of active regulatory DNA. The benchmark contains approximately $700{,}000$ regulatory sequences of length $200$ base pairs with experimentally measured activity, and the masked diffusion model is pretrained on the full sequence set \citep{sahoo2024simple}. We report the choices that allow to reproduce our experiments.

\begin{table}[h]
    \centering
    \small
    \setlength{\tabcolsep}{6pt}
    \renewcommand{\arraystretch}{1.05}
    \begin{tabular}{@{}p{0.48\linewidth}p{0.34\linewidth}@{}}
        \toprule
        \multicolumn{2}{@{}l}{\textbf{Tilt path}} \\
        \midrule
        Regression variant & Exact exponential-reward regression \\
        Number of phases $J$ & $80$ \\
        Tilt increment $h$ & $0.25$ \\
        Final tilt $A$ & $20$ \\
        Reported checkpoint & Phase $80$ \\
        \midrule
        \multicolumn{2}{@{}l}{\textbf{On-policy samples}} \\
        \midrule
        Training-bank size & $65{,}536$ per phase \\
        Validation-bank size & $4{,}096$ per phase \\
        Training-oracle queries & $5{,}776{,}200$ in total \\
        \midrule
        \multicolumn{2}{@{}l}{\textbf{Conditional soft value model}} \\
        \midrule
        Optimizer and learning rate & AdamW, $10^{-4}$ \\
        Optimization budget & $8{,}192$ updates per phase \\
        Batch size & $128$ \\
        Warm-started quantities & Parameters and optimizer state \\
        \midrule
        \multicolumn{2}{@{}l}{\textbf{Denoiser distillation}} \\
        \midrule
        Optimizer and learning rate & AdamW, $10^{-5}$ \\
        Optimization budget & $1{,}024$ updates per phase \\
        Batch size & $128$ \\
        Carried across phases & Parameters and optimizer state \\
        \bottomrule
    \end{tabular}
    \caption{Principal parameters and hyperparameters of the regulatory DNA experiment.}
    \label{tab:dna-experimental-configuration}
\end{table}

\paragraph{Reward models and evaluation.}
Following \citet{wang2024drakes}, the dataset is divided into disjoint subsets on which two Enformer-based predictors of HepG2 activity are trained independently. The first predictor serves as the fine-tuning oracle, and its predictions provide the only reward signal used by IVT. The second predictor is never exposed during optimization and is used only to report \emph{Pred-Activity}. This separation assesses whether the improvements obtained during fine-tuning transfer to an independently trained activity predictor rather than merely exploiting the oracle used for optimization.

The complementary metrics assess whether reward optimization preserves the reference sequence distribution. We compare the generated sequences with the top $0.1\%$ of measured sequences ranked by activity and report the correlations of their $3$-mer frequencies (\emph{$3$-mer Corr.}) and JASPAR motif frequencies (\emph{JASPAR-Corr.}) \citep{castro2022jaspar}. We also report the fraction classified as accessible chromatin (\emph{ATAC-Acc.}) and the median approximate log-likelihood under the pretrained diffusion model (\emph{App-Log-Lik.}), estimated using the discrete-diffusion ELBO \citep{sahoo2024simple}. None of these evaluation metrics is used during fine-tuning.

\paragraph{On-policy sequence banks.}
At the beginning of a phase, the current denoiser is frozen as the teacher and produces a fresh reward-labeled training bank together with a separate validation bank. Both banks are replaced at the next tilt phase. They are generated from the fully masked state using the standard ancestral sampler for the masked diffusion reverse process, with $32$ reverse steps and batch size $128$. During optimization, sequences are sampled with replacement from the current bank, and corruption times are resampled for every batch using antithetic sampling on $[10^{-3},1]$.

\paragraph{Conditional soft value model.}
The conditional soft value model uses the same convolutional backbone as the pretrained denoiser. It processes the sequence with $20$ one-dimensional residual convolutional blocks, each using $128$ hidden channels, and replaces the denoiser output projection by a four-token output head. Given a corrupted sequence, one forward pass produces an $L\times4$ table whose entry for position $\ell$ and token $y$ estimates the log conditional exponential reward associated with assigning $y$ at that position.

\paragraph{Initialization across phases.}
At the first phase, the conditional soft value backbone is initialized from the pretrained denoiser. Its output-head weights are initialized to zero, and every output bias is initialized to the log empirical mean of $\rme^{h r}$ on the first bank. At every later phase, both the conditional soft value parameters and their optimizer state are warm-started from the preceding phase. Once the conditional soft value model has been fitted and frozen, the next denoiser is distilled from the locally tilted target. The student is initialized from the current denoiser, and its optimizer state is likewise retained across phases. Both optimizers use zero weight decay, a gradient-norm threshold of $1$, and no learning-rate schedule. Distillation uses neither a fixed-reference KL penalty nor a fine-tuning exponential moving average.

\paragraph{Exact final-position values.}
The conditional soft value model normally estimates an expectation over the possible clean completions of a corrupted sequence. However, when a sampled corrupted sequence contains only one masked position, choosing a candidate token uniquely determines the completed sequence, so this expectation can be evaluated exactly. We therefore fill the remaining position successively with A, C, G, and T, evaluate the reward of each completed sequence, and use the four resulting corrections directly in the categorical distillation target instead of using the conditional soft value prediction. These reward evaluations are included in the oracle-query budget reported in \Cref{tab:dna-experimental-configuration}.

\paragraph{Training time.}
The IVT run uses one NVIDIA L40S GPU. The recorded wall-clock time is given in \Cref{tab:biological-compute}.
\subsection{Protein inverse-folding experiment}
\label{app:protein-implementation}

We use the DRAKES protein inverse-folding benchmark \citep{wang2024drakes}, its released ProteinMPNN-based backbone-conditional discrete flow model \citep{dauparas2022robust,campbell2024generative}, and the Megascale stability data \citep{tsuboyama2023megascale}. We retain the data representation, backbone splits, and fine-tuning and evaluation oracles used by DRAKES and SDPO \citep{han2025sdpo}. The choices needed to reproduce our experiment are reported below.

\begin{table}[h]
    \centering
    \small
    \setlength{\tabcolsep}{6pt}
    \renewcommand{\arraystretch}{1.05}
    \begin{tabular}{@{}p{0.48\linewidth}p{0.34\linewidth}@{}}
        \toprule
        \multicolumn{2}{@{}l}{\textbf{Tilt path}} \\
        \midrule
        Regression variant & Exponential-reward regression (E2) \\
        Number of phases $J$ & $64$ \\
        Tilt increment $h$ & $2$ \\
        Final tilt $A$ & $128$ \\
        Reported checkpoint & Phase $64$ \\
        \midrule
        \multicolumn{2}{@{}l}{\textbf{On-policy samples}} \\
        \midrule
        Training backbones & $339$ \\
        Samples per backbone & $12$ per phase \\
        Training-bank size & $4{,}068$ per phase \\
        Fine-tuning-oracle queries for training banks & $260{,}352$ in total \\
        \midrule
        \multicolumn{2}{@{}l}{\textbf{Conditional soft value model}} \\
        \midrule
        Backbone architecture & ProteinMPNN/FMIF \\
        Hidden dimension and graph layers & $128$; $3$ encoder and $3$ decoder layers \\
        Optimizer and learning rate & AdamW, $10^{-4}$ \\
        Optimization budget & $512$ updates per phase \\
        Batch size & $64$ \\
        Warm-started quantities & Parameters and optimizer state \\
        \midrule
        \multicolumn{2}{@{}l}{\textbf{Denoiser distillation}} \\
        \midrule
        Optimizer and learning rate & AdamW, $10^{-5}$ \\
        Optimization budget & $256$ updates per phase \\
        Batch size & $64$ \\
        Carried across phases & Parameters and optimizer state \\
        \bottomrule
    \end{tabular}
    \caption{Principal parameters and hyperparameters of the protein inverse-folding experiment.}
    \label{tab:protein-experimental-configuration}
\end{table}

\paragraph{Data splits and reward models.}
The DRAKES split contains $339$ training backbones, together with ten validation and twelve test backbones that are disjoint from the training set. The validation and test backbones are not used to fit either the conditional soft value model or the denoiser. As in DRAKES, we use two separately trained ProteinMPNN-based stability predictors. The fine-tuning oracle, trained only on the Megascale training split, supplies the only reward labels used by IVT, whereas the evaluation oracle is never exposed during optimization and is used only to score the generated sequences.

\paragraph{Evaluation protocol.}
For each of three sampling seeds, we generate $128$ sequences for each of the twelve held-out test backbones. \emph{Pred-ddG}, computed by the evaluation oracle, measures the predicted stability improvement relative to the corresponding wild-type sequence, with larger values indicating higher predicted stability. To assess whether a generated sequence remains compatible with the conditioning structure, we fold it with ESMFold and compare the predicted structure with the target backbone using self-consistency RMSD (\emph{scRMSD}) \citep{lin2023evolutionary}. Our primary metric is the fraction of sequences satisfying both Pred-ddG $>0$ and scRMSD $<2\,\angstrom$, which measures successful predicted stability improvement while preserving the target structure. We additionally report the individual success rates and the median Pred-ddG and scRMSD.

\paragraph{On-policy sequence banks.}
At the beginning of each phase, the current denoiser is frozen as the teacher and generates a new reward-labeled bank containing $12$ sequences for each of the $339$ training backbones. Backbones therefore receive uniform weight, and the resulting training bank contains $4{,}068$ sequences. The bank is discarded and regenerated at the following tilt phase.

Sequences are generated from the fully masked state using the standard stochastic continuous-time sampler of the released FMIF model. We use $50$ reverse steps, sampling temperature $0.1$, and sampling batch size $32$.
During optimization, examples are sampled with replacement from the current training bank. A new corruption time is drawn independently for every example and update, uniformly on $[10^{-2},1]$.

\paragraph{Conditional soft value model.}
The conditional soft value model uses the same backbone-conditioned ProteinMPNN architecture as the pretrained FMIF denoiser, with hidden dimension $128$, three encoder layers, three decoder layers, and $30$ nearest neighbors. The denoiser output projection is replaced by a $21$-token value head. Given a target backbone and a corrupted sequence, one forward pass produces an $L\times21$ table.

\paragraph{Initialization across phases.}
At the first phase, the conditional soft value backbone is initialized from the pretrained denoiser. Its output-head weights are initialized to zero, and the output biases are initialized from the first training bank. At every subsequent phase, the conditional soft value parameters and their optimizer state are warm-started from the preceding phase.

Once the conditional soft value model has been fitted and frozen, the current denoiser is updated by distillation from the locally tilted target. The student starts from the current denoiser, while its optimizer state is retained across phases. Both optimizers use zero weight decay, a gradient-norm threshold of $1$, and no learning-rate schedule. Distillation uses neither a fixed-reference KL penalty nor an exponential moving average.

\paragraph{Training time.}
The IVT run uses one NVIDIA L40S GPU. The wall-clock time in \Cref{tab:biological-compute} excludes the subsequent ESMFold and scRMSD evaluation.
\subsection{Training budgets}
\label{app:compute-accounting}

\Cref{tab:biological-compute} reports the recorded wall-clock training times and training rollouts for the runs used in the compute comparison. The DRAKES budgets correspond to our reruns. DRAKES differentiates through the reward oracle, which helps explain why it uses fewer training rollouts under comparable wall-clock budgets.

\begin{table}[h]
    \centering
    \small
    \begin{tabular}{@{}lrrrr@{}}
        \toprule
        & \multicolumn{2}{c}{DNA} & \multicolumn{2}{c}{Proteins} \\
        \cmidrule(lr){2-3}\cmidrule(l){4-5}
        Method & Training time (h) & Training rollouts & Training time (h) & Training rollouts \\
        \midrule
        DRAKES & $11.41$ & $128{,}000$ & $4.87$ & $50{,}300$ \\
        DTM    & $10.02$ & $5{,}242{,}880$ & $4.90$ & $260{,}352$ \\
        IVT    & $9.80$  & $5{,}242{,}880$ & $4.53$ & $260{,}352$ \\
        DGM    & $11.10$ & $5{,}242{,}880$ & $4.86$ & $260{,}352$ \\
        \bottomrule
    \end{tabular}
    \caption{Recorded wall-clock training times and training rollouts on the two biological benchmarks.}
    \label{tab:biological-compute}
\end{table}
\subsection{Sentiment-controlled text generation experiment}
\label{app:sentiment-implementation}

We use neutral OpenWebText prompts from \citet{liu-etal-2021-dexperts}. Both methods use the same sampler and start from the $169$M-parameter OpenWebText MDLM \citep{sahoo2024simple} (\href{https://huggingface.co/kuleshov-group/mdlm-owt}{\texttt{kuleshov-group/mdlm-owt}}). We use $30$ tilting phases of size $h=4$, for a total tilt $A=120$, and generate $48$ continuation tokens in $16$ steps.

\paragraph{Data splits and reward models.}
After retaining the last $12$ GPT-2 tokens of each prompt and deduplicating them, we use $128$ prompts for training and $114$ for evaluation. A frozen \href{https://huggingface.co/distilbert/distilbert-base-uncased-finetuned-sst-2-english}{SST-2 DistilBERT classifier} supplies the training reward. For evaluation, we sum the positive and very positive probabilities from a separate \href{https://huggingface.co/tabularisai/multilingual-sentiment-analysis}{TabularisAI classifier}.

\paragraph{Evaluation protocol.}
For the pretrained model and both final DTM and IVT checkpoints, we average each classifier's scores over $32$ continuations per held-out prompt. We group continuations within each prompt by cosine similarity of their embeddings (threshold $0.82$) and count groups with at least one evaluation score of $0.5$ or higher.

\paragraph{On-policy samples and denoiser fitting.}
Both methods generate fresh rollouts each phase, save eight states per trajectory, and select checkpoints by validation loss. We fine-tune the last two denoiser blocks and use a low-rank adapter for the output head. We use AdamW with a peak learning rate of $10^{-6}$ for the blocks and $3\times10^{-5}$ for the adapter. At each phase, IVT uses $8{,}192$ rollouts, $4{,}096$ value-model updates, and $2{,}048$ denoiser updates. The value-model learning rates are $3\times10^{-5}$ for the blocks and $5\times10^{-4}$ for the head. For DTM, we set $c=1$.

\paragraph{Training time.}
Each method takes approximately two hours on one NVIDIA L40S GPU. Over $30$ phases, IVT generates $245{,}760$ training rollouts and DTM generates $1{,}014{,}784$. As in the DNA and protein experiments, we tested DTM with the same rollout count as IVT. On the sentiment task, DTM performed better when we shifted more of its training budget from optimization to rollout generation. We report that setting.

\end{document}